\documentclass[twoside,11pt]{article}
\usepackage[preprint]{jmlr2e}

\makeatletter

\let\proof\relax        
\let\c@theorem\relax
\makeatother

\usepackage{amsmath,amssymb,amsthm,mathtools}
\AtBeginDocument{}
\usepackage{dsfont}
\usepackage{enumitem}
\usepackage{booktabs}
\usepackage{xcolor}
\usepackage{microtype}
\usepackage{url}

\hypersetup{
  hidelinks,
  pdftitle={A Modular Law of Robustness: Heterogeneous Mixtures,
    Vector-Valued Predictors, and Dependent Data},
  pdfauthor={Tobias J. Peter},
  pdfkeywords={law of robustness, isoperimetry, mixture models,
    vector-valued regression, Markov chains}
}

\theoremstyle{definition}
\newtheorem{theorem}{Theorem}[section]
\newtheorem{lemma}[theorem]{Lemma}
\newtheorem{proposition}[theorem]{Proposition}
\newtheorem{corollary}[theorem]{Corollary}
\newtheorem{fact}[theorem]{Fact}
\newtheorem{definition}[theorem]{Definition}
\newtheorem{assumption}[theorem]{Assumption}
\newtheorem{example}[theorem]{Example}
\theoremstyle{remark}
\newtheorem{remark}[theorem]{Remark}

\numberwithin{table}{section}

\newcommand{\R}{\mathbb{R}}
\newcommand{\Id}{\mathds{1}} % identity matrix
\newcommand{\E}{\mathbb{E}}
\newcommand{\Prob}{\mathbb{P}}
\newcommand{\Var}{\mathrm{Var}}
\newcommand{\Lip}{\mathrm{Lip}}
\newcommand{\LF}{\mathrm{Lip}_{F}}
\newcommand{\eps}{\varepsilon}
\newcommand{\cbar}{\bar{c}}
\newcommand{\vbar}{\bar{v}}
\newcommand{\cF}{\mathcal{F}}
\newcommand{\cW}{\mathcal{W}}
\newcommand{\cN}{\mathcal{N}}
\newcommand{\cG}{\mathcal{G}}
\newcommand{\cA}{\mathcal{A}}
\newcommand{\cC}{\mathcal{C}}
\newcommand{\inner}[2]{\langle #1,\,#2\rangle}
\newcommand{\norm}[1]{\lVert #1\rVert}
\newcommand{\expTail}{\operatorname{expTail}}

\newcommand{\tcbr}{}
\newcommand{\tcsep}{\qquad}
\newenvironment{tcmultline}{\begin{equation*}}{\end{equation*}\ignorespacesafterend}

\newcommand{\PLC}[2]{\citep[#2]{PeterLC}}
\newcommand{\PLCh}[2]{\citep[#2]{PeterLC}}
\newcommand{\PLCt}[2]{\citet[#2]{PeterLC}}

\newcommand{\TODO}[1][]{\leavevmode{\color{magenta}\texttt{TODO\if\relax\detokenize{#1}\relax\else: #1\fi}}}
\newcommand{\TBC}[1][]{\leavevmode{\color{magenta}\texttt{TBC\if\relax\detokenize{#1}\relax\else: #1\fi}}}

\title{\bf A Modular Law of Robustness:\\
Heterogeneous Mixtures, Vector-Valued Predictors,\\ and Dependent Data}
\author{\name Tobias J. Peter \email tobias.peter@zhaw.ch\\
       \addr ZHAW Zurich University of Applied Sciences\\
       Institute of Computational Life Sciences, Schloss, 8820 W\"adenswil, Switzerland}

\ShortHeadings{A Modular Law of Robustness}{Peter}
\jmlrheading{}{2026}{}{}{}{}{Tobias J. Peter}
\firstpageno{1}

\makeatletter
\g@addto@macro\ps@jmlrtps{\def\@oddfoot{}\def\@evenfoot{}}
\makeatother

\begin{document}
\editor{}
\maketitle

\begin{abstract}%
Bubeck and Sellke's law of robustness says that fitting $n$ noisy samples $\eps$
below the conditional-noise level with a $p$-parameter class forces Lipschitz
scale $\eps\sqrt{nd/Q}$, where $Q$ is the logarithmic parameter complexity. We
retain this rate while relaxing, in turn, a common isoperimetric constant for all mixture components,
scalar output, and sample independence. Heterogeneous mixtures depend on the weighted
average of their component constants, subject to composition typicality. Vector
predictors have a $K$-free Frobenius bound and a Euclidean $K^{-1/2}$ bound,
with no loss under covariate-independent noise. For stationary Markov
covariates, the threshold remains i.i.d.-like and the pseudo-spectral gap enters
only the sample conditions; Berbee coupling extends this to stationary $\beta$-mixing
sequences, with a block length in place of the gap. All six laws are instances of the
master theorem of a companion paper on exponentially concentrated and log-concave
covariates, in which a noise--fluctuation tail bound must dominate the metric entropy
of the parameter class plus a confidence term.
The constants in the master theorem and the six principal laws are explicit.
\end{abstract}


%======================================================================
\section{Introduction}\label{sec:intro}
%======================================================================

Deep networks are routinely trained with far more parameters than data points.
\citet{BS21} showed that smooth interpolation needs many more parameters than
interpolation alone. In their \emph{universal law of robustness}, the covariates follow a
$c$-isoperimetric distribution on $\R^d$ (Definition~\ref{def:isop} below), and an $f$ from
a $p$-parameter class that fits $n$ noisy samples to $\eps$ below the noise level satisfies,
up to logarithmic factors,
\begin{equation}\label{eq:BSlaw}
 \Lip(f)\;\gtrsim\;\eps\sqrt{\frac{nd}{p}}\,.
\end{equation}
A fit with Lipschitz constant $O(1)$ therefore needs $p\gtrsim nd$ parameters.

This paper proves three extensions of the law, each relaxing one of its structural
assumptions: a common isoperimetric constant for all mixture components, scalar-valued outputs, and
independence of the samples. A companion paper \citep{PeterLC} relaxes a fourth,
Gaussian-type (isoperimetric) concentration. All of these use the same contradiction. A
fit below the conditional-noise level forces a positive correlation between the label
residuals and the fitted predictor's centered fluctuation. We cover predictors below a
candidate Lipschitz threshold by a finite parameter net and bound that correlation at each
net point. The lower bound follows when the tail exponent dominates the metric entropy of the
class plus the confidence term $\log(16/\delta)$. Theorem~\ref{thm:master} isolates this argument; each later section supplies the
concentration bound appropriate to its data model.

\subsection{Main Results}\label{sec:mainresults}

Throughout, write
\begin{equation}\label{eq:Q}\begin{gathered}
 Q \;\coloneqq\; p\,\log\!\Big(\tfrac{48\,WJ}{\eps}\Big) \;+\; \log\!\Big(\tfrac{16}{\delta}\Big)
 \qquad\text{and}\tcsep
 L_0 \;\coloneqq\; \frac{\eps}{2^{9}}\sqrt{nd/Q}\,,
\end{gathered}\end{equation}
with $p$ the number of parameters, $W$ the diameter of the parameter set, $J$ a Lipschitz
constant of the map $w\mapsto f_w$ into the sup norm, $\eps$ the margin by which the training
error falls below the noise level $\sigma^2$, and $\delta$ the failure probability
(Definition~\ref{def:param}; Sections~\ref{sec:prelim} and~\ref{sec:skeleton} give the
precise setting).
Informally (precise statements in the indicated theorems):

\begin{enumerate}[label=\textbf{(\Alph*)},leftmargin=2.2em]
\item \textbf{Heterogeneous mixtures (Theorem~\ref{thm:mix}).}
If $\mu=\sum_{k=1}^m \lambda_k\mu_k$ with each component $\mu_k$ $c_k$-isoperimetric and
labels depending on the covariate only, the law holds with the \emph{average} constant
$\cbar=\sum_k\lambda_k c_k$ in place of the worst-case constant $c_{\max}=\max_k c_k$ that
the common-constant mixture reduction of \citet{BS21} would require. The price of averaging is a
composition-typicality requirement at the law-of-large-numbers scale
$(\rho-1)\log(1/\delta)$, where $\rho=c_{\max}/\cbar$, free of $Q$ and void when $\rho=1$
(Remark~\ref{rem:rhonatural}). A bounded-feature least-squares construction gives a genuine
below-noise fit while $\rho\to\infty$ (Proposition~\ref{prop:mixactual}).

\item \textbf{Vector-valued predictors (Theorems~\ref{thm:vec}
and~\ref{thm:vecindep}).}
For predictors $f:\R^d\to \mathbb{B}_2^K$ (the Euclidean unit ball of $\R^K$) fitted with
the squared Euclidean loss against labels $y\in \mathbb{B}_2^K$, the Lipschitz constant
$\Lip(f)$ takes the Euclidean norm on domain and codomain, and
$\LF(f)\coloneqq(\sum_{j=1}^K \Lip(f_j)^2)^{1/2}$ is the \emph{Frobenius Lipschitz
constant}. Theorem~\ref{thm:vec} gives the scalar-rate lower bound for $\LF$ with no
degradation in $K$; the norm comparison $\LF\le\sqrt K\,\Lip$ then gives the Euclidean
bound with a $\sqrt K$ loss. When the noise is independent of the covariate,
Theorem~\ref{thm:vecindep} removes that loss.

\item \textbf{Dependent data (Theorems~\ref{thm:markov} and~\ref{thm:beta}).}
If the covariates $X_1,\dots,X_n$ form a \emph{stationary} Markov chain whose stationary
law $\mu$ is $c$-isoperimetric and whose pseudo-spectral gap is $\gamma\in(0,1]$, with
labels conditionally independent given the trajectory, the law holds at the unchanged
i.i.d.\ rate $\sqrt{nd/p}$. Dependence enters only through the two $\gamma$-dependent
sample conditions, because the label pairing remains independent after conditioning on the
trajectory. The Markov property is not essential to that mechanism:
Theorem~\ref{thm:beta} proves the law for stationary $\beta$-mixing sequences, with no
Markov or spectral hypothesis, by Berbee-coupling blocking in place of the chain Bernstein
inequality; the block length plays the role of $1/\gamma$.
\end{enumerate}

\noindent
Theorem~\ref{thm:master} contains the shared event algebra, and Theorem~\ref{thm:baseline}
is the i.i.d.\ scalar baseline derived from it in \PLCt{thm:baseline}{Theorem~3.15}, recalled
here as the reference point. Table~\ref{tab:results} compares the lower bounds and finite-sample conditions.
The table also lists the exponential-concentration law of \citet{PeterLC}, the instance
of Theorem~\ref{thm:master} that changes only slot \emph{(S5)} (see
Remark~\ref{rem:slots}).

\begin{table*}[t]
\centering
\caption{The laws of robustness and the baseline assumption each one relaxes}
\label{tab:results}
\setbox0=\hbox{\scriptsize
\setlength{\tabcolsep}{2.8pt}%
\begin{tabular}{@{}lp{3.1cm}ll@{}}
\toprule
 & assumption relaxed & lower bound & sample conditions\\
\midrule
Thm.~\ref{thm:baseline} &---(baseline) & $L_0/\sqrt{c}$ & $n\eps^2\ge 2^{12}\log\frac{16}{\delta}$\\[2pt]
\citet{PeterLC} & Gaussian $\to$ exponential & $L_0/\sqrt{c}$ & $n\eps^2\ge 2^{12}\log\frac{16}{\delta}$,\ $n\ge Q/61$\\[2pt]
Thm.~\ref{thm:mix} & common $c$ $\to$ heterogeneous $c_k$ & $L_0/\sqrt{\cbar}$ & $n\eps^2\ge 2^{12}m\log\frac{16m}{\delta}$,\ $n\ge\frac{\rho-1}{7}\log\frac{8}{\delta}$\\[2pt]
Thm.~\ref{thm:vec} & scalar $\to$ vector output & $\LF\ge L_0/\sqrt{c}$,\ \ $\Lip\ge L_0/\sqrt{cK}$ & $n\eps^2\ge 2^{13}\log\frac{16}{\delta}$\\[2pt]
Thm.~\ref{thm:vecindep} & \ \ $+$ covariate-independent noise & $\Lip\ge L_0/\sqrt{c}$ & $n\eps^2\ge 2^{13}\log\frac{16}{\delta}$\\[2pt]
Thm.~\ref{thm:markov} & i.i.d.\ $\to$ Markov & $L_0/\sqrt{c}$ & $\gamma n\eps^2\ge2^{13}\log\frac{16}{\delta}$,\ $n\ge\frac{2^{10}\sqrt7Q}{\eps\sqrt\gamma}$\\[2pt]
Thm.~\ref{thm:beta} & i.i.d.\ $\to$ $\beta$-mixing & $L_0/\sqrt{c}$ & $n\eps^2\ge2^{13}r\log\frac{16}{\delta}$,\ $n\ge\frac{2^9\sqrt{6r}\,Q}{\eps}$,\ $\frac nr\beta(r)\le\frac\delta8$\\
\bottomrule
\end{tabular}}% the notes below are set to the width of the table
\leavevmode\copy0\par\medskip
\parbox{\wd0}{\footnotesize $Q$ and
the shared rate factor $L_0$ are defined in \eqref{eq:Q}. The exponential-concentration
row is proved in the companion paper \citet{PeterLC}. Here $c$ is the isoperimetric
(respectively exponential-concentration) constant, $\cbar=\sum_k\lambda_kc_k$ and
$\rho=\max_kc_k/\cbar$ the average constant and the heterogeneity ratio of an
$m$-component mixture, $K$ the output dimension, $\gamma$ the pseudo-spectral gap of
the chain, and $r$ the block length and $\beta(\cdot)$ the mixing coefficients of a
$\beta$-mixing sequence.}
\end{table*}

\paragraph{Scope and finite-sample conditions.} The extensions retain different structural
hypotheses. Mixture labels use one component-independent kernel $\nu(\cdot\,|\,x)$
(Assumption~\ref{ass:mix}); vector labels and predictors lie in $\mathbb{B}_2^K$
(Assumption~\ref{ass:vec}, Remark~\ref{rem:vecnorm}); and the Markov theorem assumes a
stationary chain on a Polish state space with labels drawn, conditionally independently
given the trajectory, from a single time-homogeneous kernel (Assumption~\ref{ass:markov});
the $\beta$-mixing theorem keeps that label model and drops the Markov property
(Assumption~\ref{ass:beta}).
The arguments use only metric concentration (Remark~\ref{rem:metric}). Table~\ref{tab:results}
records the additional finite-sample conditions: the Markov and $\beta$-mixing burn-ins are
capacity conditions, like the exponential-concentration condition of \citet{PeterLC}, whereas the
mixture condition controls the empirical component composition
(Remark~\ref{rem:rhonatural}). After Theorem~\ref{thm:master}, a reader
interested in one extension can read that section's slot verification independently.

\paragraph{Companion paper.} Gaussian-type concentration is relaxed in the companion paper
\citep{PeterLC}: under exponential concentration the threshold $L_0/\sqrt c$ survives under
the additional condition $Q\le61\,n$, which allows at most a constant factor of
overparametrization. For every $Q$ a weaker lower bound holds
\PLC{prop:lcbeyond}{Proposition~4.9}, and it is sharp up to an absolute factor for
arbitrarily large ratios $Q/n$ \PLC{rem:lcsharp}{Remark~4.10}; so some restriction on $Q/n$
is necessary, and the two concentration hypotheses lead to different laws of robustness.
Full-dimensional normalized log-concave covariates are covered, with a $\sqrt{\log d}$ loss
in the Lipschitz lower bound that the KLS conjecture would remove. That law is the scalar
i.i.d.\ instance of Theorem~\ref{thm:master} that changes only slot \emph{(S5)};
Remark~\ref{rem:slots} explains how. Sections~\ref{sec:prelim}
and~\ref{sec:skeleton} recall the framework of the companion paper. Its definitions and
the statements used here are restated with the companion's numbering, so that each
extension can be checked in place; their proofs, or primary citations, are given there and
are not repeated.
The exception is Theorem~\ref{thm:master}, which is proved again here because every law
of this paper is an instance of it.

\subsection{Related Work}\label{sec:related}
For two-layer networks with arbitrary weights, Bubeck, Li and Nagaraj \citep{BLN21}
conjectured a law of robustness on generic data: random sign labels, with inputs drawn
either uniformly from the unit sphere or from the Gaussian law with covariance $I_d/d$.
In a July 2026 preprint, \citet[Corollary~1.3]{Shmalo26} proves the conjecture up to one
logarithmic factor for every continuous piecewise-linear activation, when the inputs are
uniformly distributed on the unit sphere of $\R^d$ and $d\ge3$. This paper starts from the universal form \eqref{eq:BSlaw} of
Bubeck and Sellke \citep{BS21} (journal version \citep{BS23}) and removes, one at a
time, three of its structural hypotheses: a common isoperimetric constant for all mixture components,
scalar outputs, and independent samples. Their remark that a Poincar\'e inequality alone yields a
weaker law (\citep{BS21}, end of \S1.2) concerns the fourth hypothesis, Gaussian-type
concentration, which the companion paper \citep{PeterLC} relaxes. Without isoperimetry,
Wu, Huang and Zhang give two lower bounds for $[-1,1]$-valued predictors on inputs in the
unit ball of a norm that fit the data below the noise level by $\eps$. With probability
$1-\delta$, the first is distribution-free and of order $\eps n^{1/d}$ for $d\ge3$ once
$n\gtrsim\log(1/\delta)/\eps^2$ \citep[Theorem~3.9]{WHZ23}; the second is an
$\widetilde\Omega(\eps\sqrt{n/p})$ law for $J$-Lipschitz parametrizations with $WJ$
polynomially bounded \citep[Theorem~3.4]{WHZ23}. \PLCt{sec:related}{Section~1.2} states
both with their constants, notes a sample condition that the proof of the second requires
but its statement omits, and compares them with the $\sqrt{nd/Q}$ rate; the factor $d$ in
\eqref{eq:BSlaw} is what isoperimetry buys. By
\citep[Theorem~D.4 of arXiv:2202.11592v1]{WHZ23}, an $\eps$-fit below the noise level is
possible only with $p=\widetilde\Omega(n\eps^2)$ parameters, up to a factor
$\log(WJ/\eps)$. Proposition~\ref{prop:overparam} recalls the self-contained quantitative
form of this fact proved in \PLC{prop:overparam}{Proposition~3.12}, and
Proposition~\ref{prop:overparammarkov} below extends it to Markov covariates.

Architecture-specific analyses show that these universal lower bounds need not suffice
for robustness. In high-dimensional regression, \citet{BKM23} study the sensitivity
$\|z\|_2\,\|\nabla_z f(z)\|_2$ at a fresh test point $z$ of the model trained by gradient
descent. Under a nondegeneracy condition on a smooth activation, random features have
sensitivity growing at least like $n^{1/6}$ throughout their overparametrized regime
\citep[Theorem~4.5]{BKM23}, whereas the NTK model with an even activation and width
$n\lesssim k=O(d)$ has sensitivity at most $\sqrt{nd/p}$, the rate of the law, up to a
factor $\log k$ \citep[Theorem~5.4]{BKM23}; \PLC{sec:related}{Section~1.2} recalls the
precise hypotheses. \citet{KLS24} carry the law over to sparse networks, counting parameters effectively:
the count includes the mutual information between the data and the pruning mask.

For the vector squared loss, the closest comparison is the direct bias--variance law of
Das, Batra and Srivastava \citep{DBS24} for Bregman-divergence losses. In the numbering of
their journal version, their Theorem~3, applied with outputs and responses in the Euclidean
unit ball, as here ($\Omega=\mathbb{B}_2^K$, $\phi(u)=\|u\|^2$), and with compact inputs, gives a Lipschitz lower
bound with a $1/K$ prefactor (Eq.~(15)) under a sample condition of order
$K^2\log(10K/\delta)/\eps^2$; the $M^4K^3$ sample condition belongs to their regression
corollary for outputs in the cube $[-M,M]^K$ (Corollary~1 and Eq.~(46)).
Ours improves the prefactor to $1/\sqrt K$, removes the $K$-dependence from the
sample condition, and adds the $K$-free Frobenius form.
\citet[Corollary~1.7]{Shmalo26} gives a coordinatewise vector-output corollary for
two-layer piecewise-linear networks.

To the best of our knowledge, no prior work has established a Lipschitz-interpolation law of 
robustness for non-i.i.d. covariates. The closest results for dependent data address estimation 
or generalization risk.
The estimation-risk literature includes stability bounds for non-i.i.d.\ processes \citep{MR08}
and PAC-Bayes risk bounds for deep networks under dependence by Alquier and Kengne
\citep{AlquierKengne24}; Theorem~\ref{thm:markov}, in contrast, is a Lipschitz lower
bound for stationary Markov covariates at the i.i.d.\ rate.

%======================================================================
\section{Preliminaries}\label{sec:prelim}
%======================================================================

This section recalls the notation and toolbox of \PLCt{sec:prelim}{Section~2}; each recalled
statement carries the companion's number. Facts~\ref{fact:expx} and~\ref{fact:mcdiarmid},
Corollary~\ref{cor:sqmom} and Lemma~\ref{lem:subgmgf} do not appear in the companion;
Fact~\ref{fact:mcdiarmid} is cited, and the other three are proved here.

\subsection{Basic Notation}
Let $\norm{\cdot}$ denote the Euclidean norm (on $\R^d$ or $\R^K$, per context) and
$\mathbb{B}_2^K=\{v\in\R^K:\norm v\le1\}$ the unit ball in $\R^K$. For $f:\R^d\to\R^K$,
$\Lip(f)\coloneqq\sup_{x\ne x'}\norm{f(x)-f(x')}/\norm{x-x'}$, and for a vector-valued function 
$f=(f_1,\dots,f_K)$ we write $\LF(f)\coloneqq(\sum_{j=1}^K\Lip(f_j)^2)^{1/2}$; note
\begin{equation}\label{eq:frobop}
 \Lip(f)\;\le\;\LF(f)\;\le\;\sqrt K\,\Lip(f).
\end{equation}
Indeed, for any $x,x'$ we have
$\norm{f(x)-f(x')}^2=\sum_j(f_j(x)-f_j(x'))^2\le \sum_j \Lip(f_j)^2\norm{x-x'}^2
=\LF(f)^2\norm{x-x'}^2$, so $\Lip(f)\le\LF(f)$. Conversely $\Lip(f_j)\le\Lip(f)$ for each $j$
(coordinate projection is $1$-Lipschitz), whence $\LF(f)\le\sqrt K\Lip(f)$.

Two bookkeeping quantities recur in every statement below and are used globally: the
\emph{complexity term} $Q=p\log(48WJ/\eps)+\log(16/\delta)$ of \eqref{eq:Q}, and the
\emph{variance proxy} $v=c\Lip^2/d$ attached to a $c$-isoperimetric measure
(Definition~\ref{def:isop} below), the scale in which every pairing bound of
Section~\ref{sec:skeleton} is stated.

\subsection{Isoperimetry and Parametrized Classes}

\begin{definition}[$c$-isoperimetry, \citep{BS21}; \PLCh{def:isop}{Definition~2.1}]\label{def:isop}
A probability measure $\mu$ on $\R^d$ satisfies \emph{$c$-isoperimetry} if for every bounded
$L$-Lipschitz $f:\R^d\to\R$ and every $t\ge0$,
\begin{equation}\label{eq:isop}
 \Prob_{X\sim\mu}\big[|f(X)-\E_\mu f|\ge t\big]\;\le\;2\exp\!\Big(-\frac{d\,t^2}{2cL^2}\Big).
\end{equation}
We read the boundary case $c=0$ as the degenerate limit in which the right-hand side of
\eqref{eq:isop} is $0$ for every $t>0$; equivalently, $f=\E_\mu f$ holds $\mu$-a.s.\ for every
bounded Lipschitz $f$, i.e.\ $\mu$ is a Dirac mass. We denote by $v\coloneqq cL^2/d$ the 
\emph{variance proxy} attached to a $c$-isoperimetric measure, so that \eqref{eq:isop} reads
\[
 \Prob_{X\sim\mu}\big[|f(X)-\E_\mu f|\ge t\big]\;\le\;2\exp\!\Big(-\frac{t^2}{2v}\Big).
\]
\end{definition}

Note that $O(1)$-isoperimetry is not a narrow hypothesis. The canonical example is
the isotropic Gaussian $N(0,\tfrac1d \Id_d)$, via the Gaussian concentration inequality
\citep{Ledoux01,Ver26}. We record one closure property, elementary from
Definition~\ref{def:isop}: the pushforward of an $O(1)$-isoperimetric measure on $\R^d$
under an $L_0$-Lipschitz map $\R^d\to\R^d$ is again $O(1)$-isoperimetric, with the constant rescaled by $L_0^2$. Further
examples (the uniform laws on the sphere and on the solid cube, uniformly convex
potentials, and positively curved compact Riemannian manifolds) are referenced in
Appendix~\ref{app:toolbox}.

\begin{remark}[Metric probability spaces; cf.\ \PLCh{rem:metric}{Remark~2.2}]\label{rem:metric}
Definition~\ref{def:isop} uses only a metric. Hence
Theorems~\ref{thm:baseline}, \ref{thm:mix}, \ref{thm:vec},
\ref{thm:vecindep} and~\ref{thm:markov}, which use the domain only through this
concentration hypothesis, extend to a metric probability space $(M,d_M,\mu)$ (the setting
of \citep[Definition~3.3]{Peter}), with $\Lip$ taken with respect to $d_M$ and the
dimension factor treated as an effective parameter $d_{\mathrm{eff}}$. Peter's
concentration parameter corresponds to $c/d_{\mathrm{eff}}$ in the normalization of
Definition~\ref{def:isop}. Section~\ref{sec:markov} additionally requires $M$ to be
Polish.
\end{remark}

We use an uncentred version of the tail classes of \citet{Peter}.

\begin{definition}[$\alpha$-sub-exponential tail classes; cf.\ {\citep[Definition~2.3]{Peter}};
\PLCh{def:exptail}{Definition~2.3}]
\label{def:exptail}
For $\alpha,s>0$ and $R\ge1$, a real random variable $A$ belongs to the class
$\expTail^{\alpha}(R,s)$ if
\begin{equation}\label{eq:exptail}
 \Prob\big[|A|\ge t\big]\;\le\;2R\,\exp\!\big(-(t/s)^{\alpha}\big)
 \qquad\text{for all }t\ge0.
\end{equation}
We call \eqref{eq:exptail} a \emph{$\psi_\alpha$ tail} with scale $s$, following the usual
Orlicz terminology; $\alpha=2$ is sub-Gaussian and $\alpha=1$
sub-exponential. This paper uses only $\alpha=2$, the case of
Definition~\ref{def:isop}; the case $\alpha=1$ is the exponential concentration of the
companion paper \citep{PeterLC}.
\end{definition}

In this notation, Definition~\ref{def:isop} states that
$f(x)-\E_\mu f\in\expTail^{2}(1,\sqrt{2v})$
with $v=cL^2/d$, for every bounded $L$-Lipschitz $f$.

\begin{definition}[$(p,J,W)$-parametrization; \PLCh{def:param}{Definition~2.4}]\label{def:param}
A class $\cF$ of functions $\R^d\to\R^K$ ($K\ge1$) admits a \emph{$(p,J,W)$-parametrization} if
$\cF=\{f_w : w\in\cW\}$ for some $\cW\subseteq\R^p$ with $\operatorname{diam}(\cW)\le W$ in some
norm $|\cdot|$ on $\R^p$, and
\begin{gather*}
 \norm{f_w-f_{w'}}_\infty\;\coloneqq\;\sup_{x\in\R^d}\,\norm{f_w(x)-f_{w'}(x)}_2\;\le\;J\,|w-w'|
 \tcsep\text{for all }w,w'\in\cW .
\end{gather*}
We assume throughout $W,J\ge1$.
\end{definition}

For reference, the recurring global symbols, each defined at the place cited:

\begin{center}\footnotesize
\begin{tabular}{@{}lp{0.42\linewidth}p{0.25\linewidth}@{}}
\toprule
symbol & meaning & defined in\\
\midrule
$Q$ & complexity term $p\log(48WJ/\eps)+\log(16/\delta)$ & \eqref{eq:Q}\\
$v=c\Lip^2/d$ & variance proxy of a Lipschitz function & Definition~\ref{def:isop}\\
$v_F$;\ $v^\star$ & Frobenius proxy; proxy at the threshold $L^\star$, $n\eps^2/(2^{18}Q)$ & Lemma~\ref{lem:vecmgf}; \eqref{eq:vstar}\\
$\expTail^{\alpha}(R,s)$ & $\psi_\alpha$ tail class & Definition~\ref{def:exptail}\\
$\cbar$;\ $\rho=c_{\max}/\cbar$ & average isoperimetric constant; heterogeneity ratio & Assumption~\ref{ass:mix}\\
$\gamma$ & pseudo-spectral gap of the chain & Assumption~\ref{ass:markov}\\
(S0)--(S5) & slots of the master theorem & Theorem~\ref{thm:master}\\
\bottomrule
\end{tabular}
\end{center}

\subsection{Probabilistic Toolbox}\label{sec:toolbox}

We will use the following facts and elementary lemmas. Lemmas~\ref{lem:azuma}
and~\ref{lem:subgsq} are proved in \PLCt{app:toolbox}{Appendix~A}, and
Facts~\ref{fact:hoeffding}, \ref{fact:bernstein} and~\ref{fact:mcdiarmid} are used as
cited; the remaining proofs, where
not given inline, are collected in Appendix~\ref{app:toolbox}.

\begin{fact}[Hoeffding's lemma; {\citep[Lemma~2.2]{BLM13}};
\PLCh{fact:hoeffding}{Fact~2.5}]\label{fact:hoeffding}
If $V$ is a real random variable with $\E V=0$ and $V\in[a,b]$ almost surely, then
$\E e^{\lambda V}\le e^{\lambda^2(b-a)^2/8}$ for all $\lambda\in\R$.
\end{fact}

\begin{fact}[An elementary exponential inequality]\label{fact:expx}
For every $x\in\R$,\quad $e^{x}\;\le\;x+e^{x^{2}}$.
\end{fact}

\begin{fact}[One-sided Bernstein inequality; {\citep[Thm.~2.9 and Eq.~(2.10)]{BLM13}};
\PLCh{fact:bernstein}{Fact~2.6}]\label{fact:bernstein}
Let $U_1,\dots,U_n$ be independent with $\E U_i=0$, $U_i\le B$ a.s.\ and
$\sum_i\E U_i^2\le n\bar u$. Then for $t\ge0$,
\begin{equation}
 \Prob\!\left[\sum_i U_i\ge t\right] \le \exp\left(-\frac{t^2}{2(n\bar u+Bt/3)}\right).
\end{equation}
\end{fact}

\begin{fact}[Bounded differences {\citep[Thm.~6.2]{BLM13}}]\label{fact:mcdiarmid}
Let $Z_1,\dots,Z_n$ be independent random variables with values in a space $\mathcal Z$ and let a measurable
$\Phi:\mathcal Z^n\to\R$ satisfy
$|\Phi(z)-\Phi(z')|\le c_i$ whenever $z,z'$ differ only in the $i$-th coordinate. Then, for every $t>0$,
$\Prob[\Phi(\boldsymbol{Z})\ge\E\Phi(\boldsymbol{Z})+t]\le\exp(-2t^2/\sum_ic_i^2)$ with
$\boldsymbol{Z}=(Z_1,\dots,Z_n)$.
\end{fact}

\begin{lemma}[Conditionally centered bounded sums; \PLCh{lem:azuma}{Lemma~2.7}]\label{lem:azuma}
Let $(\mathcal G_i)_{i=0}^n$ be a filtration and let $V_1,\dots,V_n$ be random variables such
that $V_i$ is $\mathcal G_i$-measurable, $\E[V_i\,|\,\mathcal G_{i-1}]=0$ and $|V_i|\le B$
almost surely, where $B\ge0$. Then for every $s\ge0$, it holds that
$\Prob[\sum_{i=1}^n V_i\ge s]\le\exp\left(-\frac{s^2}{2nB^2}\right)$, where for $B=0$ the
right-hand side is read as $1$ if $s=0$ and as $0$ if $s>0$.
\end{lemma}

The pairing arguments need the second and fourth moments of a sub-Gaussian fluctuation
and two exponential moments of its square. We record the three conversions together.

\begin{lemma}[Moments and exponential moments from sub-Gaussian tails; \PLCh{lem:subgsq}{Lemma~2.9}]\label{lem:subgsq}
Consider a random variable $A\in\expTail^{2}(1,\sqrt{2v})$ for some $v>0$, i.e.\
$\Prob[|A|\ge t]\le 2e^{-t^2/(2v)}$ for all $t\ge0$. Then
\begin{enumerate}[label=(\alph*)]
 \item $\E\,e^{A^2/(4v)}\le 3$,
 \item $\E A^{2k}\le 2\,k!\,(2v)^k$ for all $k\ge1$,
 \item $\E\,e^{\theta A^2}\le 1+\frac{4\theta v}{1-2\theta v}$ for $0\le\theta<\tfrac1{2v}$.
\end{enumerate}
\end{lemma}

Part (b) gives the two moments used below.

\begin{corollary}[Moments of a squared sub-Gaussian fluctuation]\label{cor:sqmom}
If $\Prob[|a|\ge t]\le2e^{-t^2/(2v)}$ for all $t\ge0$ and some $v>0$, i.e.\
$a\in\expTail^{2}(1,\sqrt{2v})$, then we have $\E a^2\;\le\;4v$ and $\E a^4\;\le\;16v^2$.
\end{corollary}
\begin{proof}
Apply Lemma~\ref{lem:subgsq}~(b) with $k=1$ and with $k=2$, respectively.
\end{proof}

We also record the linear-exponent counterpart of Lemma~\ref{lem:subgsq}, needed once, at
slot \emph{(S5)} of Theorem~\ref{thm:vecindep}; its two-case proof mirrors that of
\PLCt{lem:keymaster}{Lemma~3.6}.

\begin{lemma}[Sub-Gaussian MGF]\label{lem:subgmgf}
Let $A\in\expTail^{2}(1,\sqrt{2v})$ for some $v>0$ and suppose $\E A=0$. Then
\[
 \E\,e^{\theta A}\;\le\;\exp\!\big(8\,\theta^{2}v\big)
 \qquad\text{for every }\theta\in\R.
\]
(For $v=0$, i.e.\ $A=0$ a.s., the bound holds trivially.)
\end{lemma}

%======================================================================
\section{The Modular Skeleton and a Quantitative Baseline}\label{sec:skeleton}
%======================================================================

This section recalls \PLCt{sec:skeleton}{Section~3}. The truncation reduction, the
noise-correlation decomposition and the parameter-net argument are adapted there from the
proofs of Lemma~2.1 and Theorems~2--3 of \citet{BS21}, with explicit product-MGF bounds and
the reduction stated through separate probabilistic conditions. The statements are
restated with the companion's numbering, and their proofs are not repeated. The exception
is Theorem~\ref{thm:master}, which is proved again in Section~\ref{sec:master}.

\subsection{The Regression Model}

We first fix the scalar i.i.d.\ model that supplies the baseline and the common residual
notation for Sections~\ref{sec:skeleton}--\ref{sec:mix}.

\begin{assumption}[Scalar i.i.d.\ model; \PLCh{ass:model}{Assumption~3.1}]\label{ass:model}
Suppose that $(x_i,y_i)_{i=1}^n$ are i.i.d.\ pairs in $\R^d\times[-1,1]$ with $x_i\sim\mu$. Write
$g(x)\coloneqq\E[y\,|\,x]$, and $z_i\coloneqq y_i-g(x_i)\in[-2,2]$ for the corresponding residuals. 
The expected noise is assumed to be non-zero:
\[
 \sigma^2\coloneqq\E\big[\Var[y\,|\,x]\big]=\E\,z_i^2\;\in(0,1].
\]
We fix an overfitting margin $\eps\in(0,\sigma^2]$ and a failure probability $\delta\in(0,1)$.
\end{assumption}

We will repeatedly use the truncation $\tau:\R\to[-1,1]$, $\tau(u)=\max(-1,\min(1,u))$.

\begin{lemma}[Truncation transfer; \PLCh{lem:trunc}{Lemma~3.2}]\label{lem:trunc}
For all $u,u'\in\R$, $y\in[-1,1]$ and $f,f':\R^d\to\R$:
\begin{gather*}
 |\tau(u)-y|\;\le\;|u-y|,\tcsep
 \Lip(\tau\circ f)\;\le\;\Lip(f),\tcsep
 \norm{\tau\circ f-\tau\circ f'}_\infty\;\le\;\norm{f-f'}_\infty .
\end{gather*}
\end{lemma}

Since $|y_i|\le1$, the first inequality shows that truncation can only decrease the
training error. Consequently it suffices to prove all lower bounds for $[-1,1]$-valued
functions; the bounds transfer verbatim to the original class because a fit by $f$ implies
a fit by $\tau\circ f$ and $\Lip(f)\ge\Lip(\tau\circ f)$.

\subsection{The Lemmas}

The first two lemmas control function-independent quantities.

\begin{lemma}[Empirical noise level; \PLCh{lem:noise}{Lemma~3.3}]\label{lem:noise}
Under Assumption~\ref{ass:model}, for every $\xi\in(0,1]$,
\[
 \Prob\Big[\frac1n\sum_{i=1}^n z_i^2<\sigma^2-\frac{\xi}{4}\Big]
 \;\le\;\exp\!\Big(-\frac{n\xi^2}{144}\Big).
\]
\end{lemma}

The two remaining function-independent sums are controlled in the following
distribution-free filtration form, which is the form in which they are used in every
theorem below. The conditioning $\sigma$-algebra $\cG_0$ is generated by the covariates, or,
for dependent data, by the whole trajectory.

\begin{lemma}[Global noise sums; \PLCh{lem:globalsums}{Lemma~3.4}]\label{lem:globalsums}
Let $K\ge1$, let $\cG_0$ be a $\sigma$-algebra, let $g:\R^d\to \mathbb{B}_2^K$ be measurable with
$(x_i)_{i\le n}$ $\cG_0$-measurable, and let $z_1,\dots,z_n\in2\mathbb{B}_2^K$ be random vectors
such that, with $\cG_i\coloneqq\sigma(\cG_0,z_1,\dots,z_i)$,
$\E[z_i\,|\,\cG_{i-1}]=0$ for each $i\le n$. Then for every $\eps>0$:
\begin{enumerate}[label=\emph{(\roman*)},leftmargin=2em,itemsep=1pt]
\item if $K=1$,
$\ \Prob\big[\,\big|\sum_{i}z_i\big|>\frac{n\eps}{16}\big]\le2e^{-n\eps^2/2048}$;
\item $\Prob\big[\sum_{i}\inner{z_i}{-g(x_i)}>\frac{n\eps}{16}\big]\le e^{-n\eps^2/2048}$.
\end{enumerate}
\end{lemma}

The preceding lemmas control sample-only events. The next lemma is deterministic, a vector
formulation of the loss expansion in the proof of \citet[Lemma~2.1]{BS21}: on every sample,
a fit below the noise level forces the pairing $\sum_i\inner{z_i}{f(x_i)-g(x_i)}$ above $\tfrac38 n\xi$. 
The master theorem (Theorem~\ref{thm:master}) bounds the same sum from above, with high probability 
and uniformly over a finite net. The two bounds are incompatible, so a below-noise fit will force a large 
Lipschitz constant.

\begin{lemma}[Overfitting decomposition; \PLCh{lem:decomp}{Lemma~3.5}]\label{lem:decomp}
Let $K\ge1$, let $f,g:\R^d\to\R^K$ be measurable, let
$(x_i,y_i)_{i\le n}\subset\R^d\times\R^K$, and set $z_i\coloneqq y_i-g(x_i)$. For all
$\sigma^2\ge0$ and $\xi>0$: if $\frac1n\sum_i\norm{z_i}^2\ge\sigma^2-\xi/4$ and
$\frac1n\sum_i \norm{f(x_i)-y_i}^2\le\sigma^2-\xi$, then
\[
 \sum_{i=1}^n \inner{z_i}{\,f(x_i)-g(x_i)}\;\ge\;\frac{3}{8}\,n\xi .
\]
\end{lemma}

The key probabilistic step bounds a centered noise--fluctuation product. We first state a
vector template whose MGF bound holds for every $\lambda\in\R$, not only on a bounded
range as for sub-exponential variables, then specialize it to scalar sub-Gaussian
fluctuations.

\begin{lemma}[Product MGF from square-exponential moments; unconditional form;
\PLCh{lem:keymaster}{Lemma~3.6}]
\label{lem:keymaster}
Let $K\ge1$ and let $A$ be an $\R^K$-valued random vector such that, for some $v>0$,
$M\ge1$ and constants $m_1>0$, $m_2\in(0,4]$,
\begin{equation}\label{eq:sqmom}\begin{gathered}
 \E\,e^{\norm A^2/(4v)}\;\le\;M
 \qquad\text{and}\tcsep
 \E\,e^{\theta\norm A^2}\;\le\;1+\frac{m_1\,\theta v}{1-m_2\,\theta v}
 \quad\text{for all }0\le\theta<\frac1{m_2v}.
\end{gathered}\end{equation}
Let $Z$ be an $\R^K$-valued random variable with $\norm Z\le2$ a.s.\ and $\E[Z\,|\,A]=0$.
Then for every $\lambda\in\R$,
\begin{gather*}
 \E\,e^{\lambda\inner ZA}\;\le\;\exp\big(C\,\lambda^2v\big),
 \tcsep
 C\;\coloneqq\;\max\Big\{\frac{2m_1}{1-m_2/8},\;4+16\log M\Big\}.
\end{gather*}
\end{lemma}

Applying Lemma~\ref{lem:keymaster} with the moment bounds of Lemma~\ref{lem:subgsq}
gives the scalar product MGF used in the baseline and mixture laws. The centered scalar
product is also controlled in the proof of \citet[Theorem~2]{BS21}, using sub-Gaussian
tails and stability under independent summation; the companion paper states the bound
explicitly in MGF form.

\begin{lemma}[Product MGF; key lemma; \PLCh{lem:key}{Lemma~3.7}]\label{lem:key}
Let $A\in\expTail^{2}(1,\sqrt{2v})$ (Definition~\ref{def:exptail}) for
some $v>0$, and let $Z$ be a real random variable with $|Z|\le2$ a.s.\ and
$\E[Z\,|\,A]=0$. Then for every $\lambda\in\R$,
\[
 \E\,e^{\lambda ZA}\;\le\;\exp\!\big(22\,\lambda^2v\big).
\]
(For $v=0$, i.e.\ $A=0$ a.s., the bound holds trivially.)
\end{lemma}

Uniformity over $\cF$ is obtained by discretizing the predictors below the candidate
Lipschitz threshold, following the proof of \citet[Theorem~3]{BS21}. The net preserves a
below-noise fit at cost $\eps/2$ and has entropy at most $p\log(48WJ/\eps)$.

\begin{lemma}[Discretization; \PLCh{lem:net}{Lemma~3.10}]\label{lem:net}
Let $\cF=\{f_w:w\in\cW\}$ admit a $(p,J,W)$-parametrization (Definition~\ref{def:param},
scalar or vector valued), let $\tau$ denote the relevant truncation (clipping to $[-1,1]$ in the
scalar case; the identity in the vector case of Section~\ref{sec:vec}, where $\cF$ is assumed
$\mathbb{B}_2^K$-valued). Let
$\mathrm{Lip}_\bullet\in\{\Lip,\LF\}$ be the Lipschitz functional under consideration,
$L\in(0,\infty]$, $\eps\in(0,1]$, and $S_L\coloneqq\{w\in\cW:\mathrm{Lip}_\bullet(\tau f_w)\le L\}$,
so that $S_\infty=\cW$. There exists a \emph{parameter net}
$\cN_L^{\cW}\subseteq S_L$ with
\[
 |\cN_L^{\cW}|\;\le\;\Big(\frac{48\,WJ}{\eps}\Big)^{p}
\]
such that for every $w\in S_L$ there is $w'\in\cN_L^{\cW}$ with
$\norm{\tau f_w-\tau f_{w'}}_\infty\le\eps/16$. Write
\[
 \cN_L\;\coloneqq\;\{\tau f_{u}:u\in\cN_L^{\cW}\}
\]
for the induced \emph{truncated function net}: every $f'\in\cN_L$ satisfies
$\mathrm{Lip}_\bullet(f')\le L$, and $|\cN_L|\le|\cN_L^{\cW}|\le(48WJ/\eps)^p$.
Moreover, on any sample $(x_i,y_i)_{i\le n}$ with $\norm{y_i}\le1$ for all $i$: if some
$w\in S_L$ satisfies
$\frac1n\sum_i\norm{\tau f_w(x_i)-y_i}^2\le\sigma^2-\eps$, then $w'\in\cN_L^{\cW}$ as
above may be chosen so that $f'\coloneqq\tau f_{w'}\in\cN_L$ satisfies
$\frac1n\sum_i\norm{f'(x_i)-y_i}^2\le\sigma^2-\eps/2$.
\end{lemma}

By Lemma~\ref{lem:net}, either net has logarithmic size at most
$p\log(48WJ/\eps)=Q-\log(16/\delta)$. Hence tail bounds $e^{-E}$ at the net points, with
$E\ge Q$, sum over the net to at most $\delta/16$:

\begin{corollary}[Net accounting; \PLCh{cor:netsum}{Corollary~3.11}]\label{cor:netsum}
Let $\eps\in(0,1]$, $\delta\in(0,1)$, let $Q = p\log\!\Big(\tfrac{48\,WJ}{\eps}\Big) + \log\Big(\tfrac{16}{\delta}\Big)$
be as in \eqref{eq:Q}, and let
$\cN$ be the truncated function net $\cN_L$ or the parameter net $\cN_L^{\cW}$ of
Lemma~\ref{lem:net}, for any $L\in(0,\infty]$. Then for every
$E\ge Q$,
\[
 |\cN|\,e^{-E}\;\le\;e^{-(E-Q)}\,\frac{\delta}{16}\;\le\;\frac{\delta}{16} .
\]
\end{corollary}

The laws below constrain fits below the noise level, and such fits need not exist. The next
proposition shows that, with high probability, they require $Q>n\eps^2/1024$.
Remark~\ref{rem:nonvacuous} uses it to interpret the sample conditions, and
Proposition~\ref{prop:overparammarkov} extends it to Markov covariates.

\begin{proposition}[Necessity of overparametrization; \PLCh{prop:overparam}{Proposition~3.12};
cf.\ {\citep[Theorem~D.4 of arXiv:2202.11592v1]{WHZ23}}]
\label{prop:overparam}
Let Assumption~\ref{ass:model} hold and let $\cF$ admit a $(p,J,W)$-parametrization of
scalar Borel measurable functions. If $n\eps^2\ge1024\,Q$, with $Q$ as in \eqref{eq:Q}, then with
probability at least $1-3e^{-n\eps^2/2048}$, simultaneously for all $w\in\cW$:
\[
 \frac1n\sum_{i=1}^n\big(f_w(x_i)-y_i\big)^2\;>\;\sigma^2-\eps .
\]
\end{proposition}

\begin{remark}[The meaningful regime; \PLCh{rem:nonvacuous}{Remark~3.13}]\label{rem:nonvacuous}
Proposition~\ref{prop:overparam} shows that, for classes of Borel measurable functions,
except with probability $3e^{-n\eps^2/2048}$, a below-noise fit requires
$Q>n\eps^2/1024$. We call this the
\emph{meaningful regime}. It is used only to interpret the results, not as a hypothesis.
\end{remark}

\subsection{A Master Theorem}\label{sec:master}

The six laws of this paper and the exponential-concentration law of the companion paper
\citep{PeterLC} share one deterministic event algebra, inherited from
\citep[Theorem~2]{BS21}. Theorem~\ref{thm:master} is \PLC{thm:master}{Theorem~3.14}, stated there in
the generality needed here. We repeat its proof because every law of this paper is an
instance of it and the proof of Theorem~\ref{thm:beta} reuses its forced-pairing step.

The theorem splits the failure probability into six slots \emph{(S0)}--\emph{(S5)}, so each
law need only verify the slots its data model changes. The function-independent failures
\emph{(S0)}--\emph{(S3)} are charged once, never multiplied by the net size; only
\emph{(S4)} and \emph{(S5)} may involve the covering number. Two features serve single
extensions. The latent centring index $(k_i)$ is trivial except for mixtures. And the
theorem uses no property of the probability space beyond its carrying the data: the proof
of Theorem~\ref{thm:beta} adds independent uniform variables to the space to apply
Berbee's coupling (Fact~\ref{fact:berbee}), and slot \emph{(S0)} charges the probability
that the coupling fails. In every other law the event $\cC$ of the theorem is the whole
space, and \emph{(S0)} is trivial.

All these instantiations take the Lipschitz threshold
$L^\star=\frac{\eps}{2^9}\sqrt{nd/(c_\bullet Q)}$ for the concentration constant
$c_\bullet$ of the theorem at hand, so the induced variance proxy is
always
\begin{equation}\label{eq:vstar}
 v^\star\;\coloneqq\;\frac{c_\bullet\,(L^\star)^2}{d}\;=\;\frac{n\eps^2}{2^{18}\,Q},
\end{equation}
independently of $c_\bullet$.

\begin{theorem}[Master law of robustness; \PLCh{thm:master}{Theorem~3.14}]\label{thm:master}
Let $K\ge1$, let $\cF=\{f_w:w\in\cW\}$ admit a $(p,J,W)$-parametrization
(Definition~\ref{def:param}), let $\mathrm{Lip}_\bullet$ and $\tau$ be as in
Lemma~\ref{lem:net}, and suppose $\tau f_w$ is $\mathbb{B}_2^K$-valued for every $w\in\cW$. Let
$(x_i,y_i)_{i\le n}$, together with a latent index $(k_i)_{i\le n}\in \Lambda^n$,
be defined on a common probability space, with $y_i\in \mathbb{B}_2^K$ almost surely; let $g:\R^d\to \mathbb{B}_2^K$ be
measurable, $z_i\coloneqq y_i-g(x_i)$, $\sigma^2>0$, $\eps\in(0,1]$ with
$\eps\le\sigma^2$, and $\delta\in(0,1)$. For $L^\star>0$, let $\cN\coloneqq\cN_{L^\star}$ be the truncated function net of
Lemma~\ref{lem:net}, and let $Q$ be as in \eqref{eq:Q}, so that
$\log|\cN|\le Q-\log(16/\delta)$. Put
\begin{gather*}
 G_1\coloneqq\Big\{\tfrac1n\sum_i\norm{z_i}^2\ge\sigma^2-\tfrac\eps8\Big\},
 \tcsep
 G_3\coloneqq\Big\{\sum_i\inner{z_i}{-g(x_i)}\le\tfrac{n\eps}{16}\Big\},
\end{gather*}
\[
 G_2\coloneqq\Big\{\Big|\sum_i\inner{z_i}{c_{k_i}}\Big|\le\tfrac{n\eps}{16}
 \ \text{ for every family }(c_\ell)_\ell\subset \mathbb{B}_2^K\Big\}.
\]
Suppose there are measurable events $\cA$ and $\cC$, and centring vectors
$m^{(\ell)}(f')\in \mathbb{B}_2^K$ for each $f'\in\cN$, such that, writing
$a_i(f')\coloneqq f'(x_i)-m^{(k_i)}(f')$, it holds for the following six slots:
\begin{enumerate}[label=\emph{(S\arabic*)},start=0,leftmargin=3.2em,itemsep=1pt]
\item $\Prob[\cC^c]\le\delta/8$;
\item $\Prob[G_1^c\cap\cC]\le\delta/4$;
\item $\Prob[G_2^c\cap\cC]\le\delta/4$;
\item $\Prob[G_3^c\cap\cC]\le\delta/8$;
\item $\Prob[\cA^c\cap\cC]\le\delta/8$;
\item $\displaystyle\sum_{f'\in\cN}
 \Prob\Big[\Big\{\sum_i\inner{z_i}{a_i(f')}\ge\tfrac{n\eps}{16}\Big\}\cap\cC\cap\cA\Big]
 \le\delta/8$.
\end{enumerate}
Then with probability at least $1-\delta$, it holds simultaneously for all $w\in\cW$: 
\begin{equation*}
  \frac1n\sum_i\norm{f_w(x_i)-y_i}^2\le\sigma^2-\eps \quad \Longrightarrow \quad \mathrm{Lip}_\bullet(f_w)>L^\star.
\end{equation*}
\end{theorem}
\begin{proof}
\emph{Reduction to the net.} Suppose some $w\in\cW$ has
$\frac1n\sum_i\norm{f_w(x_i)-y_i}^2\le\sigma^2-\eps$ and
$\mathrm{Lip}_\bullet(f_w)\le L^\star$. Since $\norm{y_i}\le1$, the reduction $\tau$ does
not increase the loss and does not increase $\mathrm{Lip}_\bullet$
(Lemma~\ref{lem:trunc}), so
$w\in S_{L^\star}$ and $\tau f_w$ fits at level
$\sigma^2-\eps$; by Lemma~\ref{lem:net} there is $w'\in\cN_{L^\star}^{\cW}$ such that
$f'\coloneqq\tau f_{w'}\in\cN$ is $\mathbb{B}_2^K$-valued, fits at level $\sigma^2-\eps/2$, and satisfies
$\mathrm{Lip}_\bullet(f')\le L^\star$.

\emph{A below-noise fit forces the pairing event.} Fix $f'\in\cN$ and work on
$G_1\cap G_2\cap G_3$; we show that if $f'$ fits at level $\sigma^2-\eps/2$, then the
\emph{pairing event} $\{\sum_i\inner{z_i}{a_i(f')}\ge\frac{n\eps}{16}\}$ of \emph{(S5)} occurs. The hypothesis of Lemma~\ref{lem:decomp} with
$\xi=\eps/2$ is exactly $G_1$, so a fit of $f'$ at level $\sigma^2-\eps/2$ gives
$\sum_i\inner{z_i}{f'(x_i)-g(x_i)}\ge\frac{3n\eps}{16}$. Splitting along the centring,
\begin{tcmultline}
 \sum_i\inner{z_i}{f'(x_i)-g(x_i)}
 =\sum_i\inner{z_i}{a_i(f')}\tcbr
 +\sum_i\inner{z_i}{m^{(k_i)}(f')}
 +\sum_i\inner{z_i}{-g(x_i)},
\end{tcmultline}
where the second sum is at most $\frac{n\eps}{16}$ in absolute value on $G_2$ (the family
$(m^{(\ell)}(f'))_\ell$ lies in $\mathbb{B}_2^K$) and the third is at most $\frac{n\eps}{16}$ on
$G_3$. Hence $\sum_i\inner{z_i}{a_i(f')}\ge\frac{3n\eps}{16}-\frac{2n\eps}{16}
=\frac{n\eps}{16}$.

\emph{Accounting.} Consequently the event that the conclusion fails for some $w\in\cW$ is
contained in
\begin{tcmultline}
 \cC^c\;\cup\;(G_1^c\cap\cC)\;\cup\;(G_2^c\cap\cC)\;\cup\;(G_3^c\cap\cC)\tcbr
 \;\cup\;(\cA^c\cap\cC)\;\cup\;
 \bigcup_{f'\in\cN}\Big(\Big\{\sum_i\inner{z_i}{a_i(f')}\ge\tfrac{n\eps}{16}\Big\}
 \cap\cC\cap\cA\Big),
\end{tcmultline}
whose probability is at most
$\frac\delta8+\frac\delta4+\frac\delta4+\frac\delta8+\frac\delta8+\frac\delta8=\delta$ by
(S0)--(S5).
\end{proof}

\begin{remark}[How each law fills the slots]\label{rem:slots}
The table lists, for each law, only where its verification of the slots of
Theorem~\ref{thm:master} departs from that of Theorem~\ref{thm:baseline}, the scalar
i.i.d.\ case, which is carried out in the proof of \PLC{thm:baseline}{Theorem~3.15}.
Each proof below verifies every slot, either directly or by reference to another proof
in this paper. In every theorem except Theorem~\ref{thm:beta}, $\cC=\Omega$; in
Theorem~\ref{thm:beta}, $\cC$ is the Berbee agreement event on an enlarged probability
space.

\smallskip
\begin{center}
{\small
\begin{tabular}{@{}p{0.27\linewidth}p{0.68\linewidth}@{}}
\toprule
Law & Departures from baseline slots\\
\midrule
Thm.~\ref{thm:baseline} (baseline) & None.\\[2pt]
\citet{PeterLC} (exponential) & Capped two-branch pairing at (S5).\\[2pt]
Thm.~\ref{thm:mix} (mixture) & Latent $k_i$; component sums at (S2); composition event at (S4); componentwise centering/averaged proxy at (S5).\\[2pt]
Thm.~\ref{thm:vec} (vector) & Empirical noise at (S1) via $\norm{z_i}^2$; vector noise sum at (S2); Frobenius pairing at (S5).\\[2pt]
Thm.~\ref{thm:vecindep} (independent-noise vector) & Empirical noise at (S1) via $\norm{z_i}^2$; vector noise sum at (S2); direct Euclidean pairing at (S5).\\[2pt]
Thm.~\ref{thm:markov} (Markov) & Trajectory empirical-noise event at (S1); net-indexed trajectory event at (S4); conditional forms of (S2), (S3), and (S5).\\[2pt]
Thm.~\ref{thm:beta} ($\beta$-mixing) & Berbee agreement event at (S0) on an enlarged space; blocked empirical-noise event at (S1); net-indexed blocked trajectory event at (S4); conditional forms of (S2), (S3), and (S5).\\
\bottomrule
\end{tabular}
}
\end{center}

The exponential-concentration law of \citet{PeterLC} verifies the slots with $K=1$, trivial
latent index and $\cC=\cA=\Omega$; slots \emph{(S1)}--\emph{(S3)} are those of
Theorem~\ref{thm:baseline}, and only \emph{(S5)} changes. Under exponential concentration
a quadratic bound on the log-MGF of the residual--fluctuation product holds, uniformly over
the tail class, only on a bounded range of $\lambda$ \PLC{rem:lccap}{Remark~4.5}, so the pairing tail has a quadratic and a linear branch, and the capacity
condition $n\ge Q/61$ lets the linear branch absorb the covering number through
Corollary~\ref{cor:netsum}. The threshold $L^\star$ and the variance proxy \eqref{eq:vstar} are
those of Theorem~\ref{thm:baseline}.
\end{remark}

\subsection{The Baseline Theorem}

Filling the master theorem with the original i.i.d., scalar, $c$-isoperimetric ingredients
recovers the Bubeck--Sellke law, with the same threshold $L^\star$ used by all later
sections. This is \PLC{thm:baseline}{Theorem~3.15}, which proves it and compares its
constants with those of \citet[Theorem~3]{BS21}. It is the reference point against which
the extensions of this paper are compared.

\begin{theorem}[Law of robustness; \PLCh{thm:baseline}{Theorem~3.15}; cf.\ {\citep[Theorem~3]{BS21}}]\label{thm:baseline}
Let Assumption~\ref{ass:model} hold with $\mu$ $c$-isoperimetric for some $c>0$, and let
$\cF$ admit a $(p,J,W)$-parametrization of scalar functions. If
\[
 n\,\eps^{2}\;\ge\;2^{12}\,\log\!\Big(\frac{16}{\delta}\Big),
\]
then with probability at least $1-\delta$, simultaneously for all $w\in\cW$:
\begin{tcmultline}
 \frac1n\sum_{i=1}^n\big(f_w(x_i)-y_i\big)^2\;\le\;\sigma^2-\eps
 \tcsep\Longrightarrow\qquad
 \Lip(f_w)\;\ge\;\frac{\eps}{2^{9}}\,\sqrt{\frac{n\,d}{c\,Q}}\;\eqqcolon\;L^\star .
\end{tcmultline}
\end{theorem}

\begin{remark}[Measurability of the uniform event; cf.\ \PLCh{rem:measurable}{Remark~3.16}]\label{rem:measurable}
Put $a\coloneqq\sigma^2-\eps$ and $R_f\coloneqq n^{-1}\sum_i(f(x_i)-y_i)^2$. The
conclusion of Theorem~\ref{thm:baseline} concerns the intersection
\[
 \mathcal U\coloneqq\bigcap_{w\in\cW}
 \{R_{f_w}\le a\Longrightarrow\Lip(f_w)\ge L^\star\}
\]
over the uncountable index set $\cW$. This event might not be measurable. Each proof of a
law, that of \PLCt{thm:baseline}{Theorem~3.15} and every proof below,
constructs a \emph{measurable}
event $H\subseteq\mathcal U$ with $\Prob[H]\ge1-\delta$. In the notation of
Theorem~\ref{thm:master}, the accounting step of its proof shows this for the finite
intersection of measurable events
\[
 H\coloneqq\cC\cap\cA\cap G_1\cap G_2\cap G_3\cap
 \bigcap_{f'\in\cN}\Big\{\sum_i\inner{z_i}{a_i(f')}<\tfrac{n\eps}{16}\Big\}.
\]
In Theorem~\ref{thm:beta}, $\cC$ is the Berbee agreement event, which lives on an
enlarged probability space; there $H$ is taken without the factor $\cC$, so that it is
an event of the data alone and its probability transfers to the original space (see the
end of that proof). Measurability of $\mathcal U$ itself is neither claimed nor needed.
\PLCt{app:nonvac}{Appendix~B} shows that $\mathcal U$ is Borel whenever $\cW$ is
$\sigma$-compact.
\end{remark}

%======================================================================
\section{A Sharper Law for Heterogeneous Mixtures}\label{sec:mix}
%======================================================================

The mixture statement in \citep[Theorem~3]{BS21} requires every component
to satisfy $c$-isoperimetry with one common $c$, which is effectively the worst-case constant
$c_{\max}$ when components are heterogeneous. We show that the correct constant in the rate is
the weighted average $\cbar$. The component count enters our theorem only through a function-independent sample condition of the same type as in \citep{BS21}; the price of averaging is a
composition-typicality condition in the heterogeneity ratio $\rho=c_{\max}/\cbar$.

A separate line of work in functional inequalities asks when the \emph{mixture law itself}
inherits a Poincar\'e or log-Sobolev inequality from its components. The answers need
hypotheses that tie the components together, such as overlap, transport, or $\chi^2$-type
bounds \citep{ChafaiMalrieu10,Schlichting19,ChenChewiNilesWeed21}. Theorem~\ref{thm:mix}
neither assumes nor proves such an inequality for the mixture law $\mu$; components with
no overlap are therefore admissible.

\begin{assumption}[Mixture model]\label{ass:mix}
Let $m\in\mathbb N$, let $\lambda=(\lambda_1,\dots,\lambda_m)$ be a probability vector, and let
$\mu_k$ be a $c_k$-isoperimetric probability measure on $\R^d$ for each $k\le m$, with
$c_k\in[0,\infty)$. The data $(k_i,x_i,y_i)_{i=1}^n$ are i.i.d.\ with
\begin{gather*}
 k_i\sim\lambda,\qquad x_i\,|\,k_i\sim\mu_{k_i},\tcsep
 y_i\,|\,(x_i,k_i)\sim\nu(\cdot\,|\,x_i)\ \text{ supported in }[-1,1],
\end{gather*}
i.e.\ the label distribution depends on the covariate only. The component label $k_i$ is a
\emph{latent} variable of the generative model: it enters the analysis only through the
function-independent control of the per-component means (the component-count condition and
Lemma~\ref{lem:compsum}), is never an input to the predictor $f$, and need not be observed;
the conclusion of Theorem~\ref{thm:mix} concerns fits $f(x_i)$ of the covariates alone. Set
$\mu\coloneqq\sum_k\lambda_k\mu_k$,
$g(x)\coloneqq\E[y|x]$, $z_i\coloneqq y_i-g(x_i)$, $\sigma^2\coloneqq\E\Var[y|x]\in(0,1]$, $\eps\in(0,\sigma^2]$, and
\begin{gather*}
 \cbar\coloneqq\sum_{k=1}^m\lambda_k c_k>0,\tcsep
 c_{\max}\coloneqq\max_{k\le m}c_k,\qquad \rho\coloneqq\frac{c_{\max}}{\cbar}\ \ge1 .
\end{gather*}
\end{assumption}

Two ingredients of the skeleton change. First, the pairing bound must produce the
averaged scale $\cbar$; the proof of Theorem~\ref{thm:mix} does so by conditioning on the
component assignments and applying Lemma~\ref{lem:key} at the per-component scales,
uncapped, on a composition-typicality event (slot \emph{(S4)} of
Theorem~\ref{thm:master}).

Second, the component means must be controlled by function-independent events; here we follow
\citep{BS21}.

\begin{lemma}[Component noise sums; cf.\ the proof of {\citep[Theorem~2]{BS21}}]\label{lem:compsum}
Under Assumption~\ref{ass:mix}, let $S_\ell\coloneqq\{i\le n: k_i=\ell\}$ and
$S^z_\ell\coloneqq\sum_{i\in S_\ell}z_i$. Then for every $\xi>0$,
\[
 \Prob\Big[\sum_{\ell=1}^m\big|S^z_\ell\big|\ge n\xi\Big]
 \;\le\;2m\exp\!\Big(-\frac{n\xi^2}{8m}\Big).
\]
\end{lemma}
\begin{proof}
Condition on the component assignments $(k_i)_{i\le n}$ and the covariates; the $z_i$ are then
independent, centered, in $[-2,2]$. Empty components ($S_\ell=\emptyset$) contribute
$S^z_\ell=0$ to the sum, so only nonempty components matter. By Cauchy--Schwarz,
$\sum_{\ell:S_\ell\ne\emptyset}\sqrt{|S_\ell|}\le\sqrt{m\sum_\ell|S_\ell|}=\sqrt{mn}$, so if
$|S^z_\ell|<\xi\sqrt{n/m}\cdot\sqrt{|S_\ell|}$ for every \emph{nonempty} $\ell$ then
$\sum_\ell|S^z_\ell|<\xi\sqrt{n/m}\cdot\sqrt{mn}=n\xi$. By Lemma~\ref{lem:azuma} ($B=2$,
applied to $(\pm z_i)_{i\in S_\ell}$) conditionally on each nonempty component,
$\Prob\big[|S^z_\ell|\ge t\sqrt{|S_\ell|}\big]\le2e^{-t^2\,|S_\ell|/(8|S_\ell|)}=2e^{-t^2/8}$,
and the union bound over the at most $m$ nonempty components with $t=\xi\sqrt{n/m}$ gives the
claim.
\end{proof}

We now fill Theorem~\ref{thm:master} using per-component centering:
Lemma~\ref{lem:compsum} controls slot \emph{(S2)}, a Bernstein bound controls the
composition-typicality event of slot \emph{(S4)}, and Lemma~\ref{lem:key}, applied
conditionally on the component assignments, supplies slot \emph{(S5)} at the averaged
scale $\cbar$.

\begin{theorem}[Law of robustness with averaged isoperimetric constant]\label{thm:mix}
Let Assumption~\ref{ass:mix} hold and let $\cF$ admit a $(p,J,W)$-parametrization of scalar
functions. If
\[
 n\,\eps^{2}\;\ge\;2^{12}\,m\,\log\!\Big(\frac{16m}{\delta}\Big)
 \qquad\text{and}\qquad
 n\;\ge\;\frac{\rho-1}{7}\,\log\!\Big(\frac{8}{\delta}\Big),
\]
with $Q$ as in \eqref{eq:Q}, then with probability at least $1-\delta$, simultaneously for all
$w\in\cW$:
\begin{tcmultline}
 \frac1n\sum_{i=1}^n\big(f_w(x_i)-y_i\big)^2\le\sigma^2-\eps
 \tcsep\Longrightarrow\qquad
 \Lip(f_w)\;\ge\;\frac{\eps}{2^{9}}\,\sqrt{\frac{n\,d}{\cbar\,Q}}\;\eqqcolon\;L^\star.
\end{tcmultline}
(The second condition involves no $Q$; in the homogeneous case $\rho=1$ it reads $n\ge0$
and is void.)
\end{theorem}
\begin{proof}
We verify the slots of Theorem~\ref{thm:master} with $K=1$, $\mathrm{Lip}_\bullet=\Lip$,
$\tau$ the clipping to $[-1,1]$, latent index $(k_i)$ the component labels of
Assumption~\ref{ass:mix}, and $\cC$ the full space, so that \emph{(S0)} holds with zero
failure probability. Let $\cN\coloneqq\cN_{L^\star}$, take the centring vectors
$m^{(\ell)}(f')\coloneqq\E_{\mu_\ell}f'\in[-1,1]$ for $\ell\le m$, so that
$a_i(f')=f'(x_i)-m^{(k_i)}(f')$, and write $v_\ell(f')\coloneqq c_\ell\Lip(f')^2/d$,
$\vbar(f')\coloneqq\cbar\Lip(f')^2/d\le\vbar^\star\coloneqq\cbar(L^\star)^2/d
=\frac{n\eps^2}{2^{18}Q}$. 
Moreover, we define the event 
\[
 \cA\;\coloneqq\;\Big\{\sum_{i=1}^n c_{k_i}\;\le\;8\,n\,\cbar\Big\},
\]
which is measurable with respect to $(k_i)_{i\le n}$.
On $\cA$, we have
\begin{gather*}
 \sum_{i=1}^n v_{k_i}(f')\;=\;\frac{\Lip(f')^2}{d}\sum_{i=1}^n c_{k_i}
 \;\le\;8\,n\,\vbar(f')\tcsep\text{simultaneously for every }f'\in\cN .
\end{gather*}
For a family $(u_\ell)_{\ell\le m}\subset[-1,1]$ (the family denoted $(c_\ell)$ in
Theorem~\ref{thm:master}, renamed here to avoid collision with the isoperimetric
constants) we have $\sum_iz_iu_{k_i}=\sum_\ell u_\ell S^z_\ell$, with $S_\ell$,
$S^z_\ell$ as in Lemma~\ref{lem:compsum}; the supremum of
$\big|\sum_\ell u_\ell S^z_\ell\big|$ over such families, attained at
$u_\ell=\operatorname{sign}(S^z_\ell)$, equals $\sum_\ell|S^z_\ell|$, so
$G_2=\{\sum_\ell|S^z_\ell|\le\frac{n\eps}{16}\}$.

\emph{(S1) and (S3).} Under Assumption~\ref{ass:mix} the triples $(k_i,x_i,y_i)$ are
i.i.d., so the pairs $(x_i,y_i)$ are i.i.d.\ with $x_i\sim\mu=\sum_k\lambda_k\mu_k$ and
$\E z_i^2=\E\Var[y|x]=\sigma^2$; thus Assumption~\ref{ass:model} holds for $(x_i,y_i)$ and
Lemma~\ref{lem:noise} applies verbatim: with $\xi=\eps/2$,
\[ \Prob[G_1^c]\le e^{-n\eps^2/576}\le(\delta/16)^{3}\le\delta/4, \]
where the second inequality uses the first sample condition $n\eps^2\ge2^{12}m\log(16m/\delta)\ge2^{12}\log(16/\delta)$ (take $m\ge1$).
For \emph{(S3)}:
conditionally on $(x_i,k_i)_{i\le n}$ the $z_i$ are independent and centered, so
Lemma~\ref{lem:globalsums}(ii) (with $\cG_0=\sigma((x_i,k_i)_{i\le n})$) gives
$\Prob[G_3^c]\le e^{-n\eps^2/2048}\le\delta/16\le\delta/8$, again using the first sample condition.

\emph{(S2).} By Lemma~\ref{lem:compsum} ($\xi=\eps/16$) and the first sample condition,
$\Prob[G_2^c]\le2me^{-n\eps^2/(2048m)}\le2m\cdot\frac{\delta}{16m}=\frac\delta8\le\frac\delta4$.

\emph{(S4).} Set $V_i\coloneqq c_{k_i}-\cbar$ and $B\coloneqq c_{\max}-\cbar$. The $V_i$
are i.i.d.\ with $\E V_i=0$, $V_i\le B$ almost surely, and
\[
 \E V_i^2\;=\;\E\big[c_{k_1}^2\big]-\cbar^2\;\le\;c_{\max}\,\E\big[c_{k_1}\big]-\cbar^2
 \;=\;\cbar\,B .
\]
If $\rho=1$ then $B=0$; moreover $\sum_{\ell}\lambda_\ell(\cbar-c_\ell)=0$ with
nonnegative summands forces $c_\ell=\cbar$ for every $\ell$ with $\lambda_\ell>0$, so
$\sum_ic_{k_i}=n\cbar$ almost surely and $\Prob[\cA^c]=0$, while the second sample
condition reads $n\ge0$. If $\rho>1$ then $B>0$, and Fact~\ref{fact:bernstein} applied to
$(V_i)$ with $t=7n\cbar$ and $\bar u=\cbar\,B $ gives
\begin{multline*}
 \Prob\Big[\sum_{i=1}^nV_i\ge7n\cbar\Big]
 \;\le\;\exp\!\Big(-\frac{(7n\cbar)^2}{2\big(n\cbar B+\tfrac13\,B\cdot7n\cbar\big)}\Big)\\
 \;=\;\exp\!\Big(-\frac{147}{20}\,\frac{n\cbar}{B}\Big)
 \;\le\;\exp\!\Big(-\frac{7n}{\rho-1}\Big)\;\le\;\frac{\delta}{8},
\end{multline*}
using $\frac{147}{20}\ge7$, $\cbar/B=\frac1{\rho-1}$, and the second sample condition in
the last step. Since $\sum_iV_i=\sum_ic_{k_i}-n\cbar$, we have
$\cA^c=\{\sum_iV_i>7n\cbar\}\subseteq\{\sum_iV_i\ge7n\cbar\}$, so slot
\emph{(S4)} holds.

\emph{(S5).} Fix $f'\in\cN$; it is $[-1,1]$-valued with $\Lip(f')\le L^\star$.
Throughout this step, we bound the intersection
$\{\sum_iz_ia_i(f')\ge\frac{n\eps}{16}\}\cap\cA$ per net point; the failure probability
$\Prob[\cA^c]$ was charged once, in \emph{(S4)}, and is never multiplied by $|\cN|$.
Condition
on $\cG\coloneqq\sigma\big((k_i)_{i\le n}\big)$. On the atom $\{(k_i)_{i\le n}=\kappa\}$,
of probability $\prod_i\lambda_{\kappa_i}$, the product form of the sample law in
Assumption~\ref{ass:mix} leaves the conditional law
$\bigotimes_{i\le n}\mu_{\kappa_i}(dx_i)\,\nu(dy_i\,|\,x_i)$, and the centring is frozen:
$a_i(f')=f'(x_i)-m^{(\kappa_i)}(f')$ with deterministic $m^{(\kappa_i)}(f')$, so each
factor $e^{\theta z_ia_i(f')}$ is a function of $(x_i,y_i)$ alone. Hence, for every
$\theta\in\R$, almost surely
\[
 \E\big[e^{\theta\sum_iz_ia_i(f')}\,\big|\,\cG\big]
 \;=\;\prod_{i=1}^n\E\big[e^{\theta z_ia_i(f')}\,\big|\,k_i\big].
\]
Conditionally on $k_i=\ell$ (any $\ell$ with $\lambda_\ell>0$), the pair $(x_i,y_i)$ has
law $\mu_\ell(dx)\,\nu(dy\,|\,x)$. If $v_\ell(f')=0$, then $c_\ell=0$ or $\Lip(f')=0$, and
in either case $f'=\E_{\mu_\ell}f'$ holds $\mu_\ell$-a.s.\ (by Definition~\ref{def:isop}
with its reading of $c=0$, or because $f'$ is constant); hence $a_i(f')=0$ almost surely
under this conditional law, and
$\E\big[e^{\theta z_ia_i(f')}\,\big|\,k_i=\ell\big]=1=e^{22\theta^2v_\ell(f')}$ for every
$\theta\in\R$. Otherwise the fluctuation $a_i(f')$ has sub-Gaussian tails
$\Prob\big[|a_i(f')|\ge t\,\big|\,k_i=\ell\big]\le2e^{-t^2/(2v_\ell(f'))}$ by
$c_\ell$-isoperimetry of $\mu_\ell$, i.e.\ $a_i(f')\in\expTail^{2}(1,\sqrt{2v_\ell(f')})$,
and $z_i$ is conditionally centered given $(x_i,k_i)$ with $|z_i|\le2$ (the label law
depends on $x_i$ only), while $a_i(f')$ is a function of $x_i$, so by the tower property
$\E\big[z_i\,\big|\,a_i(f'),\,k_i=\ell\big]
=\E\big[\E[z_i\,|\,x_i,k_i]\,\big|\,a_i(f'),\,k_i=\ell\big]=0$. Lemma~\ref{lem:key},
applied under the conditional law given $k_i=\ell$, therefore yields
$\E\big[e^{\theta z_ia_i(f')}\,\big|\,k_i=\ell\big]\le e^{22\theta^2v_\ell(f')}$ for
\emph{every} $\theta\in\R$. This bound holds in both cases, so multiplying over $i$ and
using the definition of $\cA$,
\begin{tcmultline}
 \mathbf 1_{\cA}\,\E\big[e^{\theta\sum_iz_ia_i(f')}\,\big|\,\cG\big]\tcbr
 \;\le\;\mathbf 1_{\cA}\exp\!\Big(22\,\theta^2\,\frac{\Lip(f')^2}{d}\sum_{i}c_{k_i}\Big)\tcbr
 \;\le\;\exp\!\big(176\,\theta^2\,n\,\vbar(f')\big).
\end{tcmultline}
If $\vbar(f')=0$ then $\Lip(f')=0$ (recall $\cbar>0$), so $a_i(f')=0$ almost surely and
the pairing probability vanishes. Otherwise, since $\cA\in\cG$, we obtain from the
tower property and the conditional Chernoff bound that

\begin{align*}
 &\Prob\Big[\Big\{\sum_iz_ia_i(f')\ge\frac{n\eps}{16}\Big\}\cap\cA\Big]\\
 &\qquad\;\le\;e^{-\theta n\eps/16}\,\E\Big[\mathbf 1_{\cA}\,\E\big[e^{\theta\sum_iz_ia_i(f')}\,\big|\,\cG\big]\Big] \\
 &\qquad\;\le\;\exp\!\Big(-\frac{\theta n\eps}{16}+176\,\theta^2n\vbar(f')\Big)
\end{align*}

for every $\theta\ge0$.
The choice $\theta=\frac{\eps}{5632\,\vbar(f')}$ gives
\begin{tcmultline}
 \Prob\Big[\Big\{\sum_iz_ia_i(f')\ge\frac{n\eps}{16}\Big\}\cap\cA\Big]
 \;\le\;\exp\!\Big(-\frac{n\eps^2}{180224\,\vbar(f')}\Big)\tcbr
 \;\le\;\exp\!\Big(-\frac{n\eps^2}{180224\,\vbar^\star}\Big)
 \;=\;e^{-\frac{16}{11}Q},
\end{tcmultline}
note that $\vbar^\star=\cbar(L^\star)^2/d
=\frac{n\eps^2}{2^{18}Q}$. 
By Corollary~\ref{cor:netsum} (with $E=\frac{16}{11}Q\ge Q$), and with $\cC$ the full space,
\begin{tcmultline}
 \sum_{f'\in\cN}\Prob\Big[\Big\{\sum_iz_ia_i(f')\ge\frac{n\eps}{16}\Big\}\cap\cC\cap\cA\Big]\tcbr
 \;\le\;|\cN|\,e^{-\frac{16}{11}Q}\;\le\;e^{-5Q/11}\,\frac{\delta}{16}\;\le\;\frac{\delta}{16}
 \;\le\;\frac\delta8 .
\end{tcmultline}
Theorem~\ref{thm:master} therefore applies and gives, with probability at least $1-\delta$,
that every $w\in\cW$ fitting at level $\sigma^2-\eps$ has $\Lip(f_w)>L^\star$, hence
$\Lip(f_w)\ge L^\star$.
\end{proof}

\begin{remark}[The heterogeneity condition is a composition-typicality price]\label{rem:rhonatural}
The condition $n\ge\frac{\rho-1}{7}\log(8/\delta)$ is the price of replacing $c_{\max}$ by
$\cbar$, not a capacity condition. It makes the composition-typicality event
$\cA=\{\sum_ic_{k_i}\le8n\cbar\}$ fail with probability at most $\delta/8$: the empirical
average of the constants $c_{k_i}$ stays within a factor $8$ of its mean $\cbar$. This event
depends only on the component labels, not on $f$, so its failure probability is charged
once at slot \emph{(S4)} and never multiplied by $|\cN|$; this is why $Q$ does not enter
the condition. When $\rho=1$, $\cA$ holds almost surely and the condition disappears.
\end{remark}

The next proposition answers the natural objection that the sample conditions of
Theorem~\ref{thm:mix} might force $\rho$ to stay bounded, or push the configuration out of
the overparametrized regime in which
a law of robustness can have content, rendering the $\sqrt\rho$ gain illusory. It exhibits
an explicit family in which all hypotheses of Theorem~\ref{thm:mix} hold, a below-noise
fit exists with high probability, and the formal gain over \citep{BS21} grows without
bound.

\begin{proposition}[A nonvacuous heterogeneous instance with an actual fit]
\label{prop:mixactual}
There are absolute constants $C,C_0>0$ with the following property. Fix
$\delta\in(0,1/4)$ and, for all sufficiently small $\eps>0$ (depending only on $\delta$), set
\begin{gather*}
 n\coloneqq\Big\lceil C\eps^{-3}\log\frac{C}{\eps\delta}\Big\rceil,
 \qquad d\coloneqq\lceil4n\eps\rceil,
 \tcsep \phi(x)\coloneqq\frac1{\sqrt d}
 \big(\tanh(\sqrt d\,x_1),\ldots,\tanh(\sqrt d\,x_d)\big) \in \R^d.
\end{gather*}
Let $\cW=B_2^d(C_0\sqrt d)$ and
$\cF=\{f_w(x)=\inner{w}{\phi(x)}:w\in\cW\}$. This is a
$(p,J,W)$-parametrized class with $p=d$, $J=1$, and $W=2C_0\sqrt d$. Define
\[
 Q=d\log\!\Big(\frac{96C_0\sqrt d}{\eps}\Big)+\log\!\Big(\frac{16}{\delta}\Big),
 \qquad R\coloneqq\Big\lfloor\frac nQ\Big\rfloor,
\]
and take the two-component mixture and labels
\[
 \begin{aligned}
 \mu_1&=N(0,\Id_d/d),& \lambda_1&=1-1/R,\\
 \mu_2&=N(0,R\Id_d/d),& \lambda_2&=1/R,\\
 y&\sim\operatorname{Unif}\{-1,1\},& y&\perp x.
 \end{aligned}
\]
Then $R\ge2$, all hypotheses of Theorem~\ref{thm:mix} hold, and with probability at least
$1-\delta$ the class contains a predictor with training error at most $1-\eps$. Moreover
\begin{gather*}
 \cbar=2-\frac1R,\tcsep
 \rho=\frac{R}{2-1/R}\asymp\frac nQ
 \asymp\frac1{\eps\log(1/(\eps\delta))}\longrightarrow\infty
 \quad\tcbr(\eps\downarrow0,\ \delta\text{ fixed}).
\end{gather*}
Consequently, with probability at least $1-2\delta$, a below-noise fit exists and every such
fit obeys Theorem~\ref{thm:mix}'s Lipschitz lower bound; its formal improvement over the
common-$c_{\max}$ application of \citep{BS21} is the diverging factor $\sqrt\rho$. 

\end{proposition}
\begin{proof}
First, $\norm{\phi(x)}\le1$, so
\[
 \sup_x|f_w(x)-f_{w'}(x)|\le\norm{w-w'}.
\]
Thus $J=1$, and $\operatorname{diam}(\cW)=2C_0\sqrt d$. The Jacobian of $\phi$ is the diagonal
matrix with entries $\operatorname{sech}^2(\sqrt d\,x_j)$, so
$\Lip(\phi)\le1$ and every $f_w$ is globally Lipschitz with
$\Lip(f_w)\le\norm w$.

Next we compute the isoperimetric constants $c_1,c_2$ of the two components, and with them
$\cbar$ and $\rho$. Fix $\varsigma>0$
and let $X\sim N\!\big(0,\tfrac \varsigma d\Id_d\big)$, whose covariance $\Sigma=\tfrac \varsigma d\Id_d$
has $\norm\Sigma_{\mathrm{op}}=\varsigma/d$. Let $f:\R^d\to\R$ be bounded and $L$-Lipschitz
with $L>0$, and write $X=\sqrt{\varsigma/d}\,G$ with $G\sim N(0,\Id_d)$. The function
$h(g)\coloneqq f(\sqrt{\varsigma/d}\,g)$ is $L\sqrt{\varsigma/d}$-Lipschitz, so the Gaussian
concentration inequality \citep[Theorem~5.6]{BLM13}, applied to $h$ and to $-h$, and a union
bound give, for every $t>0$ (and trivially for $t=0$),
\begin{tcmultline}
 \Prob\big[|f(X)-\E[f(X)]|\ge t\big]
 \;\le\;2\exp\!\Big(-\frac{t^2}{2L^2\norm\Sigma_{\mathrm{op}}}\Big)\tcbr
 \;=\;2\exp\!\Big(-\frac{d\,t^2}{2\varsigma L^2}\Big),
\end{tcmultline}
which is \eqref{eq:isop} with $c=\varsigma$. Hence $\mu_1$ is $1$-isoperimetric and $\mu_2$ is
$R$-isoperimetric, i.e.\ $c_1=1$ and $c_2=R$, and in the notation of
Assumption~\ref{ass:mix},
\begin{gather*}
 \cbar=\lambda_1c_1+\lambda_2c_2=\Big(1-\frac1R\Big)\cdot1+\frac1R\cdot R=2-\frac1R,
 \\
 c_{\max}=\max\{1,R\}=R,
 \qquad
 \rho=\frac{c_{\max}}{\cbar}=\frac{R}{2-1/R}\,.
\end{gather*}
Since $R\ge1$ (indeed $R\ge2$, established at the end of the proof) we have
$1\le2-\frac1R<2$ and therefore $\rho\in[R/2,R]$. Since $y$ is uniform on $\{-1,1\}$
and independent of $x$, the common component-independent label kernel of
Assumption~\ref{ass:mix} is $\nu(\pm1\,|\,x)=\tfrac12$; hence $g\equiv0$,
$\sigma^2=\E_\mu\Var[y\,|\,x]=1$, and the below-noise level $\sigma^2-\eps$ is $1-\eps$.

We next verify that the construction fits. Let $A\in\R^{n\times d}$ have rows
$\phi(x_i)^\top$, and let $I_1\coloneqq\{i:k_i=1\}$. Since $R\ge2$, which we will establish at the
end of the proof, we have $\lambda_1=1-\frac1R\ge\frac12$, so
$\E|I_1|=n\lambda_1\ge n/2$: the threshold $n/3$ lies at least $n/6$ below the mean. The
variables $V_i\coloneqq\lambda_1-\mathbf 1\{k_i=1\}$ are i.i.d.\ and centered with
$|V_i|\le1$, and
\[
 \Big\{|I_1|<\frac n3\Big\}
 \;=\;\Big\{\sum_{i=1}^nV_i>n\lambda_1-\frac n3\Big\}
 \;\subseteq\;\Big\{\sum_{i=1}^nV_i\ge\frac n6\Big\},
\]
so Lemma~\ref{lem:azuma} applied to $V_i$ ($B=1$, $s=\frac n6$) gives
$\Prob\big[|I_1|<\frac n3\big]\le e^{-(n/6)^2/(2n)}=e^{-n/72}$.
Condition on the component labels $(k_i)_{i=1}^n$ and fix a realization with
$|I_1|\ge n/3$. By Assumption~\ref{ass:mix}, the covariates $(x_i)_{i\in I_1}$ are then
independent with common law $\mu_1$. Thus the rows $\phi(x_i)$, $i\in I_1$, are
i.i.d.\ with independent, mean-zero coordinates ($\tanh$ is odd) of variance $v/d$,
where $v\coloneqq\E\tanh^2(G)\in(0,1)$ for $G\sim N(0,1)$. Hence the rescaled matrix
$\widetilde A\coloneqq\sqrt{d/v}\,A_{I_1}$ has independent \emph{isotropic} rows.
We now also show that each of these rows is sub-Gaussian in the sense of \citep[Definitions~2.6.4 and~3.4.1]{Ver26} required 
by \citep[Theorem~4.6.1]{Ver26}. For a row $\tilde a$ of $\widetilde A$, define
\begin{gather*} \norm{\tilde a}_{\psi_2}\coloneqq\sup_{\norm u=1}\norm{\inner{\tilde a}{u}}_{\psi_2}\qquad \text{with}\tcsep
\norm Z_{\psi_2}\coloneqq\inf\{t>0:\E\exp(Z^2/t^2)\le2\}. \end{gather*}
We now claim that $\norm{\tilde a}_{\psi_2}\le\sqrt{6/v}$. Indeed, fix a unit vector $u\in\R^d$.
The marginal $\inner{\tilde a}{u}=\sum_ju_j\tilde a_j$
is a sum of independent centered terms with $|u_j\tilde a_j|\le|u_j|/\sqrt v$, so
Fact~\ref{fact:hoeffding} and independence give
$\E\,e^{\lambda\inner{\tilde a}{u}}\le\prod_je^{\lambda^2u_j^2/(2v)}=e^{\lambda^2/(2v)}$
for every $\lambda\in\R$; Chernoff at $\lambda=\pm vt$ turns this into
$\Prob\big[|\inner{\tilde a}{u}|\ge t\big]\le2e^{-vt^2/2}$ for all $t\ge0$, and
with the layer-cake formula,
\begin{tcmultline}
 \E\exp\!\Big(\frac{v\,\inner{\tilde a}{u}^2}{6}\Big)
 \;=\;1+\int_0^\infty\frac{vs}{3}\,e^{vs^2/6}\,
 \Prob\big[|\inner{\tilde a}{u}|\ge s\big]\,ds\tcbr
 \;\le\;1+\frac{2v}{3}\int_0^\infty s\,e^{-vs^2/3}\,ds\;=\;2,
\end{tcmultline}
i.e.\ $\norm{\inner{\tilde a}{u}}_{\psi_2}\le\sqrt{6/v}$, uniformly in $u$.
Let $K\coloneqq\max_{i\in I_1}\norm{\tilde a_i}_{\psi_2}$, the maximum over the rows
$\tilde a_i$ of $\widetilde A$, so $K\le K_0\coloneqq\sqrt{6/v}$, and let $C_{\mathrm V}$
denote the absolute constant of \citep[Theorem~4.6.1]{Ver26}. Set
$\alpha\coloneqq\tfrac1{4\sqrt3\,C_{\mathrm V}K_0^2}$ and $c_{\mathrm{sv}}\coloneqq\alpha^2$,
absolute constants. Applied at $t=\alpha\sqrt n$, and with $K$ replaced by its upper bound $K_0$ (valid since
the lower bound decreases in $K$), that theorem yields
$s_{\min}(\widetilde A)\ge\sqrt{|I_1|}-C_{\mathrm V}K_0^2(\sqrt d+\alpha\sqrt n)$
except on an event of conditional probability at most $2e^{-c_{\mathrm{sv}}n}$;
$c_{\mathrm{sv}}$ is the exponent of this singular-value bound. Require $n/3\ge C_1d$ with
$C_1\coloneqq16C_{\mathrm V}^2K_0^4$, an absolute constant since $v$ is; then each of the two subtracted terms is at most
$\tfrac14\sqrt{n/3}$, so $s_{\min}(\widetilde A)\ge\frac12\sqrt{n/3}$. The condition reduces to an
absolute smallness condition on $\eps$: since $n\eps\ge1$ by the choice of $n$, we have
$d=\lceil4n\eps\rceil\le4n\eps+1\le5n\eps$, so $n/3\ge C_1d$ is implied by
$\eps\le\tfrac1{15C_1}$, which we absorb into the standing requirement that $\eps$ be
sufficiently small. Unscaling by
$s_{\min}(A_{I_1})=\sqrt{v/d}\,s_{\min}(\widetilde A)$,
\[
 s_{\min}(A_{I_1})\ge c_0\sqrt{n/d},\qquad c_0\coloneqq\frac{\sqrt v}{2\sqrt3},
\]
except on an event of conditional probability at most $2e^{-c_{\mathrm{sv}}n}$.
Multiplying this bound by the probability of each component-label realization with
$|I_1|\ge n/3$ and summing gives
\begin{tcmultline}
 \Prob\big[s_{\min}(A_{I_1})<c_0\sqrt{n/d}\ \text{and}\ |I_1|\ge n/3\big]\tcbr
 \le2e^{-c_{\mathrm{sv}}n}\,\Prob\big[|I_1|\ge n/3\big]\le2e^{-c_{\mathrm{sv}}n}.
\end{tcmultline}
Combined with the previous bound on $\Prob[|I_1|<n/3]$, this yields
\[
 \Prob\big[ s_{\min}(A_{I_1})<c_0\sqrt{n/d}\big]\le e^{-n/72}+2e^{-c_{\mathrm{sv}}n}\,.
\]
The Gram matrix of the full matrix decomposes as
\[
 A^\top A\;=\;\sum_{i=1}^n\phi(x_i)\phi(x_i)^\top\;=\;A_{I_1}^\top A_{I_1}\;+\;\sum_{i\notin I_1}\phi(x_i)\phi(x_i)^\top,
\]
and each added term is a rank-one positive-semidefinite matrix, so $A^\top A\succeq A_{I_1}^\top A_{I_1}$ in the Loewner order. 
By the variational characterization of the smallest eigenvalue,
\begin{tcmultline}
  s_{\min}(A)^2=\min_{\norm u=1}u^\top A^\top A\,u\tcbr\;\ge\;\min_{\norm u=1}u^\top A_{I_1}^\top A_{I_1}u=s_{\min}(A_{I_1})^2 .
\end{tcmultline}
In the following we work on the event $E\coloneqq \{s_{\min}(A_{I_1})\ge c_0\sqrt{n/d}\}$, which has probability at least
$1-e^{-n/72}-2e^{-c_{\mathrm{sv}}n}$. On this event, the matrix $A$ has rank $d$. 
Let $\Pi=A(A^\top A)^{-1}A^\top$ and let $\widehat w=(A^\top A)^{-1}A^\top y$ be the least-squares coefficient. 
Then
\[
 \norm{\widehat w}\le\frac{\norm y}{s_{\min}(A)}
 \le c_0^{-1}\sqrt d \qquad \text{since } \norm{y}^2=n.
\]
Choose $C_0\ge c_0^{-1}$, so $\widehat w\in\cW$. Conditional on $A$, $\Pi$ is an orthogonal
projection of rank $d$, with $\E\big[y^\top\Pi y\,\big|\,A\big]=\operatorname{tr}\Pi=d$,
$\norm\Pi_{\mathrm{op}}=1$ and $\norm\Pi_F^2=\operatorname{tr}\Pi^2=d$. The Hanson--Wright
inequality for the independent Rademacher vector $y$ \citep[Theorem~6.2.2]{Ver26}, applied
conditionally to the fixed matrix $\Pi$ at deviation $t=d/2$, gives
\[
 \Prob\big[y^\top\Pi y<d/2\mid A\big]\le2e^{-c_{\mathrm{HW}}d}
\]
for an absolute $c_{\mathrm{HW}}>0$.
The conditional bound involves the conditioning on $A$
only through $d$ (every rank-$d$ orthogonal projection has the same invariants), so
integrating it over $E$ gives
$\Prob\big[\{y^\top\Pi y<d/2\}\cap E\big]\le2e^{-c_{\mathrm{HW}}d}$. Hence, on $E$ and outside this
Hanson--Wright failure, that is, outside an exceptional set of total probability at most
$e^{-n/72}+2e^{-c_{\mathrm{sv}}n}+2e^{-c_{\mathrm{HW}}d}$,\begin{tcmultline}
 \frac1n\sum_{i=1}^n(f_{\widehat w}(x_i)-y_i)^2
 =\frac1n\norm{(\Id-\Pi)y}^2\tcbr
 =1-\frac1n y^\top\Pi y
 \le1-\frac d{2n}\le1-2\eps\le1-\eps\,,
\end{tcmultline}
where the last equality uses $\norm{y}^2=n$.
For $C$ sufficiently large, we get $e^{-n/72}+2e^{-c_{\mathrm{sv}}n}+2e^{-c_{\mathrm{HW}}d}\le\delta$ as well as the
first sample condition
$n\eps^2\ge2^{12}\cdot2\log(32/\delta)$.

It remains to check the second sample condition and the asymptotics. From the definitions of
$n,d,W$,
\[
 4\eps\log\!\Big(\frac{96C_0}{\eps}\Big)
 \le\frac Qn
 =O\!\left(\eps\log\frac1{\eps\delta}\right)
 =o_{\eps\downarrow0}(1)
 \quad(\delta\text{ fixed}).
\]
Thus $n/Q\ge3$ for all sufficiently small $\eps$, so $R=\lfloor n/Q\rfloor\ge2$ and
$R\ge n/(2Q)$. Since $\rho\le R\le n/Q$,
\[
 \frac{\rho-1}{7}\,\log\frac8\delta\;\le\;\frac{\rho Q}{2}\;\le\;\frac n2\;\le\;n,
\]
the first inequality because $\rho-1\le\rho$, $\tfrac17\le\tfrac12$ and
$\log\frac8\delta\le\log\frac{16}\delta\le Q$; this gives the second condition of
Theorem~\ref{thm:mix}. Also
$\rho\in[R/2,R]$ and $R\asymp n/Q$, proving the displayed asymptotics.
Theorem~\ref{thm:mix}, applied with the same $\delta$, gives an event of probability at
least $1-\delta$ on which every $w\in\cW$ with training error at most $1-\eps$ satisfies
$\Lip(f_w)\ge L^\star$. The fit constructed above exists outside an event of probability
at most $\delta$. By a union bound, both hold with probability at least $1-2\delta$, which
is the final assertion.
\end{proof}

%======================================================================
\section{A Law of Robustness for Vector-Valued Predictors}\label{sec:vec}
%======================================================================

A multi-class model outputs a vector of $K$ scores rather than a single number. This
section proves that the law of robustness survives the passage to vector-valued outputs.
When smoothness is measured in the Frobenius sense, the lower bound loses \emph{nothing}
in $K$; in the Euclidean sense, it loses a factor $\sqrt K$. The obstacle is aggregating the coordinatewise pairing moments without
paying a factor $K$ (Lemmas~\ref{lem:vecmgf}
and~\ref{lem:veckey}).
The $\sqrt K$ enters only through \eqref{eq:frobop}, and the second half of
the section examines whether it is necessary: Theorem~\ref{thm:vecindep}
(covariate-independent noise) removes it outright, two constructions deferred to
Appendix~\ref{app:vec} (Propositions~\ref{prop:vecdecouple}
and~\ref{prop:vecactual}) probe it from both sides, and Remark~\ref{rem:sqrtK} poses the
general case as an open problem.

\begin{assumption}[Vector-valued i.i.d.\ model]\label{ass:vec}
The data $(x_i,y_i)_{i=1}^n$ are i.i.d.\ pairs in $\R^d\times \mathbb{B}_2^K$ with $x_i\sim\mu$
and $\mu$ is $c$-isoperimetric. Write $g(x)\coloneqq\E[y\,|\,x]\in \mathbb{B}_2^K$, $z_i\coloneqq y_i-g(x_i)$
(so $\norm{z_i}\le2$), and let
\[
 \sigma^2\coloneqq\E\,\norm{z_i}^2\;\in(0,1]
\]
be the total (trace) conditional variance. Fix $\eps\in(0,\sigma^2]$, $\delta\in(0,1)$. The class
$\cF$ consists of \emph{$\mathbb{B}_2^K$-valued} functions and admits a $(p,J,W)$-parametrization in the
sense of Definition~\ref{def:param}. The loss throughout this section is the squared Euclidean
loss $\norm{y-f(x)}^2$.
\end{assumption}

\begin{remark}[On boundedness and normalization]\label{rem:vecnorm}
The unit-ball hypothesis $f(\R^d)\subseteq \mathbb{B}_2^K$ is the vector analogue of scalar
truncation to $[-1,1]$; softmax outputs satisfy it directly (they lie in the probability
simplex $\subset \mathbb{B}_2^K$). If outputs and labels are rescaled by a factor $r\le1$ to
enforce $f(\R^d)\subseteq \mathbb{B}_2^K$, $y\in \mathbb{B}_2^K$, then $(\sigma^2,\eps)$ becomes
$(r^2\sigma^2,r^2\eps)$ (so the hypothesis $\eps\le\sigma^2$ is preserved), the complexity
$Q$ is evaluated at $r^2\eps$, and the Lipschitz lower bound is multiplied by $r$. The
result is therefore strongest when the original scores already lie in $\mathbb{B}_2^K$.
\end{remark}

Adapting the skeleton to this setting takes one new ingredient: a product MGF bound at the
Frobenius scale whose constant does not depend on $K$. Its input is the following moment
bound, proved coordinatewise and assembled with Minkowski's inequality.

\begin{lemma}[Self-normalizing square moments]\label{lem:vecmgf}
Let $\mu$ be $c$-isoperimetric with $c>0$ and let $f=(f_1,\dots,f_K):\R^d\to \mathbb{B}_2^K$ with
$\LF(f)\le\Lambda_F<\infty$, $\Lambda_F>0$. Set $a\coloneqq f(x)-\E_\mu f\in\R^K$ for
$x\sim\mu$ and $v_F\coloneqq c\,\Lambda_F^2/d$. Then
\[
 \E\,\norm a^{2m}\;\le\;2\,m!\,(2v_F)^{m}\qquad\text{for every }m\ge1,
\]
and consequently
\begin{gather*}
 \E\,\exp\!\Big(\frac{\norm{a}^2}{4v_F}\Big)\;\le\;3
 \qquad\text{and}\tcsep
 \E\,e^{\theta\norm a^2}\;\le\;1+\frac{4\,\theta v_F}{1-2\theta v_F}
 \quad\text{for }0\le\theta<\tfrac1{2v_F}.
\end{gather*}
\end{lemma}
\begin{proof}
Write $a_j\coloneqq f_j(x)-\E_\mu f_j$ and $v_j\coloneqq c\,\Lip(f_j)^2/d$. If $v_j=0$,
then $f_j$ is constant $\mu$-a.s.\ (Definition~\ref{def:isop}), so $a_j=0$ $\mu$-a.s.,
the bound $\E a_j^{2m}\le2\,m!\,(2v_j)^{m}$ holds trivially, and the $j$-th term below
vanishes. Otherwise, $f_j$ is bounded, since $f$ takes values in $\mathbb{B}_2^K$, and
Lipschitz with constant $\Lip(f_j)\le\LF(f)<\infty$. Hence $c$-isoperimetry applies to
$f_j$ and gives $a_j\in\expTail^{2}(1,\sqrt{2v_j})$, so $\E a_j^{2m}\le2\,m!\,(2v_j)^{m}$ by
Lemma~\ref{lem:subgsq}(b). Since $m\ge1$, Minkowski's inequality in $L^{m}$ applies to
$\norm a^2=\sum_ja_j^2$ and yields
\begin{align*}
  \E\norm a^{2m}
  &=\Big\|\sum_ja_j^2\Big\|_{m}^{m}
  \;\le\;\Big(\sum_j\big\|a_j^2\big\|_{m}\Big)^{m}\\
  &=\Big(\sum_j\big(\E a_j^{2m}\big)^{1/m}\Big)^{m}\\
  &\le\;\Big(\big(2\,m!\big)^{1/m}\sum_j2v_j\Big)^{m}
  =2\,m!\,\Big(2\sum_jv_j\Big)^{m}.
\end{align*}
By the definition of the Frobenius Lipschitz constant in Section~\ref{sec:prelim},
$\sum_jv_j=\frac cd\sum_j\Lip(f_j)^2=\frac cd\LF(f)^2\le v_F$, which gives the moment
bound. The two exponential bounds follow by expanding the exponentials in power series,
taking expectations termwise (all terms are nonnegative) and inserting
$\E\norm a^{2m}\le2\,m!\,(2v_F)^m$:
$\E e^{\norm a^2/(4v_F)}\le1+2\sum_{m\ge1}2^{-m}=3$, and
$\E e^{\theta\norm a^2}\le1+2\sum_{m\ge1}(2\theta v_F)^{m}=1+\frac{4\theta v_F}{1-2\theta v_F}$
for $2\theta v_F<1$.
\end{proof}

Substituting Lemma~\ref{lem:vecmgf} into the general product template,
Lemma~\ref{lem:keymaster}, gives the vector MGF with the scalar constant.

\begin{lemma}[Vector product MGF]\label{lem:veckey}
In the setting of Lemma~\ref{lem:vecmgf}, let $Z$ be an $\R^K$-valued random variable on the
same space with $\norm Z\le2$ a.s.\ and $\E[Z\,|\,a]=0$. Then for every $\lambda\in\R$,
\[
 \E\,e^{\lambda\inner Za}\;\le\;\exp\!\big(22\,\lambda^2v_F\big).
\]
\end{lemma}
\begin{proof}
This is Lemma~\ref{lem:keymaster} applied to the $\R^K$-valued fluctuation $a$ with
$v\coloneqq v_F$: Lemma~\ref{lem:vecmgf} supplies the two hypotheses of \eqref{eq:sqmom},
the first with $M=3$ and the second with $m_1=4$, $m_2=2$. This is the same triple as in
the scalar case, Lemma~\ref{lem:key}, and the resulting constant is
$C=\max\{\frac{2\cdot4}{1-1/4},\,4+16\log3\}=\max\{\frac{32}3,\,4+16\log3\}=4+16\log3\le22$.
\end{proof}

The constant is $K$-free because $\sum_j c\,\Lip(f_j)^2/d=\tfrac cd\LF(f)^2\le v_F$, so
Lemma~\ref{lem:vecmgf} reproduces the scalar square-moment bound. The vector extension therefore changes only the pairing geometry: the master theorem is
instantiated with $\mathrm{Lip}_\bullet=\LF$, and no step pays $K$.

\begin{theorem}[Vector-valued law of robustness]\label{thm:vec}
Let Assumption~\ref{ass:vec} hold with $c>0$. If
\[
 n\,\eps^{2}\;\ge\;2^{13}\log\!\Big(\frac{16}{\delta}\Big),
\]
then with probability at least $1-\delta$, simultaneously for all $w\in\cW$:
\begin{align*}
 &\frac1n\sum_{i=1}^n\norm{f_w(x_i)-y_i}^2\le\sigma^2-\eps\\
 &\quad\Longrightarrow\quad
 \LF(f_w)\;\ge\;\frac{\eps}{2^{9}}\sqrt{\frac{n\,d}{c\,Q}}\\
 &\quad\text{and hence}\quad
 \Lip(f_w)\;\ge\;\frac{\eps}{2^{9}}\sqrt{\frac{n\,d}{c\,K\,Q}}\;.
\end{align*}

\end{theorem}
\begin{proof}
We verify the slots of Theorem~\ref{thm:master} with $\mathrm{Lip}_\bullet=\LF$, $\tau$ the
identity (legitimate because $\cF$ is $\mathbb{B}_2^K$-valued, cf.\ Remark~\ref{rem:vecnorm}),
trivial latent index $k_i\equiv1$, and $\cC=\cA$ the full space, so that \emph{(S0)} and
\emph{(S4)} are satisfied with zero failure probability. Put
$L^\star_F\coloneqq\frac{\eps}{2^9}\sqrt{nd/(cQ)}$ and
$v^\star_F\coloneqq c(L^\star_F)^2/d=\frac{n\eps^2}{2^{18}Q}$, let
$\cN\coloneqq\cN_{L^\star_F}$ be the truncated function net of Lemma~\ref{lem:net} with
$\mathrm{Lip}_\bullet=\LF$ and $L=L^\star_F$, so that $\LF(f')\le L^\star_F$ for every
$f'\in\cN$, and take the single centring
vector $m^{(1)}(f')\coloneqq\E_\mu f'\in \mathbb{B}_2^K$ (a mean of $\mathbb{B}_2^K$-valued variables), so
that $a_i(f')=f'(x_i)-\E_\mu f'$ and, the index being trivial,
$G_2=\{\norm{\sum_iz_i}\le\frac{n\eps}{16}\}$.

\emph{(S1).} Apply Fact~\ref{fact:bernstein} to the independent variables
$U_i\coloneqq\sigma^2-\norm{z_i}^2$, which satisfy $\E U_i=0$, $U_i\le\sigma^2\le1\eqqcolon B$
and, since $\norm{z_i}^2\in[0,4]$,
$\E U_i^2\le\E\norm{z_i}^4\le4\E\norm{z_i}^2\le4\eqqcolon\bar u$. Since
$G_1^c\subseteq\{\sum_iU_i\ge\frac{n\eps}{8}\}$ and $\eps\le1$, $t=\frac{n\eps}{8}$ gives
\begin{tcmultline}
 \Prob[G_1^c]
 \;\le\;\exp\!\Big(-\frac{(n\eps/8)^2}{2(4n+\frac{n\eps}{24})}\Big)\tcbr
 \;\le\;\exp\!\Big(-\frac{n\eps^2}{128\,(4+\tfrac1{24})}\Big)
 \;\le\;e^{-n\eps^2/576}\;\le\;\frac\delta8 .
\end{tcmultline}

\emph{(S2).} The map $\Phi(z_1,\dots,z_n)=\norm{\sum_iz_i}$ has bounded differences $c_i=4$
and $\E\Phi\le (\E\Phi^2)^{1/2}  \le(\E\norm{\sum_iz_i}^2)^{1/2}=(\sum_i\E\norm{z_i}^2)^{1/2}\le2\sqrt n$, which
is at most $\frac{n\eps}{32}$ because $n\eps^2\ge2^{13}\log16\ge4096$; so
Fact~\ref{fact:mcdiarmid} with $t=\frac{n\eps}{32}$ gives
$\Prob[G_2^c]\le e^{-n\eps^2/8192}\le\delta/8$.

\emph{(S3).} Conditionally on the covariates the $z_i$ are independent and centered, so
Lemma~\ref{lem:globalsums}(ii) (with $\cG_0=\sigma(x_{1:n})$) gives
$\Prob[G_3^c]\le e^{-n\eps^2/2048}\le\delta/8$.

\emph{(S5).} For $f'\in\cN$ the pairs $(z_i,a_i(f'))$ are i.i.d.\ with $\norm{z_i}\le2$ and
$\E[z_i\,|\,a_i(f')]=0$, and $v_F(f')\coloneqq c\LF(f')^2/d\le v^\star_F$. If
$v_F(f')=0$ then $\LF(f')=0$, so $a_i(f')=0$ almost surely and the pairing probability
vanishes. Otherwise, Lemma~\ref{lem:veckey} and independence across $i$ give
$\E\,e^{\lambda\sum_i\inner{z_i}{a_i(f')}}\le e^{22\,n\lambda^2v_F(f')}$ for every
$\lambda\in\R$, so Markov's inequality applied to
$e^{\lambda\sum_i\inner{z_i}{a_i(f')}}$ yields, for every $\lambda\ge0$ and
$s\coloneqq\frac{n\eps}{16}$,
\begin{tcmultline}
 \Prob\Big[\sum_i\inner{z_i}{a_i(f')}\ge s\Big]
 \;\le\;e^{-\lambda s}\,\E\,e^{\lambda\sum_i\inner{z_i}{a_i(f')}}\tcbr
 \;\le\;\exp\!\big(-\lambda s+22\,n\lambda^2v_F(f')\big),
\end{tcmultline}
and the minimizing choice $\lambda=\frac{s}{44\,nv_F(f')}$ gives
\begin{tcmultline}
 \Prob\Big[\sum_i\inner{z_i}{a_i(f')}\ge\frac{n\eps}{16}\Big]
 \le\exp\!\Big(-\frac{(n\eps/16)^2}{88\,nv_F(f')}\Big)\tcbr
 =\exp\!\Big(-\frac{n\eps^2}{22528\,v_F(f')}\Big)
 \le e^{-\frac{2^{18}}{22528}Q}\le e^{-11Q},
\end{tcmultline}
whence $\sum_{f'\in\cN}\Prob[\,\cdot\,]\le|\cN|e^{-11Q}\le\delta/16\le\delta/8$ by
Corollary~\ref{cor:netsum}.

Theorem~\ref{thm:master} therefore applies and gives, with probability at least $1-\delta$,
that every $w\in\cW$ fitting at level $\sigma^2-\eps$ has $\LF(f_w)>L^\star_F$, hence
$\LF(f_w)\ge L^\star_F$, and
$\Lip(f_w)\ge L^\star_F/\sqrt K$ follows by \eqref{eq:frobop}.
\end{proof}

The proof of Theorem~\ref{thm:vec} works entirely at the Frobenius scale, and its
Euclidean conclusion follows from the Frobenius one only through the norm comparison
\eqref{eq:frobop}. This raises the question whether the resulting factor $1/\sqrt K$ is
necessary. The remainder of this section examines that question from both sides.
Theorem~\ref{thm:vecindep} shows that when the noise is independent of the covariate, the
\emph{Euclidean} Lipschitz constant obeys the law at the full Frobenius rate, with no loss
in $K$. The constructions of Appendix~\ref{app:vec} show that the norm comparison
\eqref{eq:frobop} itself is saturated by below-noise fits.
Remark~\ref{rem:sqrtK} collects what these results do and do not settle, and poses the
remaining case as an open problem.

\begin{theorem}[Euclidean law of robustness under covariate-independent noise]\label{thm:vecindep}
Let Assumption~\ref{ass:vec} hold with $c>0$, and assume in addition that the noise vector
$z_i=y_i-g(x_i)$ is independent of $x_i$. If
\[
 n\,\eps^{2}\;\ge\;2^{13}\log\!\Big(\frac{16}{\delta}\Big),
\]
then with probability at least $1-\delta$, simultaneously for all $w\in\cW$:
\begin{tcmultline}
 \frac1n\sum_{i=1}^n\norm{f_w(x_i)-y_i}^2\le\sigma^2-\eps
 \quad\tcbr\Longrightarrow\quad
 \Lip(f_w)\;\ge\;\frac{\eps}{2^{9}}\sqrt{\frac{n\,d}{c\,Q}}\;.
\end{tcmultline}
\end{theorem}

No factor of $K$ appears. Since $\Lip\le\LF$ by \eqref{eq:frobop}, the theorem recovers the
Frobenius conclusion of Theorem~\ref{thm:vec} and strengthens its Euclidean conclusion by
$\sqrt K$; Theorem~\ref{thm:vec} remains the statement of record when the conditional law of
$z_i$ depends on $x_i$. The additional hypothesis covers the additive-noise model $y_i=g(x_i)+z_i$ with
$z_i$ independent of $x_i$ and $\E z_i=0$ (so that $g=\E[y\,|\,x]$ indeed holds), for
instance $\norm g_\infty\le1-r$ and $\norm{z_i}\le r$ almost surely for some $r\in(0,1]$,
which keeps $y_i\in \mathbb{B}_2^K$. 

\begin{proof}
We verify the slots of Theorem~\ref{thm:master} analogously to the proof of Theorem~\ref{thm:vec},
but with $\mathrm{Lip}_\bullet=\Lip$ instead of $\LF$, $\tau$ the
identity, trivial latent index $k_i\equiv1$, and $\cC=\cA$ the full space, so that \emph{(S0)} and
\emph{(S4)} are satisfied with zero failure probability. Put
$L^\star\coloneqq\frac{\eps}{2^9}\sqrt{nd/(cQ)}$ and
$v^\star\coloneqq c(L^\star)^2/d=\frac{n\eps^2}{2^{18}Q}$ as in \eqref{eq:vstar}, let
$\cN\coloneqq\cN_{L^\star}$ be the net of Lemma~\ref{lem:net} for
$\mathrm{Lip}_\bullet=\Lip$, and take the single centring vector
$m^{(1)}(f')\coloneqq\E_\mu f'\in \mathbb{B}_2^K$, so that $a_i(f')=f'(x_i)-\E_\mu f'$ and, the index
being trivial, $G_2=\{\norm{\sum_iz_i}\le\frac{n\eps}{16}\}$.

\emph{(S1)--(S3).} Verified exactly as in the proof of Theorem~\ref{thm:vec}.

\emph{(S5).} Fix $f'\in\cN$; then $f'$ is $\mathbb{B}_2^K$-valued with $\Lip(f')\le L^\star$. If
$\Lip(f')=0$ then $f'$ is constant, $a_i(f')=0$ surely, and the pairing probability
vanishes. Otherwise, fix a non-zero $ z\in2\mathbb{B}_2^K$, the set in which the residuals $z_i$
take their values. The scalar function
$x\mapsto\inner{ z}{f'(x)}$ is bounded by $2$ and $\norm{z}\Lip(f')$-Lipschitz
with $\norm{ z}\Lip(f')>0$, so $c$-isoperimetry gives
\begin{gather*}
 \inner{ z}{a(x)}\;=\;\inner{z}{f'(x)}-\E_{\mu}\inner{z}{f'}
 \\\;\in\;\expTail^{2}\big(1,\sqrt{2v_{ z}}\big),
 \\
 v_{z}\coloneqq\frac{c\,\norm{ z}^2\Lip(f')^2}{d}\;\in\;(0,4v^\star],
\end{gather*}
for $x\sim\mu$; it is centered by construction, so Lemma~\ref{lem:subgmgf} gives
$\E_{x\sim\mu}\,e^{\lambda\inner{z}{a(x)}}\le e^{8\lambda^2v_{z}}\le
e^{32\lambda^2v^\star}$ for every $\lambda\in\R$; for $z=0$ the same bound holds
trivially. Since $\norm{z_i}\le2$ almost surely and
$z_i$ is independent of $x_i$, Tonelli's theorem gives
\[
 \E\,e^{\lambda\inner{z_i}{a_i(f')}}
 \;=\;\E_{z_i}\Big[\E_{x_i}\,e^{\lambda\inner{z_i}{a_i(f')}}\Big]
 \;\le\;e^{32\lambda^2v^\star},
\]
and independence of the pairs across $i$ yields
$\E\,e^{\lambda\sum_i\inner{z_i}{a_i(f')}}\le e^{32\,n\lambda^2v^\star}$ for every
$\lambda\in\R$. Markov's inequality applied to $e^{\lambda\sum_i\inner{z_i}{a_i(f')}}$ with
$\lambda=\frac{n\eps/16}{64\,nv^\star}\ge0$ gives
\begin{tcmultline}
 \Prob\Big[\sum_i\inner{z_i}{a_i(f')}\ge\frac{n\eps}{16}\Big]
 \;\le\;\exp\!\Big(-\frac{(n\eps/16)^2}{128\,n\,v^\star}\Big)\tcbr
 \;=\;\exp\!\Big(-\frac{n\eps^2}{2^{15}\,v^\star}\Big)
 \;=\;e^{-8Q},
\end{tcmultline}
whence $\sum_{f'\in\cN}\Prob[\,\cdot\,]\le|\cN|\,e^{-8Q}\le\delta/16\le\delta/8$ by
Corollary~\ref{cor:netsum} with $E=8Q$.

Theorem~\ref{thm:master} therefore applies and gives, with probability at least $1-\delta$,
that every $w\in\cW$ fitting at level $\sigma^2-\eps$ has $\Lip(f_w)>L^\star$, hence
$\Lip(f_w)\ge L^\star$.
\end{proof}

Appendix~\ref{app:vec} approaches the question from the other direction, with two
constructions that test whether the $\sqrt K$ loss can actually occur. The first
applies the scalar baseline coordinatewise to balanced decoupled product
classes and obtains a Euclidean lower bound that improves on the one
Theorem~\ref{thm:vec} yields on the same class by at least $\sqrt{K/2}$ in the
parameter-entropy-dominated regime \eqref{eq:pedregime} defined there
(Proposition~\ref{prop:vecdecouple}); such classes therefore cannot witness the
necessity of the $\sqrt K$ loss. The second
(Proposition~\ref{prop:vecactual}) supplies a below-noise fit attaining
$\LF=\sqrt K\,\Lip$ exactly, in a sample-independent globally Lipschitz-parametrized
class, at the price of a covariate dimension $d$ exponential in $nT^2$, where $T\ge1$ is
the Gaussian tail threshold that parametrizes the construction.

\begin{remark}[What is, and is not, sharp in $K$]\label{rem:sqrtK}
\emph{Tightness of the norm comparison.} Proposition~\ref{prop:vecactual} shows only that the
deterministic comparison \eqref{eq:frobop} can be tight for a below-noise fit:
$\LF(f)=\sqrt K\,\Lip(f)$ holds in a globally Lipschitz-parametrized, sample-independent
class. The witness is expensive in dimension: the hypothesis $d\ge KM$ of
Proposition~\ref{prop:vecactual} forces $d\ge e^{nT^2/2}$, by the definition of $M$ there
and the Gaussian tail bound \eqref{eq:vecactual-gausstail}.

\emph{Tightness of Theorem~\ref{thm:vec}.} The witness does not attain the Euclidean conclusion of
Theorem~\ref{thm:vec}. On its own class ($c=1$, $p=Kq$, $J=2$, $W=1$) that conclusion has
rate $\eps\sqrt{nd/(KQ)}$, whereas \eqref{eq:vecactual-rate} puts the predictor's $\Lip$
at $\eps\sqrt{nd/p}$; the two differ by a factor $\sqrt{KQ/p}\ge\sqrt K$, since $Q\ge p$ by
\eqref{eq:Q}. Tightness of \eqref{eq:frobop} therefore does not imply tightness of
Theorem~\ref{thm:vec}.

\emph{What a witness needs.} Whether some $\mathbb{B}_2^K$-valued noise model and
$(p,J,W)$-class have below-noise fits with $\Lip$ of order $\eps\sqrt{nd/(cKQ)}$ is open
problem~\ref{op:Ksharp} in Section~\ref{sec:discussion}. Any such configuration must meet
three conditions. First, its noise must depend on the covariate, since otherwise
Theorem~\ref{thm:vecindep} delivers the full $K$-free Euclidean rate. Second, its fits
must saturate \eqref{eq:frobop} up to a constant factor: Theorem~\ref{thm:vec} still
gives them $\LF\ge2^{-9}\eps\sqrt{nd/(cQ)}$, so $\Lip$ of order $\eps\sqrt{nd/(cKQ)}$
forces $\LF/\Lip\gtrsim\sqrt K$. Third, by Proposition~\ref{prop:vecdecouple}, it cannot
be a balanced decoupled product model satisfying \eqref{eq:pedregime} and the sample
condition of that proposition.
\end{remark}

%======================================================================
\section{A Law of Robustness for Dependent Data}\label{sec:markov}
%======================================================================

Training data may be dependent, as in time series or reinforcement-learning trajectories.
We prove that the law of robustness is unaffected,
\emph{at the level of the rate}, by Markovian dependence of the covariates; only the admissible
sample-size threshold is inflated by the relaxation time. Conditioning on the trajectory
preserves the independence of the label residuals, so the pairing step retains the
i.i.d.\ exponent; dependence affects only the empirical-noise and quadratic-trajectory
events, controlled by Paulin's inequality. The pseudo-spectral gap $\gamma$ of the chain
therefore enters the sample conditions but not the threshold $L^\star$.
Section~\ref{sec:markovgap} proves the law for Markov chains with a pseudo-spectral gap, and
Section~\ref{sec:beta} replaces the spectral hypothesis by $\beta$-mixing.

\subsection{Markov Chains with a Pseudo-Spectral Gap}\label{sec:markovgap}

\begin{assumption}[Markov model]\label{ass:markov}
The covariates $X_1,\dots,X_n$ form a stationary, time-homogeneous, $\varphi$-irreducible and
aperiodic Markov chain on $\R^d$ (a Polish state space, so the setting of \citep[Assumption~3.1]{Paulin15}
applies) with stationary
distribution $\mu$ satisfying $c$-isoperimetry, and with pseudo-spectral gap
$\gamma\in(0,1]$ in the sense of Paulin \citep{Paulin15} (for reversible chains, $\gamma$ may be
taken as the absolute spectral gap). Conditionally on the trajectory $X_{1:n}$, the labels
$y_1,\dots,y_n\in[-1,1]$ are independent, and there is a single probability kernel
$\nu(\cdot\,|\,x)$ from $\R^d$ to $[-1,1]$, common to all $i$, such that the conditional law of
$y_i$ given $X_{1:n}$ is $\nu(\cdot\,|\,X_i)$. Here a probability kernel from $\R^d$ to $[-1,1]$
assigns to every $x\in\R^d$ a probability measure $\nu(\cdot\,|\,x)$ on $[-1,1]$ such that
$x\mapsto\nu(A\,|\,x)$ is Borel measurable for every Borel set $A\subset[-1,1]$. Write
\begin{gather*}
 g(x)\;\coloneqq\;\int y\,\nu(dy\,|\,x),
 \tcsep
 z_i\;\coloneqq\;y_i-g(X_i)\;\in\;[-2,2],
 \tcsep
 \sigma^2\;\coloneqq\;\E_\mu\Var[y\,|\,x]\;\in\;(0,1],
\end{gather*}
where $\Var[y\,|\,x]$ denotes the variance of $\nu(\cdot\,|\,x)$. Fix
$\eps\in(0,\sigma^2]$, $\delta\in(0,1)$.
\end{assumption}

The dependence is controlled by Paulin's Bernstein inequality for Markov chains, stated below
in the form used in this paper.\footnote{The journal and arXiv versions of \citep{Paulin15}
number their results differently. We cite the statement from the journal version,
\citep[Theorem~3.4, eq.~(3.23)]{Paulin15}, and the proof from arXiv:1212.2015v5,
Theorem~3.11, eq.~(3.25). That version acknowledges that the published proof of the
Bernstein inequality on general state spaces is incomplete, and corrects it.}
Since Assumption~\ref{ass:markov} makes the chain stationary, we use its stationary case,
which has no correction for the initial distribution.

\begin{lemma}[{Bernstein inequality for Markov chains; statement:
\citep[Theorem~3.4]{Paulin15}; corrected proof: arXiv:1212.2015v5, Theorem~3.11}]
\label{lem:paulin}
Let $X_1,\dots,X_n$ be a time-homogeneous, $\varphi$-irreducible and aperiodic
Markov chain on a Polish state space, with unique stationary law $\mu$
and pseudo-spectral gap $\gamma\coloneqq\gamma_{\mathrm{ps}}>0$, and suppose the chain is
stationary, i.e.\ $X_1\sim\mu$ (the setting of \citep[Assumption~3.1]{Paulin15});
\emph{reversibility is not required} (this is the non-reversible form of \citep{Paulin15}). Let
$h\in L^2(\mu)$ satisfy $|h(x)-\E_\mu h|\le C$ for every $x$, and set $V_h\coloneqq\Var_\mu[h]$. Then
for all $t\ge0$,
\begin{equation}\label{eq:paulin}\begin{multlined}
 \Prob\Big[\Big|\sum_{i=1}^n h(X_i)-n\,\E_\mu h\Big|\ge t\Big]\tcbr
 \;\le\;2\exp\!\Big(-\frac{t^2\,\gamma}{8(n+1/\gamma)V_h+20\,t\,C}\Big)\,.
\end{multlined}\end{equation}
In particular, if $n\ge1/\gamma$ then $n+1/\gamma\le2n$, so the denominator is at most
$16nV_h+20tC$ and
\begin{equation}\label{eq:paulinconv}
 \Prob\Big[\Big|\sum_{i=1}^n h(X_i)-n\,\E_\mu h\Big|\ge t\Big]
 \;\le\;2\exp\!\Big(-\frac{\gamma\,t^2}{16\,nV_h+20\,t\,C}\Big).
\end{equation}
\end{lemma}

For reversible chains, Appendix~\ref{app:gap} (Lemma~\ref{rem:psgap}) permits $\gamma$
to be the absolute spectral gap.

Two trajectory-level lemmas replace their i.i.d.\ counterparts; the label-noise inputs,
including the pairing step that beats $Q$, require no modification beyond
conditioning on the trajectory.

\begin{lemma}[Empirical noise level, Markov case]\label{lem:noisemarkov}
Under Assumption~\ref{ass:markov}, if $n\ge1/\gamma$ then for every $\xi\in(0,1]$,
\[
 \Prob\Big[\frac1n\sum_{i=1}^nz_i^2<\sigma^2-\frac\xi4\Big]
 \;\le\;2\exp\!\Big(-\frac{\gamma\,n\xi^2}{1200}\Big)
 +\exp\!\Big(-\frac{n\xi^2}{2048}\Big).
\]
\end{lemma}
\begin{proof}
Write $\Var[y|X_i]\coloneqq\Var[y_i\,|\,X_i]$ and split
\[
 \frac1n\sum_iz_i^2
 =\underbrace{\frac1n\sum_i\Var[y|X_i]}_{(a)}  + \underbrace{\frac1n\sum_i\big(z_i^2-\Var[y|X_i]\big)}_{(b)}
 .
\]
\emph{(a): chain term.} Apply \eqref{eq:paulinconv} to $h(x)=\Var[y|x]\in[0,1]$, so $C\le1$ and
$V_h\le\E_\mu h^2\le\E_\mu h\le1$, with $t=n\xi/8$:
\begin{tcmultline}
 \Prob\Big[\sum_i\Var[y|X_i]\le n\sigma^2-\frac{n\xi}8\Big]
 \le 2\exp\!\Big(-\frac{\gamma(n\xi/8)^2}{16n+\frac{20n\xi}8}\Big)\tcbr
 \le 2\exp\!\Big(-\frac{\gamma n\xi^2}{64\cdot 18.5}\Big)
 \le 2e^{-\gamma n\xi^2/1200}.
\end{tcmultline}
\emph{(b): conditional term.} 
Applying Lemma~\ref{lem:azuma} to $V_i=-z_i^2+\Var[y|X_i]$ with $B=4$ and filtration 
$\mathcal G_i=\sigma(X_{1:n},y_{1:i})$ for $s=n\xi/8$ gives
\begin{tcmultline}
 \Prob\Big[\sum_i\big(z_i^2-\Var[y|X_i]\big)\le-\frac{n\xi}8\Big]
 \;\le\;\exp\!\Big(-\frac{(n\xi/8)^2}{32n}\Big)\tcbr
 \;=\;\exp\!\Big(-\frac{n\xi^2}{2048}\Big).
\end{tcmultline}

\noindent On the complements of both events,
$\frac1n\sum_iz_i^2\ge\sigma^2-\xi/8-\xi/8=\sigma^2-\xi/4$.
\end{proof}

\begin{lemma}[Quadratic concentration along the chain]\label{lem:quadmarkov}
Under Assumption~\ref{ass:markov}, let $f:\R^d\to[-1,1]$ be $\Lambda$-Lipschitz, let
$a_i\coloneqq f(X_i)-\E_\mu f$, and let $v_0\ge c\Lambda^2/d$. If $v_0\ge\frac12$ then
$\sum_{i=1}^na_i^2\le8nv_0$ deterministically. If $v_0<\frac12$ and $n\ge1/\gamma$, then
\[
 \Prob\Big[\sum_{i=1}^na_i^2>8nv_0\Big]\;\le\;2\exp\!\Big(-\frac{\gamma\,n\,v_0}{28}\Big).
\]
\end{lemma}
\begin{proof}
If $v_0\ge\frac12$ then $a_i^2\le4\le8v_0$, giving the deterministic claim. Assume
$v_0<\frac12$ and apply \eqref{eq:paulinconv} to $h\coloneqq a^2=(f-\E_\mu f)^2\in[0,4]$, so
$|h-\E_\mu h|\le4\eqqcolon C$. Set $v\coloneqq c\Lambda^2/d\le v_0$. If $v=0$, then $a=0$
$\mu$-a.s.\ (Definition~\ref{def:isop}) and the claim is trivial; assume $v>0$. By
$c$-isoperimetry, $\Prob_\mu[|a|\ge t]\le2e^{-t^2/(2v)}$, so Corollary~\ref{cor:sqmom} gives
$\E_\mu h\le4v\le4v_0$ and $V_h\le\E_\mu h^2=\E_\mu a^4\le16v^2\le16v_0^2$.
Applying Lemma~\ref{lem:paulin} with $t=4nv_0$ gives
\begin{align*}
 &\Prob\Big[\sum_ia_i^2\ge n\E_\mu h+4nv_0\Big]\\
 &\quad\le2\exp\!\Big(-\frac{\gamma\,(4nv_0)^2}{16n\cdot16v_0^2+20\cdot4nv_0\cdot4}\Big)\\
 &\quad=2\exp\!\Big(-\frac{16\,\gamma\,n\,v_0}{256v_0+320}\Big)
 \le2\exp\!\Big(-\frac{\gamma n v_0}{28}\Big).
\end{align*}
using $256v_0+320\le 448$ for $v_0<\frac12$. Since
$n\E_\mu h+4nv_0\le8nv_0$, the claim follows.
\end{proof}

Conditioning on the trajectory leaves the labels independent and centred, so the pairing
step keeps its i.i.d.\ Hoeffding exponent on any $X_{1:n}$-measurable event bounding
$\sum_ia_i^2$, such as the one supplied by Lemma~\ref{lem:quadmarkov}.

\begin{lemma}[Conditional pairing along the trajectory]\label{lem:condpair}
Under Assumption~\ref{ass:markov}, let $f:\R^d\to\R$ be measurable with $\E_\mu|f|<\infty$,
let $a_i\coloneqq f(X_i)-\E_\mu f$,
and let $\cA$ be any event measurable with respect to $X_{1:n}$ on which
$\sum_ia_i^2\le T$. Then for all $s\ge0$,
\[
 \Prob\Big[\Big\{\sum_{i=1}^n z_i a_i\ge s\Big\}\cap\cA\Big]
 \;\le\;\exp\!\Big(-\frac{s^2}{8T}\Big)\,,
\]
where, when $T=0$, the right-hand side is interpreted as $0$ for $s>0$ and $1$ for $s=0$.
\end{lemma}
\begin{proof}
We condition on $X_{1:n}$: the $a_i$ are then deterministic constants, and the $z_i$ are
independent and centered, so each product $z_ia_i$ is centered with
$z_ia_i\in[-2|a_i|,2|a_i|]$. Applying Fact~\ref{fact:hoeffding} conditionally to each
$z_ia_i$ gives $\E[e^{\lambda z_ia_i}\,|\,X_{1:n}]\le e^{2\lambda^2a_i^2}$; multiplying the
conditional MGFs (conditional independence) and applying Markov's inequality gives
$\Prob[\sum_iz_ia_i\ge s\,|\,X_{1:n}]\le\exp(-\frac{s^2}{8\sum_ia_i^2})$ upon optimizing $\lambda$. Since $\cA$ is
$X_{1:n}$-measurable with $\sum_ia_i^2\le T$ on $\cA$, integrating over $\cA$ gives the claim.
\end{proof}

We verify the master theorem conditionally on the Markov trajectory: the label-pairing
slot retains its i.i.d.\ exponent, while Lemmas~\ref{lem:noisemarkov}
and~\ref{lem:quadmarkov} replace the two trajectory-level concentration inputs, so
$\gamma$ appears only in the admissible sample sizes, never in $L^\star$.

\begin{theorem}[Law of robustness for Markovian data]\label{thm:markov}
Let Assumption~\ref{ass:markov} hold with $c>0$, and let $\cF$ admit a
$(p,J,W)$-parametrization of scalar functions. If
\[
 \gamma\, n\,\eps^{2}\;\ge\;2^{13}\,\log\!\Big(\frac{16}{\delta}\Big)
 \qquad\text{and}\qquad
 n\;\ge\;\frac{2^{10}\sqrt7\,Q}{\eps\,\sqrt{\gamma}},
\]
with $Q$ as in \eqref{eq:Q}, then with probability at least $1-\delta$, simultaneously for all
$w\in\cW$:
\begin{tcmultline}
 \frac1n\sum_{i=1}^n\big(f_w(X_i)-y_i\big)^2\le\sigma^2-\eps
 \tcsep\Longrightarrow\qquad
 \Lip(f_w)\;\ge\;\frac{\eps}{2^{9}}\,\sqrt{\frac{n\,d}{c\,Q}}\;\eqqcolon\;L^\star .
\end{tcmultline}
In particular, the lower bound coincides, up to the absolute constant, with the i.i.d.\ bound of
Theorem~\ref{thm:baseline}; Markovian dependence enters only through the sample-size
conditions, polynomially in the relaxation time $1/\gamma$.
\end{theorem}
\begin{proof}
We verify the slots of Theorem~\ref{thm:master} with $K=1$, $\mathrm{Lip}_\bullet=\Lip$,
$\tau$ the clipping to $[-1,1]$, trivial latent index $k_i\equiv1$, and $\cC$ the full
space, so that \emph{(S0)} holds with zero failure probability. Let
$\cN\coloneqq\cN_{L^\star}$ (Lemma~\ref{lem:net}),
$v^\star\coloneqq c(L^\star)^2/d=\frac{n\eps^2}{2^{18}Q}$, and take the single centring
vector $m^{(1)}(f')\coloneqq\E_\mu f'\in[-1,1]$ (the stationary mean), so that
$a_i(f')=f'(X_i)-\E_\mu f'$; since the index is trivial,
$G_2=\{|\sum_iz_i|\le\frac{n\eps}{16}\}$. Throughout, $n\ge1/\gamma$: indeed
$\gamma n\ge2^{13}\log(16/\delta)/\eps^2\ge2^{13}\log16>1$, so
Lemmas~\ref{lem:noisemarkov} and~\ref{lem:quadmarkov} are in force.

\emph{(S1).} By Lemma~\ref{lem:noisemarkov} with $\xi=\eps/2$,
$\Prob[G_1^c]\le2e^{-\gamma n\eps^2/4800}+e^{-n\eps^2/8192}
\le\frac\delta8+\frac\delta{16}\le\frac\delta4$, using
$\gamma n\eps^2\ge2^{13}\log(16/\delta)\ge4800\log(16/\delta)$ for the first term and
$n\eps^2\ge\gamma n\eps^2\ge8192\log(16/\delta)$ (here $\gamma\le1$) for the second.

\emph{(S2) and (S3).} Conditionally on the
trajectory the $z_i$ are independent, centered, in $[-2,2]$; by
Lemma~\ref{lem:globalsums} (with $\cG_0=\sigma(X_{1:n})$),
$\Prob[G_2^c]\le2e^{-n\eps^2/2048}\le\delta/8\le\delta/4$ and
$\Prob[G_3^c]\le e^{-n\eps^2/2048}\le\delta/16\le\delta/8$.
Note that both bounds are \emph{free of $\gamma$}.

\emph{(S4).} Define the trajectory event
$\cA\coloneqq\bigcap_{f'\in\cN}\{\sum_ia_i(f')^2\le8nv^\star\}$. Since $\cN$ is finite and each
$a_i(f')$ is a function of $X_i$, $\cA$ is $X_{1:n}$-measurable, as Lemma~\ref{lem:condpair}
requires at \emph{(S5)}. Note that each $f'\in\cN$ has $c\Lip(f')^2/d\le v^\star$.
If $v^\star\ge\frac12$,
then $\cA$ holds deterministically by Lemma~\ref{lem:quadmarkov}. If $v^\star<\frac12$, then by
Lemma~\ref{lem:quadmarkov} with $v_0=v^\star$ and the union bound,
\[
 \Prob[\cA^c]\le2|\cN|\,e^{-\gamma nv^\star/28}\le2\cdot\frac\delta{16}=\frac\delta8
\]
by Corollary~\ref{cor:netsum}, because the second sample condition gives
$\frac{\gamma nv^\star}{28}=\frac{\gamma n^2\eps^2}{28\cdot2^{18}Q}
\ge\frac{\gamma\eps^2}{28\cdot2^{18}Q}\cdot
\frac{7\cdot2^{20}Q^2}{\gamma\eps^2}
=Q$. This is the only place the burn-in is
used; the factor $|\cN|$ in this failure bound is justified exactly by it
(cf.\ the paragraph before Theorem~\ref{thm:master}).

\emph{(S5).} For $f'\in\cN$, by Lemma~\ref{lem:condpair} with $T=8nv^\star$,
\begin{tcmultline}
 \Prob\Big[\Big\{\sum_iz_ia_i(f')\ge\frac{n\eps}{16}\Big\}\cap\cA\Big]
 \le\exp\!\Big(-\frac{(n\eps/16)^2}{64\,nv^\star}\Big)\tcbr
 =\exp\!\Big(-\frac{n\eps^2}{2^{14}\,v^\star}\Big)
 =e^{-2^4Q},
\end{tcmultline}
whence, by Corollary~\ref{cor:netsum},
$\sum_{f'\in\cN}\Prob\big[\{\sum_iz_ia_i(f')\ge\frac{n\eps}{16}\}\cap\cA\big]
\le|\cN|e^{-16Q}\le\delta/16\le\delta/8$.

Summing the slot budgets, (S0) through (S5) contribute
$0+\frac\delta4+\frac\delta4+\frac\delta8+\frac\delta8+\frac\delta8=\frac{7\delta}8\le\delta$.
In particular, the only bounds carrying the factor $|\cN|$ are the net-indexed slots (S4)
and (S5): (S4) is enabled by the burn-in and (S5) by the choice $E=16Q\ge Q$, and
no $f$-independent failure probability is multiplied by $|\cN|$.
Theorem~\ref{thm:master} therefore applies and gives, with probability at least $1-\delta$,
that every $w\in\cW$ fitting at level $\sigma^2-\eps$ has $\Lip(f_w)>L^\star$, hence
$\Lip(f_w)\ge L^\star$.
\end{proof}

The next proposition is the Markov analogue of Proposition~\ref{prop:overparam}. Its proof
follows the i.i.d.\ one with a single substantive change: the empirical noise level
$\frac1n\sum_iz_i^2$ is bounded by Lemma~\ref{lem:noisemarkov} instead of
Lemma~\ref{lem:noise}. The other sums over the residuals $z_i$ are again controlled
conditionally on the covariates $X_{1:n}$, and only the verification that the $z_i$ are
conditionally centered now uses Assumption~\ref{ass:markov}.

\begin{proposition}[Necessity of overparametrization, Markov case]\label{prop:overparammarkov}
Let Assumption~\ref{ass:markov} hold, let $\cF$ admit a $(p,J,W)$-parametrization of
scalar Borel measurable functions, and suppose $n\ge1/\gamma$. If $n\eps^2\ge1024\,Q$, with $Q$ as in
\eqref{eq:Q}, then with probability at least
$1-2e^{-\gamma n\eps^2/4800}-3e^{-n\eps^2/8192}$, simultaneously for all $w\in\cW$:
\[
 \frac1n\sum_{i=1}^n\big(f_w(X_i)-y_i\big)^2\;>\;\sigma^2-\eps .
\]
\end{proposition}
\begin{proof}
By Lemma~\ref{lem:trunc},
$\frac1n\sum_i(\tau f_w(X_i)-y_i)^2\le\frac1n\sum_i(f_w(X_i)-y_i)^2$ for every $w$, so it
suffices to rule out below-noise fits by the truncated class. Set
$\cG_0\coloneqq\sigma(X_{1:n})$ and $\cG_i\coloneqq\sigma(\cG_0,z_1,\dots,z_i)$. Under
Assumption~\ref{ass:markov}, conditionally on $X_{1:n}$ the $z_i$ are independent and
centered, so $\E[z_i\,|\,\cG_{i-1}]=\E[z_i\,|\,X_{1:n}]=0$ and $|z_i|\le2$
(for bounded measurable $h$, conditional independence gives
$\E[z_i\,h(z_{1:i-1})\,|\,\cG_0]=\E[z_i\,|\,\cG_0]\,\E[h(z_{1:i-1})\,|\,\cG_0]$,
which characterizes $\E[z_i\,|\,\cG_{i-1}]=\E[z_i\,|\,\cG_0]$). Define the
events
\begin{gather*}
 G_1\coloneqq\Big\{\frac1n\sum_iz_i^2\ge\sigma^2-\frac{\eps}{8}\Big\},\tcsep
 G_3\coloneqq\Big\{\sum_iz_i\big(-g(X_i)\big)\le\frac{n\eps}{16}\Big\}.
\end{gather*}
Lemma~\ref{lem:noisemarkov} with $\xi=\eps/2\in(0,1]$ (in force since $n\ge1/\gamma$)
gives $\Prob[G_1^c]\le2e^{-\gamma n\eps^2/4800}+e^{-n\eps^2/8192}$, and
Lemma~\ref{lem:globalsums}(ii) (with $K=1$ and the filtration above; its hypotheses are
exactly the conditional centering just verified) gives
$\Prob[G_3^c]\le e^{-n\eps^2/2048}$.

Let $\cN\coloneqq\cN_\infty^{\cW}$ be the parameter net of Lemma~\ref{lem:net} with $L=\infty$. For
fixed $w'\in\cN$, the variables $V_i\coloneqq z_i\,\tau f_{w'}(X_i)$ are
$\cG_i$-measurable ($\tau\circ f_{w'}$ is Borel, as $f_{w'}$ is by hypothesis) with
$|V_i|\le2$ and
$\E[V_i\,|\,\cG_{i-1}]=\tau f_{w'}(X_i)\,\E[z_i\,|\,\cG_{i-1}]=0$, since
$\tau f_{w'}(X_i)$ is $\cG_0$-measurable; Lemma~\ref{lem:azuma} with $B=2$ and
$s=\frac{n\eps}{8}$ gives
\begin{tcmultline}
 \Prob\Big[\sum_iz_i\,\tau f_{w'}(X_i)\ge\frac{n\eps}{8}\Big]
 \tcbr\;\le\;\exp\Big(-\frac{(n\eps/8)^2}{8n}\Big)\;=\;e^{-n\eps^2/512}.
\end{tcmultline}
Corollary~\ref{cor:netsum} applies with $E=n\eps^2/512$, since $n\eps^2\ge1024\,Q$ gives
$E\ge2Q$, whence $E-Q\ge E/2=n\eps^2/1024$. Summing over $\cN$ and using also
$\delta/16<1$ in the last step,
\begin{tcmultline}
 \Prob\Big[\exists w'\in\cN:\ \sum_iz_i\,\tau f_{w'}(X_i)\ge\frac{n\eps}{8}\Big]\tcbr
 \;\le\;|\cN|\,e^{-n\eps^2/512}
 \;\le\;e^{-(E-Q)}\,\frac{\delta}{16}
 \;\le\;e^{-n\eps^2/1024}.
\end{tcmultline}

On $H\coloneqq G_1\cap G_3\cap
\bigcap_{w'\in\cN}\big\{\sum_iz_i\,\tau f_{w'}(X_i)<\frac{n\eps}{8}\big\}$, no $w\in\cW$
fits below $\sigma^2-\eps$. Indeed, Lemmas~\ref{lem:net} and~\ref{lem:decomp} are
sample-path statements and apply with $x_i=X_i$. Suppose
$\frac1n\sum_i(\tau f_w(X_i)-y_i)^2\le\sigma^2-\eps$ for some $w\in\cW$. Since
$|y_i|\le1$, Lemma~\ref{lem:net} gives $w'\in\cN$ with
$\frac1n\sum_i(\tau f_{w'}(X_i)-y_i)^2\le\sigma^2-\eps/2$. By Lemma~\ref{lem:decomp} with
$K=1$, $\xi=\eps/2$ and $f=\tau f_{w'}$ (its first hypothesis holds on $G_1$),
$\sum_iz_i\big(\tau f_{w'}(X_i)-g(X_i)\big)\ge\frac38\,n\,\frac\eps2=\frac{3}{16}n\eps$.
On $G_3$, $\sum_iz_ig(X_i)\ge-\frac{n\eps}{16}$, whence
$\sum_iz_i\,\tau f_{w'}(X_i)\ge\frac{3}{16}n\eps-\frac{1}{16}n\eps=\frac{n\eps}{8}$,
contradicting membership in $H$. Finally
\begin{tcmultline}
 \Prob[H^c]\;\le\;2e^{-\gamma n\eps^2/4800}+e^{-n\eps^2/8192}\tcbr
 +e^{-n\eps^2/2048}+e^{-n\eps^2/1024}\tcbr
 \;\le\;2e^{-\gamma n\eps^2/4800}+3e^{-n\eps^2/8192},
\end{tcmultline}
since $e^{-n\eps^2/2048}$ and $e^{-n\eps^2/1024}$ are each at most $e^{-n\eps^2/8192}$.
The event in the statement is an intersection over the uncountable set $\cW$ and need not
be measurable. As in Remark~\ref{rem:measurable}, the bound is carried by $H$, which is a
finite intersection of measurable events, hence measurable, and is contained in that event.
\end{proof}

The failure probability in Proposition~\ref{prop:overparammarkov} is small only once
$\gamma n\eps^2$ is large, because of its first term. Under the first sample condition of
Theorem~\ref{thm:markov}, $\gamma n\eps^2\ge2^{13}\log(16/\delta)$, which also gives
$n\eps^2\ge2^{13}\log(16/\delta)$ since $\gamma\le1$, the two terms are at most
$2(\delta/16)^{8192/4800}+3\,(\delta/16)\le\frac{5\delta}{16}$. The paper applies the
proposition twice, in Remark~\ref{rem:whygamma} immediately below and in the slow-mixing
open problem of Section~\ref{sec:discussion}, and both applications assume this sample
condition.

\begin{remark}[Why the threshold is $\gamma$-free, and where the burn-in comes from]
\label{rem:whygamma}
\emph{Why the threshold is $\gamma$-free.}
Conditionally on $X_{1:n}$ the labels are independent and centered, so
Lemma~\ref{lem:condpair} is Hoeffding's bound applied conditionally. Since
$v^\star=\frac{n\eps^2}{2^{18}Q}$ by \eqref{eq:vstar}, as in Theorem~\ref{thm:baseline}, the
lemma gives the net-indexed \emph{(S5)} exponent $\frac{n\eps^2}{2^{14}v^\star}=16Q$. The same
conditioning makes \emph{(S2)} and \emph{(S3)} $\gamma$-free. Hence $L^\star$ is the
threshold of Theorem~\ref{thm:baseline} verbatim, and no $\gamma$ enters it.

\emph{Where the burn-in enters.}
The chain enters at the two slots where the trajectory itself must concentrate:
\emph{(S1)}, through Lemma~\ref{lem:noisemarkov}, and \emph{(S4)}, through
Lemma~\ref{lem:quadmarkov}. The net-indexed \emph{(S4)} exponent $\gamma nv^\star/28$ grows
with $v^\star$, while the \emph{(S5)} exponent $\frac{n\eps^2}{2^{14}v^\star}$ shrinks with
it. Since \emph{(S5)} fixes $v^\star$, the requirement that the \emph{(S4)} exponent be at
least $Q$ becomes a condition on $n$, and it is exactly the second sample condition of
Theorem~\ref{thm:markov}.

This burn-in cannot be avoided where the theorem has content.
Lemma~\ref{lem:quadmarkov} is deterministic when $v^\star\ge\frac12$, that is, when
$n\eps^2\ge2^{17}Q$. In that range $\cA$ holds surely, and the chain enters through
\emph{(S1)} alone. But in that range below-noise fits are themselves rare. The first sample
condition of Theorem~\ref{thm:markov}, $\gamma n\eps^2\ge2^{13}\log(16/\delta)$, gives
$\gamma n\ge2^{13}\log16>1$ since $\eps\le1$. Hence
Proposition~\ref{prop:overparammarkov} applies: under Assumption~\ref{ass:markov},
below-noise fits occur with probability at most $5\delta/16$ unless $Q>n\eps^2/1024$, that
is, unless $v^\star<\frac{1024}{2^{18}}=\frac1{256}$. Wherever the theorem has content,
therefore, $v^\star<\frac12$, and the probabilistic branch of Lemma~\ref{lem:quadmarkov} is
the one in force. Dependence is thus charged to the sample size and not to the threshold.
\end{remark}

\subsection{Beyond Spectral Gaps: A Law of Robustness for $\beta$-Mixing
Sequences}\label{sec:beta}

The Markov structure entered the proof of Theorem~\ref{thm:markov} at exactly one point:
Paulin's inequality \eqref{eq:paulinconv}, used for the two trajectory-level events (the
empirical noise level and the quadratic functional $\sum_ia_i^2$). Both events concern sums of
bounded functionals along the trajectory, and any mechanism converting such sums into
i.i.d.-like concentration yields the law. In this subsection we carry this out for stationary
\emph{absolutely regular} ($\beta$-mixing) sequences, with no Markov or spectral hypothesis
at all, by Berbee's coupling applied to every other block of the trajectory. The mixing time
enters through a block length $r$, which plays the role of the relaxation time $1/\gamma$ of
Theorem~\ref{thm:markov}; the rate and its absolute constant are again unchanged.

Dependence is measured by the $\beta$-mixing coefficient, which compares the joint
probabilities of two bodies of information with the products that independence would give.

\begin{definition}[$\beta$-mixing coefficients]\label{def:betamix}
For two sub-$\sigma$-fields $\mathcal A,\mathcal B$ of a probability space,
\[
 \beta(\mathcal A,\mathcal B)\;\coloneqq\;\tfrac12\,
 \sup\ \sum_{i=1}^{I}\sum_{j=1}^{J}\big|\Prob[A_i\cap B_j]-\Prob[A_i]\Prob[B_j]\big|,
\]
the supremum over all pairs of finite partitions $\{A_1,\dots,A_I\}\subset\mathcal A$ and
$\{B_1,\dots,B_J\}\subset\mathcal B$ of the sample space. For a stationary sequence
$X=(X_i)_{i\ge1}$, the \emph{$\beta$-mixing coefficient at lag $k\ge1$} is
\[
 \beta(k)\;\coloneqq\;\sup_{t\ge1}\ \beta\big(\sigma(X_1,\dots,X_t),\,\sigma(X_{t+k},X_{t+k+1},\dots)\big).
\]
The sequence is \emph{absolutely regular}, or \emph{$\beta$-mixing}, if $\beta(k)\to0$
(see \citep[eqs.~(1.5) and~(2.2)]{Bradley05}).
\end{definition}

For each pair of partitions, half the sum in $\beta(\mathcal A,\mathcal B)$ is the
total-variation distance between the joint table $(\Prob[A_i\cap B_j])_{i,j}$ and the product
table $(\Prob[A_i]\Prob[B_j])_{i,j}$, and the coefficient takes the worst pair. It lies in
$[0,1]$ and vanishes exactly when $\mathcal A$ and $\mathcal B$ are independent
\citep[eqs.~(1.9) and~(1.10)]{Bradley05}. Thus $\beta(k)$ measures how strongly the future
$k$ steps ahead still depends on the past. It is non-increasing in $k$, and an i.i.d.\
sequence has $\beta(k)=0$ for all $k$. If $\mathcal A'\subset\mathcal A$ and
$\mathcal B'\subset\mathcal B$, then $\beta(\mathcal A',\mathcal B')\le\beta(\mathcal A,\mathcal B)$,
since every pair of partitions admissible for the smaller $\sigma$-fields is admissible for the
larger ones. Consequently, for every measurable map $\phi$, the stationary sequence
$(\phi(X_i))_{i\ge1}$ is $\beta$-mixing with coefficients at most $\beta(k)$.

Berbee's coupling lemma gives $\beta$ an operational meaning. Given random elements $U$ and
$V$, it replaces $V$ by a copy $\widehat V$ with the same law
that is independent of $U$, and $\widehat V$ differs from $V$ only on an event of probability
$\beta(\sigma(U),\sigma(V))$. To build $\widehat V$, the lemma treats each value $u$ of
$U$ separately. Given $U=u$, the variable $V$ follows its conditional law, and the lemma
changes $V$, only where necessary, into a variable $\widehat V$ whose conditional law given
$U=u$ is the unconditional law of $V$. An independent uniform variable $W$ supplies the
randomness for these changes, which the data alone cannot always provide
\citep[Section~5.3]{Rio17}. Since this law does not depend on $u$, $\widehat V$ is independent
of $U$. In the proof of Theorem~\ref{thm:beta}, we split the trajectory into blocks of length
$r$ and apply the lemma to every other block, with a fresh $W$ for each block and $U$
everything before the block, including the earlier uniform variables. The resulting blocks are exactly independent and coincide with
the true blocks except on an event of probability at most $\beta(r)$ per block, which is
charged to slot \emph{(S0)}.

\begin{fact}[Berbee's coupling lemma; {\citep[Corollary~4.2.5]{Berbee79}}, see also
{\citep[Lemma~5.1 and its proof in Section~5.3]{Rio17}}]\label{fact:berbee}
Let $U$ and $V$ be random elements of Polish spaces $\mathcal U$ and $\mathcal V$, defined on a
probability space that also carries a random variable $W$ uniform on $[0,1]$ and independent of
$(U,V)$. Then there exists a random element $\widehat V$ of $\mathcal V$, measurable with
respect to $\sigma(U,V,W)$, such that $\widehat V$ has the same law as $V$, $\widehat V$ is
independent of $U$, and
\[
 \Prob\big[\widehat V\neq V\big]\;=\;\beta\big(\sigma(U),\sigma(V)\big).
\]
\end{fact}

Throughout this subsection, fix a block length $r\in\{1,\dots,n\}$ and partition
$\{1,\dots,n\}$ into $M\coloneqq\lceil n/r\rceil$ consecutive blocks
$I_j\coloneqq\{(j-1)r+1,\dots,\min(jr,n)\}$, $j=1,\dots,M$; every block except possibly the
last has length exactly $r$, so two consecutive blocks of the same parity are always
separated by one \emph{full} block of the other parity. Write $J_{\mathrm o}$ and
$J_{\mathrm e}$ for the sets of odd and even block indices. All statements of this subsection
are made on the enlargement $(\widetilde\Omega,\widetilde{\Prob})\coloneqq
(\Omega\times[0,1]^{\mathbb N},\Prob\otimes\lambda^{\otimes\mathbb N})$, which carries i.i.d.\
uniform variables $(W_\ell)_{\ell\ge1}$ independent of the data $(X_{1:n},y_{1:n})$; we keep
writing $\Prob$ for $\widetilde{\Prob}$. The data lift to the enlargement with unchanged joint
law, which in particular preserves the conditional label structure of
Assumption~\ref{ass:beta} below. The conclusion of Theorem~\ref{thm:beta} concerns an event of
the data alone, so its probability is the same on both spaces, and the enlargement adds no
assumption.

The coupling construction below conditions on the auxiliary uniforms $(W_\ell)$ as well as on
the data. The next lemma shows that this does not increase the $\beta$-coefficient, as long as
the adjoined information is independent of the past and the future jointly.

\begin{lemma}[Adjoining independent information does not increase $\beta$]\label{lem:betajoin}
Let $\mathcal A$, $\mathcal B$, $\mathcal W$ be sub-$\sigma$-algebras of a common probability
space, with $\mathcal W$ independent of $\mathcal A\vee\mathcal B$, where
$\mathcal A\vee\mathcal B\coloneqq\sigma(\mathcal A\cup\mathcal B)$ denotes the smallest
$\sigma$-field containing $\mathcal A$ and $\mathcal B$. Then
\[
 \beta(\mathcal A\vee\mathcal W,\mathcal B)\;\le\;\beta(\mathcal A,\mathcal B).
\]
\end{lemma}
\begin{proof}
Let $\{C_i\}\subset\mathcal A\vee\mathcal W$ and $\{B_j\}\subset\mathcal B$ be finite
partitions.
For $B\in\mathcal B$, the $\mathcal A$-measurable variable
$Z\coloneqq\E[\mathbf 1_B\,|\,\mathcal A]$ is also a version of
$\E[\mathbf 1_B\,|\,\mathcal A\vee\mathcal W]$. Indeed, for $A\in\mathcal A$ and $D\in\mathcal W$,
the independence of $\mathcal W$ from $\mathcal A\vee\mathcal B$ gives
\begin{tcmultline}
 \E[\mathbf 1_B\mathbf 1_{A\cap D}]=\Prob[A\cap B]\,\Prob[D]\tcbr
 =\E[Z\mathbf 1_A]\,\Prob[D]=\E[Z\mathbf 1_{A\cap D}].
\end{tcmultline}
The sets $A\cap D$ form a $\pi$-system that contains the sample space and generates
$\mathcal A\vee\mathcal W$, so by Dynkin's $\pi$--$\lambda$ theorem the finite measures
$G\mapsto\E[\mathbf 1_B\mathbf 1_G]$ and $G\mapsto\E[Z\mathbf 1_G]$ agree on
$\mathcal A\vee\mathcal W$. Write $Z_j\coloneqq\E[\mathbf 1_{B_j}\,|\,\mathcal A]$ and
$p_j\coloneqq\Prob[B_j]$; by what was just shown, $Z_j$ is a version of
$\E[\mathbf 1_{B_j}\,|\,\mathcal A\vee\mathcal W]$, and hence
\begin{tcmultline}
 \sum_{i,j}\big|\Prob[C_i\cap B_j]-\Prob[C_i]\Prob[B_j]\big|\tcbr
 =\sum_{i,j}\big|\E[\mathbf 1_{C_i}(Z_j-p_j)]\big|\tcbr
 \le\sum_{j}\E\,|Z_j-p_j| .
\end{tcmultline}
For each sign pattern $\varepsilon\in\{+,-\}^J$, let
$A_\varepsilon\coloneqq\bigcap_{j\le J}S_j^{\varepsilon_j}$, where
$S_j^{+}\coloneqq\{Z_j\ge p_j\}$ and $S_j^{-}$ is its complement. These at most $2^J$ sets lie in
$\mathcal A$ and partition the sample space, and on each of them every difference $Z_j-p_j$
has constant sign. Hence
\begin{tcmultline}
 \E|Z_j-p_j|=\sum_\varepsilon\big|\E[(Z_j-p_j)\mathbf 1_{A_\varepsilon}]\big|\tcbr
 =\sum_\varepsilon\big|\Prob[A_\varepsilon\cap B_j]-\Prob[A_\varepsilon]\Prob[B_j]\big|,
\end{tcmultline}
and summing over $j$ gives $\sum_j\E|Z_j-p_j|\le2\beta(\mathcal A,\mathcal B)$.
Taking the supremum over $\{C_i\}$ and $\{B_j\}$ proves the claim.
\end{proof}

\begin{lemma}[Independent blocks by coupling]\label{lem:blockcouple}
Let $(X_i)_{i\ge1}$ be a stationary sequence in $\R^d$ with $\beta$-mixing coefficients
$(\beta(k))_{k\ge1}$, let $X_1,\dots,X_n$ be its first $n$ terms, and let $r$,
$(I_j)_{j\le M}$ be as above. On the enlargement there
exist random blocks $\widehat B_j=(\widehat X_i)_{i\in I_j}$, $j=1,\dots,M$, such that:
\emph{(i)} $\widehat B_j$ has the same law as $B_j\coloneqq(X_i)_{i\in I_j}$ for every $j$;
\emph{(ii)} the family $(\widehat B_j)_{j\in J_{\mathrm o}}$ is mutually independent, and so is
$(\widehat B_j)_{j\in J_{\mathrm e}}$;
\emph{(iii)} the agreement event
$\mathcal C\coloneqq\bigcap_{j\le M}\{\widehat B_j=B_j\}$ satisfies
${\Prob[\mathcal C^c]\le(M-2)^+\beta(r)\le\frac nr\,\beta(r)}$.
\end{lemma}
\begin{proof}
Construct the odd family first. List the odd blocks in order as $O_1,\dots,O_{N}$ and let
$e_\ell$ denote the last index of $O_\ell$; since the block preceding an odd block is a full
even block, the first index of $O_\ell$ is $e_{\ell-1}+r+1$ for $2\le\ell\le N$. Set
$\widehat O_1\coloneqq O_1$. Inductively, given $\widehat O_1,\dots,\widehat O_{\ell-1}$ measurable
with respect to $\sigma(X_{1:e_{\ell-1}})\vee\sigma(W_1,\dots,W_{\ell-1})$ and mutually
independent, apply Fact~\ref{fact:berbee} with $U\coloneqq(X_{1:e_{\ell-1}},W_1,\dots,W_{\ell-1})$
(a random element of a Polish space), $V\coloneqq O_\ell$, and the fresh uniform $W_\ell$: this yields
$\widehat O_\ell$ with the law of $O_\ell$, independent of
$\sigma(U)=\sigma(X_{1:e_{\ell-1}})\vee\sigma(W_1,\dots,W_{\ell-1})$, which contains
$\sigma(\widehat O_1,\dots,\widehat O_{\ell-1})$ by the induction hypothesis, so that
$\widehat O_1,\dots,\widehat O_\ell$ are mutually independent. Since $\widehat O_\ell$ is
measurable with respect to
$\sigma(U,O_\ell,W_\ell)\subset\sigma(X_{1:e_\ell})\vee\sigma(W_1,\dots,W_\ell)$, the induction
hypothesis holds at step $\ell+1$. Moreover, Lemma~\ref{lem:betajoin}, applied with
$\mathcal A=\sigma(X_{1:e_{\ell-1}})$, $\mathcal W=\sigma(W_1,\dots,W_{\ell-1})$ and
$\mathcal B=\sigma(O_\ell)$, removes the auxiliary uniforms, which are independent of the
process. Since every coordinate of $O_\ell$ is an $X_i$ with $i\ge e_{\ell-1}+r+1$,
monotonicity of $\beta$ in its second argument replaces $\sigma(O_\ell)$ by the future starting from that
index. The definition of $\beta(k)$ with $t=e_{\ell-1}$ and $k=r+1$, and the fact that
$\beta(k)$ is non-increasing in $k$, give the last two bounds:
\begin{tcmultline}
 \Prob\big[\widehat O_\ell\neq O_\ell\big]
 =\beta\big(\sigma(U),\sigma(O_\ell)\big)\tcbr
 \le\beta\big(\sigma(X_{1:e_{\ell-1}}),\sigma(X_i,\,i\ge e_{\ell-1}+r+1)\big)\tcbr
 \le\beta(r+1)\le\beta(r).
\end{tcmultline}
The even family is constructed in the same way from a disjoint set of auxiliary uniforms. Set
$\widehat B_j\coloneqq\widehat O_\ell$ when $I_j$ is the $\ell$-th odd block, likewise for even $j$,
and write $\widehat X_i$ for the coordinate of $\widehat B_j$ at position $i\in I_j$. The total number of couplings performed is $(|J_{\mathrm o}|-1)+(|J_{\mathrm e}|-1)=M-2$ when
$M\ge2$ (and none when $M=1$), so
$\Prob[\mathcal C^c]\le(M-2)^+\beta(r)$, and $M\le n/r+1$ gives
$(M-2)^+\le n/r$.
\end{proof}

\begin{assumption}[$\beta$-mixing model]\label{ass:beta}
The covariates $X_1,\dots,X_n$ are the first $n$ terms of a stationary sequence $(X_i)_{i\ge1}$ on $\R^d$
with one-dimensional marginal $\mu$ satisfying $c$-isoperimetry, and with $\beta$-mixing
coefficients $(\beta(k))_{k\ge1}$ (Definition~\ref{def:betamix}). Conditionally on the
trajectory $X_{1:n}$, the labels $y_1,\dots,y_n\in[-1,1]$ are independent, and there is a
single probability kernel $\nu(\cdot\,|\,x)$ from $\R^d$ to $[-1,1]$, common to all $i$, such that the
conditional law of $y_i$ given $X_{1:n}$ is $\nu(\cdot\,|\,X_i)$. Write
$g(x)\coloneqq\int y\,\nu(dy\,|\,x)$, $z_i\coloneqq y_i-g(X_i)\in[-2,2]$, and
$\sigma^2\coloneqq\E_\mu\Var[y\,|\,x]\in(0,1]$, where $\Var[y\,|\,x]$ denotes the variance
of $\nu(\cdot\,|\,x)$. Fix $\eps\in(0,\sigma^2]$, $\delta\in(0,1)$.
\end{assumption}

The two trajectory-level lemmas below are stated on the agreement event $\mathcal C$; its
function-independent failure probability is paid once, in the proof of
Theorem~\ref{thm:beta}.

\begin{lemma}[Empirical noise level, $\beta$-mixing case]\label{lem:noisebeta}
Under Assumption~\ref{ass:beta}, with $r$ and $\mathcal C$ as in
Lemma~\ref{lem:blockcouple}, for every $\xi\in(0,1]$,
\begin{tcmultline}
 \Prob\Big[\Big\{\frac1n\sum_{i=1}^nz_i^2<\sigma^2-\frac\xi4\Big\}\cap\mathcal C\Big]
 \;\le\;2\exp\!\Big(-\frac{n\xi^2}{128\,r}\Big)\tcbr
 +\exp\!\Big(-\frac{n\xi^2}{2048}\Big).
\end{tcmultline}
\end{lemma}
\begin{proof}
Split as in Lemma~\ref{lem:noisemarkov}:
$\frac1n\sum_iz_i^2=\frac1n\sum_i(z_i^2-\Var[y|X_i])+\frac1n\sum_i\Var[y|X_i]$.

\emph{Chain term.} Let $h(x)\coloneqq\Var[y|x]\in[0,1]$ and $T_j\coloneqq\sum_{i\in I_j}h(X_i)\in[0,|I_j|]$. On $\mathcal C$, $T_j=\widehat T_j\coloneqq
\sum_{i\in I_j}h(\widehat X_i)$ for every $j$, with $\widehat X_i$ as in
Lemma~\ref{lem:blockcouple}. Since the blocks partition $\{1,\dots,n\}$, one parity carries at least half the deficit:
\begin{tcmultline}
 \Big\{\sum_ih(X_i)\le n\sigma^2-\frac{n\xi}8\Big\}\cap\mathcal C\tcbr
 \;\subseteq\;\bigcup_{\mathrm{par}\in\{\mathrm o,\mathrm e\}}
 \Big\{\sum_{j\in J_{\mathrm{par}}}\widehat T_j\le
 \sum_{j\in J_{\mathrm{par}}}|I_j|\,\sigma^2-\frac{n\xi}{16}\Big\}.
\end{tcmultline}
Within each parity the $\widehat T_j$ are independent, by Lemma~\ref{lem:blockcouple}(ii), and
$\E\widehat T_j=\E T_j=|I_j|\sigma^2$, by Lemma~\ref{lem:blockcouple}(i), stationarity
(${X_i\sim\mu}$) and the $i$-independence of the label kernel. Padded with a fixed point of $\R^d$, the
blocks take values in $(\R^d)^r$; if $\Phi\coloneqq-\sum_j\widehat T_j$ reads only the first
$|I_j|$ entries of block $j$, then $\Phi$ has bounded differences $c_j=|I_j|\le r$ and $\sum_{j\in J_{\mathrm{par}}}c_j^2\le r\sum_j|I_j|=rn$, so
by Fact~\ref{fact:mcdiarmid}, with $t=n\xi/16$, each event, which is $\{\Phi\ge\E\Phi+t\}$, has
probability at most $\exp(-2t^2/(rn))=\exp(-n\xi^2/(128r))$.

\emph{Conditional term.} Given $X_{1:n}$, the variables $D_i\coloneqq z_i^2-\Var[y|X_i]$ are
independent, centered, with $|D_i|\le4$; by Lemma~\ref{lem:azuma} (with the filtration
$\mathcal G_i\coloneqq\sigma(X_{1:n},y_{1:i})$, $V_i=-D_i$ and $B=4$, as in
Lemma~\ref{lem:noisemarkov}) with $s=n\xi/8$,
$\Prob[\sum_iD_i\le-\frac{n\xi}8]\le e^{-n\xi^2/2048}$. On $\mathcal C$ and the complements of all three
events, $\frac1n\sum_iz_i^2\ge\sigma^2-\xi/8-\xi/8=\sigma^2-\xi/4$.
\end{proof}

\begin{lemma}[Quadratic concentration by blocking]\label{lem:quadbeta}
Under Assumption~\ref{ass:beta}, with $r$ and $\mathcal C$ as in
Lemma~\ref{lem:blockcouple}, let $f:\R^d\to[-1,1]$ be $\Lambda$-Lipschitz, let
$a_i\coloneqq f(X_i)-\E_\mu f$, and let $v_0\ge c\Lambda^2/d$. If $v_0\ge\frac12$ then
$\sum_{i=1}^na_i^2\le8nv_0$ deterministically. If $v_0<\frac12$, then
\[
 \Prob\Big[\Big\{\sum_{i=1}^na_i^2>8nv_0\Big\}\cap\mathcal C\Big]
 \;\le\;2\exp\!\Big(-\frac{n\,v_0}{6\,r}\Big).
\]
\end{lemma}
\begin{proof}
If $v_0\ge\frac12$ then $a_i^2\le4\le8v_0$, giving the deterministic claim. Assume
$v_0<\frac12$ and set $h\coloneqq a^2=(f-\E_\mu f)^2\in[0,4]$ and
$v\coloneqq c\Lambda^2/d\le v_0$. If $v=0$, then $a=0$ $\mu$-a.s.\
(Definition~\ref{def:isop}), so every $a_i=0$ a.s.\ and the claim is trivial; assume $v>0$.
By $c$-isoperimetry, $\Prob_\mu[|a|\ge t]\le2e^{-t^2/(2v)}$, so
Corollary~\ref{cor:sqmom} gives $\E_\mu h\le4v\le4v_0$ and
$\E_\mu h^2=\E_\mu a^4\le16v^2\le16v_0^2$. Let $H_j\coloneqq\sum_{i\in I_j}h(X_i)\in[0,4|I_j|]$ and
let $\widehat H_j\coloneqq\sum_{i\in I_j}h(\widehat X_i)$; on $\mathcal C$,
$\sum_ih(X_i)=\sum_{j\in J_{\mathrm o}}\widehat H_j+\sum_{j\in J_{\mathrm e}}\widehat H_j$.
Within each parity the $\widehat H_j$ are independent with $\E\widehat H_j=|I_j|\,\E_\mu h$
and, by Cauchy--Schwarz,
$\E\widehat H_j^2\le|I_j|\sum_{i\in I_j}\E_\mu h^2\le16|I_j|^2v_0^2\le16r|I_j|v_0^2$,
whence $\sum_{j\in J_{\mathrm{par}}}\E\widehat H_j^2\le16r nv_0^2$. By
Fact~\ref{fact:bernstein} (applied to the $|J_{\mathrm{par}}|$ independent variables
$U_j\coloneqq\widehat H_j-\E\widehat H_j\le4r\eqqcolon B$, whose total second moment is
$\sum_j\E U_j^2\le\sum_j\E\widehat H_j^2\le16r nv_0^2$, i.e.\ with
$\bar u\coloneqq16rnv_0^2/|J_{\mathrm{par}}|$) with $t=2nv_0$,
\begin{multline*}
 \Prob\Big[\sum_{j\in J_{\mathrm{par}}}U_j\ge2nv_0\Big]
 \le\exp\!\Big(-\frac{4n^2v_0^2}{2\big(16r nv_0^2+\tfrac{4r}3\cdot2nv_0\big)}\Big)\\
 =\exp\!\Big(-\frac{2nv_0}{r\,(16v_0+\tfrac83)}\Big)
 \le\exp\!\Big(-\frac{n\,v_0}{6\,r}\Big),
\end{multline*}
using $16v_0+\frac83<\frac{32}3$ for $v_0<\frac12$ (and $\frac{2\cdot3}{32}=\frac3{16}\ge\frac16$).
On $\mathcal C$, if neither parity sum deviates, then
$\sum_ih(X_i)\le n\,\E_\mu h+4nv_0\le8nv_0$; the claim follows by a union bound over the two
parities.
\end{proof}

\begin{lemma}[Conditional pairing, mixing case]\label{lem:condpairbeta}
The conclusion of Lemma~\ref{lem:condpair} holds verbatim under Assumption~\ref{ass:beta}.
\end{lemma}
\begin{proof}
The proof of Lemma~\ref{lem:condpair} conditions on $X_{1:n}$ and uses only that the $z_i$ are
then independent and centered with $z_ia_i\in[-2|a_i|,2|a_i|]$, and that the event $\cA$ is
$X_{1:n}$-measurable. Assumption~\ref{ass:beta} guarantees all of these.
\end{proof}

\begin{theorem}[Law of robustness for $\beta$-mixing data]\label{thm:beta}
Let Assumption~\ref{ass:beta} hold with $c>0$, and let $\cF$ admit a $(p,J,W)$-parametrization
of scalar functions. Suppose that for some block length $r\in\{1,\dots,n\}$,
\begin{gather*}
 n\,\eps^{2}\;\ge\;2^{13}\,r\,\log\!\Big(\frac{16}{\delta}\Big),
 \tcsep
 n\;\ge\;\frac{2^9\sqrt{6r}\;Q}{\eps},
 \qquad
 \frac nr\,\beta(r)\;\le\;\frac\delta8,
\end{gather*}
with $Q$ as in \eqref{eq:Q}. Then with probability at least $1-\delta$, simultaneously for all
$w\in\cW$:
\begin{tcmultline}
 \frac1n\sum_{i=1}^n\big(f_w(X_i)-y_i\big)^2\le\sigma^2-\eps
 \tcsep\Longrightarrow\qquad
 \Lip(f_w)\;\ge\;\frac{\eps}{2^{9}}\,\sqrt{\frac{n\,d}{c\,Q}}\;\eqqcolon\;L^\star .
\end{tcmultline}
The lower bound and its absolute constant coincide with Theorem~\ref{thm:baseline}; the
dependence enters only through the sample-size conditions and the choice of $r$.
\end{theorem}
\begin{proof}
We verify the slots of Theorem~\ref{thm:master} on the enlargement carrying the coupled
blocks of Lemma~\ref{lem:blockcouple}, with $K=1$, $\mathrm{Lip}_\bullet=\Lip$, $\tau$ the
clipping to $[-1,1]$, trivial latent index $k_i\equiv1$, and $\cC$ the agreement event of
Lemma~\ref{lem:blockcouple}(iii). Let $\cN\coloneqq\cN_{L^\star}$ (Lemma~\ref{lem:net}),
$v^\star\coloneqq c(L^\star)^2/d=\frac{n\eps^2}{2^{18}Q}$, and take the single centring
vector $m^{(1)}(f')\coloneqq\E_\mu f'\in[-1,1]$, so that $a_i(f')=f'(X_i)-\E_\mu f'$;
since the index is trivial, $G_2=\{|\sum_iz_i|\le\frac{n\eps}{16}\}$.

\emph{(S0).} By Lemma~\ref{lem:blockcouple}(iii) and the third sample condition,
$\Prob[\mathcal C^c]\le\frac nr\beta(r)\le\frac\delta8$; this coupling failure is charged
once and never multiplied by $|\cN|$.

\emph{(S1).} By Lemma~\ref{lem:noisebeta} ($\xi=\eps/2$),
\begin{tcmultline}
 \Prob[G_1^c\cap\mathcal C]\le2e^{-n\eps^2/(512r)}+e^{-n\eps^2/8192}
 \tcbr\le2\Big(\frac\delta{16}\Big)^{16}+\frac\delta{16}\le\frac\delta8\le\frac\delta4,
\end{tcmultline}
using $n\eps^2\ge2^{13}r\log(16/\delta)$ (so $n\eps^2/(512r)\ge16\log(16/\delta)$
and, since $r\ge1$, $n\eps^2/8192\ge\log(16/\delta)$).

\emph{(S2) and (S3).} The events $G_2$ and $G_3$ depend on the data alone, whose joint law
the enlargement preserves. Conditionally on the trajectory the $z_i$ are independent,
centered and $[-2,2]$-valued (Assumption~\ref{ass:beta}), so with
$\cG_0\coloneqq\sigma(X_{1:n})$ and $\cG_i\coloneqq\sigma(\cG_0,z_1,\dots,z_i)$ one has
$\E[z_i\,|\,\cG_{i-1}]=0$, exactly as in the proof of Theorem~\ref{thm:markov}, and
Lemma~\ref{lem:globalsums} gives
$\Prob[G_2^c\cap\mathcal C]\le\Prob[G_2^c]\le2e^{-n\eps^2/2048}\le\delta/8\le\delta/4$ and
$\Prob[G_3^c\cap\mathcal C]\le\Prob[G_3^c]\le e^{-n\eps^2/2048}\le\delta/16\le\delta/8$,
exactly as in Theorem~\ref{thm:markov}. Neither bound depends on $r$ or $\beta$.

\emph{(S4).} Define the trajectory event
$\cA\coloneqq\bigcap_{f'\in\cN}\{\sum_ia_i(f')^2\le8nv^\star\}$. Since $\cN$ is finite and each
$a_i(f')$ is a function of $X_i$, $\cA$ is $X_{1:n}$-measurable, as
Lemma~\ref{lem:condpairbeta} requires at \emph{(S5)}. If $v^\star\ge\frac12$,
then $\cA$ holds deterministically by Lemma~\ref{lem:quadbeta}. If $v^\star<\frac12$, then by
Lemma~\ref{lem:quadbeta} with $v_0=v^\star$ (each $f'\in\cN$ has $c\Lip(f')^2/d\le v^\star$)
and the union bound over $\cN$,
\[
 \Prob[\cA^c\cap\mathcal C]\le2|\cN|\,e^{-nv^\star/(6r)}\le2\cdot\frac\delta{16}=\frac\delta8
\]
by Corollary~\ref{cor:netsum}, because the second sample condition gives
$\frac{nv^\star}{6r}=\frac{n^2\eps^2}{6\cdot2^{18}r Q}
\ge\frac{\eps^2}{6\cdot2^{18}r Q}\cdot
\frac{6\cdot2^{18}r Q^2}{\eps^2}
=Q$. This is the only place the burn-in is
used; the factor $|\cN|$ in this failure bound is justified exactly by it
(cf.\ the paragraph before Theorem~\ref{thm:master}).

\emph{(S5).} For $f'\in\cN$, by Lemma~\ref{lem:condpairbeta} with $T=8nv^\star$,
\begin{tcmultline}
 \Prob\Big[\Big\{\sum_iz_ia_i(f')\ge\frac{n\eps}{16}\Big\}\cap\cA\Big]
 \le\exp\!\Big(-\frac{(n\eps/16)^2}{64\,nv^\star}\Big)\tcbr
 =\exp\!\Big(-\frac{n\eps^2}{2^{14}\,v^\star}\Big)
 =e^{-2^4Q},
\end{tcmultline}
whence, by Corollary~\ref{cor:netsum},
$\sum_{f'\in\cN}\Prob\big[\{\sum_iz_ia_i(f')\ge\frac{n\eps}{16}\}\cap\cC\cap\cA\big]
\le|\cN|e^{-16Q}\le\delta/16\le\delta/8$.

Theorem~\ref{thm:master} therefore applies on the enlargement: with probability at least
$1-\delta$, every $w\in\cW$ fitting at level $\sigma^2-\eps$ has $\Lip(f_w)>L^\star$,
hence $\Lip(f_w)\ge L^\star$. The conclusion transfers to the original space. Indeed, put
\[
 H\coloneqq G_1\cap G_2\cap G_3\cap\cA\cap
 \bigcap_{f'\in\cN}\Big\{\sum_iz_ia_i(f')<\frac{n\eps}{16}\Big\} .
\]
The forced-pairing step in the proof of Theorem~\ref{thm:master} uses only $G_1,G_2,G_3$
and the pairing events, not $\cC$, so on $H$ every $w\in\cW$ fitting at level
$\sigma^2-\eps$ has $\Lip(f_w)>L^\star$; moreover
$H^c\subseteq\cC^c\cup(G_1^c\cap\cC)\cup(G_2^c\cap\cC)\cup(G_3^c\cap\cC)
\cup(\cA^c\cap\cC)\cup\bigcup_{f'\in\cN}\big(\{\sum_iz_ia_i(f')\ge\frac{n\eps}{16}\}
\cap\cC\cap\cA\big)$, so $\Prob[H^c]\le\delta$ by \emph{(S0)}--\emph{(S5)}. Since $H$ is
an event of the data $(X_{1:n},y_{1:n})$ alone, whose joint law the enlargement
preserves, $\Prob[H]\ge1-\delta$ holds on the original space as well.
\end{proof}

\begin{corollary}[Geometric absolute regularity]\label{cor:betageo}
Let Assumption~\ref{ass:beta} hold with $c>0$ and $\beta(k)\le e^{-\theta k}$ for all $k\ge1$
and some $\theta>0$, and let $\cF$ admit a $(p,J,W)$-parametrization of scalar functions. Set
$r\coloneqq\lceil\theta^{-1}\log(8n/\delta)\rceil$. If
\[
 n\,\eps^{2}\;\ge\;2^{13}\,r\,\log\!\Big(\frac{16}{\delta}\Big)
 \qquad\text{and}\qquad
 n\;\ge\;\frac{2^9\sqrt{6r}\;Q}{\eps},
\]
then the conclusion of Theorem~\ref{thm:beta} holds: with probability at least $1-\delta$,
every $f_w$ with training error $\le\sigma^2-\eps$ satisfies
$\Lip(f_w)\ge\frac{\eps}{2^9}\sqrt{nd/(cQ)}$.
\end{corollary}
\begin{proof}
The first displayed condition forces $r\le n\eps^2/(2^{13}\log16)\le n$, so
$r\in\{1,\dots,n\}$ is an admissible block length. Since
$r\ge\theta^{-1}\log(8n/\delta)$,
$\beta(r)\le e^{-\theta r}\le\frac\delta{8n}$, hence
$\frac nr\beta(r)\le n\beta(r)\le\frac\delta8$ (as $r\ge1$), and
Theorem~\ref{thm:beta} applies.
\end{proof}

\begin{remark}[Comparison with Theorems~\ref{thm:markov} and~\ref{thm:baseline}]\label{rem:betacompare}
Under the dictionary $r\leftrightarrow1/\gamma$, the first two conditions of
Theorem~\ref{thm:beta} are those of Theorem~\ref{thm:markov}: the noise-level conditions
coincide, and the burn-ins $2^9\sqrt{6r}\,Q/\eps$ and $2^{10}\sqrt7\,Q/(\eps\sqrt\gamma)$
agree up to an absolute constant. The third condition, $\frac nr\beta(r)\le\frac\delta8$,
pays for the coupling, which Paulin's inequality does not need. For a chain with
$\beta(k)\le e^{-\theta k}$ and $\theta\asymp\gamma$, the block length of
Corollary~\ref{cor:betageo} is $\theta^{-1}\log(8n/\delta)$, the lag after which $\beta$ falls
below $\delta/(8n)$, so the first
condition is larger by a factor $\Theta(\log(8n/\delta))$ and the burn-in by a factor
$\Theta(\sqrt{\log(8n/\delta)})$ than in Theorem~\ref{thm:markov}, which is the sharper result
for such chains. Theorem~\ref{thm:beta} needs neither the Markov property nor a spectral gap.
Since functions of a $\beta$-mixing sequence are again $\beta$-mixing, it applies, for
instance, to observable functionals of a hidden $\beta$-mixing state sequence, provided the
observed marginal is $c$-isoperimetric and the labels satisfy Assumption~\ref{ass:beta} given
the observed sequence.

For i.i.d.\ data ($\beta\equiv0$, $r=1$) the conditions of Theorem~\ref{thm:beta} read
$n\eps^2\ge2^{13}\log(16/\delta)$ and $n\ge2^9\sqrt6\,Q/\eps$, whereas
Theorem~\ref{thm:baseline} requires only $n\eps^2\ge2^{12}\log(16/\delta)$. The burn-in has
the cause identified in Remark~\ref{rem:whygamma}: the trajectory event $\cA$ of slot
\emph{(S4)} is indexed by the net, and its union bound over the net requires a burn-in for
every $r$, including $r=1$. 
\end{remark}

%======================================================================
\section{Discussion and Open Problems}\label{sec:discussion}
%======================================================================

\paragraph{What the four laws share.}
The three extensions of this paper and the exponential-concentration law of
\citet{PeterLC} preserve the same final competition: a net-indexed pairing exponent
at slot \emph{(S5)} of Theorem~\ref{thm:master} must dominate the complexity term $Q$.
They differ in which slots they modify:

\begin{itemize}
\item \emph{Exponential concentration \citep{PeterLC}.} The capped MGF bound
changes \emph{(S5)} and creates quadratic and linear Chernoff branches. The condition
$n\ge Q/61$ lets the linear branch absorb the covering number, and, for the threshold
$L^\star$, some restriction on $Q/n$ is necessary \PLC{prop:lcburnin}{Proposition~4.8}.

\item \emph{Mixtures (Theorem~\ref{thm:mix}).} Componentwise sums and centering change
\emph{(S2)} and \emph{(S5)}, yielding the averaged constant $\cbar$. The
composition-typicality event at \emph{(S4)} does not depend on the function, so its failure
probability is paid once, not once per net point.

\item \emph{Vector-valued outputs (Theorems~\ref{thm:vec} and~\ref{thm:vecindep}).}
The geometry of \emph{(S2)} and \emph{(S5)} changes, and \emph{(S1)} repeats the
empirical-noise bound with $\norm{z_i}^2$ in place of $z_i^2$; Lemmas~\ref{lem:vecmgf}
and~\ref{lem:veckey} keep the Frobenius variance proxy free of $K$. The Euclidean
$\sqrt K$ loss is only the norm conversion \eqref{eq:frobop}. It disappears under the
covariate-independent-noise hypothesis of Theorem~\ref{thm:vecindep} and, up to an absolute
factor, for balanced decoupled product models in the parameter-entropy-dominated regime
(Proposition~\ref{prop:vecdecouple}).

\item \emph{Dependent data (Theorems~\ref{thm:markov} and~\ref{thm:beta}).} Conditional on the trajectory,
\emph{(S2)}, \emph{(S3)}, and \emph{(S5)} retain their i.i.d.\ bounds. Paulin's
inequality (Lemma~\ref{lem:paulin}) supplies \emph{(S1)} and the net-indexed
\emph{(S4)}, so $\gamma$ affects the sample conditions rather than~$L^\star$.
For $\beta$-mixing sequences (Theorem~\ref{thm:beta}), Berbee coupling of alternate blocks,
followed by McDiarmid's and Bernstein's inequalities on the coupled blocks, replaces Paulin's
inequality, and the failure probability of the agreement event $\cC$ is paid once at \emph{(S0)}.
\end{itemize}

\paragraph{Open problems.}
\begin{enumerate}[leftmargin=1.8em,itemsep=2pt]

\item \emph{Statistical tightness in $K$.}\label{op:Ksharp}
Proposition~\ref{prop:vecactual} attains the norm gap $\LF=\sqrt K\,\Lip$ with
genuine below-noise fits, but their Lipschitz constants, of order $\eps\sqrt{nd/p}$ by
\eqref{eq:vecactual-rate}, exceed the Euclidean bound of Theorem~\ref{thm:vec} by a factor
of order $\sqrt K$, up to logarithmic factors. Can that bound be matched, up to logarithmic
factors, by an instance of Assumption~\ref{ass:vec} for every $K\le d$ and every $p$ large
enough for below-noise fits, or can the Euclidean conclusion be strengthened? When $K$
exceeds an absolute constant, a witness needs
covariate-dependent noise (Theorem~\ref{thm:vecindep}) and cannot be a balanced
decoupled product model satisfying \eqref{eq:pedregime} and the sample condition of
Proposition~\ref{prop:vecdecouple}.

\item \emph{Removability of the mixture condition.}
Is the condition $n\ge\frac{\rho-1}{7}\log\frac8\delta$ of Theorem~\ref{thm:mix}
necessary, or can it be weakened under Assumption~\ref{ass:mix}? An answer would
either obtain the averaged scale $\cbar$ without the composition-typicality event $\cA$ of
slot \emph{(S4)}, or construct a mixture that violates the condition and in which, with
probability more than $\delta$, some function fits below the noise level with Lipschitz
constant below $L^\star$.

\item \emph{Slow mixing.}
The burn-in of Theorem~\ref{thm:markov} restricts it to
$Q\le n\eps\sqrt\gamma/(2^{10}\sqrt7)$. By Proposition~\ref{prop:overparammarkov}, whose
hypothesis $n\ge1/\gamma$ follows from the first sample condition
(Remark~\ref{rem:whygamma}), a class of Borel measurable functions fits below the noise
level only if $Q>n\eps^2/1024$, except with probability at most
$p_\gamma\coloneqq2e^{-\gamma n\eps^2/4800}+3e^{-n\eps^2/8192}$. The two ranges of $Q$
intersect only when $\gamma>7\eps^2$. For $\gamma\le7\eps^2$, therefore,
Theorem~\ref{thm:markov} has no content: outside an event of probability at most
$p_\gamma$, no class it covers fits below the noise level. Does a law persist in this
regime, with $n$ replaced by the effective sample size $\gamma n$ at which
Lemma~\ref{lem:paulin} concentrates, or must the rate change form under slow or polynomial
mixing? The present slot argument cannot settle this. Since $v^\star=c(L^\star)^2/d$ by
\eqref{eq:vstar}, lowering $L^\star$ raises the \emph{(S5)} exponent
$n\eps^2/(2^{14}v^\star)$ of Remark~\ref{rem:whygamma} but lowers its \emph{(S4)} exponent
$\gamma nv^\star/28$. Theorem~\ref{thm:beta} does not settle the question either: under
the dictionary $r\leftrightarrow1/\gamma$ its conditions have the same form, so the large
block length that slow mixing forces enters them in the same way.
\end{enumerate}

\acks{%
The framework developed here builds on the master's thesis \citep{Peter} and on
\citep{BS21}. The author received no third-party funding or support for this work,
and declares no competing financial interests.}

\appendix

%======================================================================
\section{Probabilistic toolbox}\label{app:toolbox}
%======================================================================

This appendix extends the list of isoperimetric examples in Section~\ref{sec:prelim} and
proves Fact~\ref{fact:expx} and Lemma~\ref{lem:subgmgf}.

\paragraph{Further isoperimetric examples.}
Standard examples besides the isotropic Gaussian of Section~\ref{sec:prelim} are the
uniform law on the unit sphere, by L\'evy's classical spherical isoperimetric inequality
\citep{Ledoux01}, and, after scaling to diameter one, the uniform law on the solid cube
\citep[Theorem~5.2.10]{Ver26}. The proof there writes the cube law as a Lipschitz
push-forward of a Gaussian law; tensorizing the one-dimensional logarithmic Sobolev
inequality is the classical alternative. Two further mechanisms extend the class well beyond these
idealized examples. First, if $d\mu=e^{-V}\,dx$ with $V$ uniformly convex with modulus
$\kappa d$ for the Euclidean norm, in the sense of \citep[(3.1)]{BL00} with $\kappa d$ as the
constant there (for $C^2$ potentials this reads $\operatorname{Hess}V\succeq\kappa d\,\Id_d$,
as for $N(0,\tfrac1d \Id_d)$, whose potential has $\operatorname{Hess}V=d\,\Id_d$), then
$\mu$ is $(1/\kappa)$-isoperimetric: the Bobkov--Ledoux logarithmic Sobolev inequality
\citep[Proposition~3.1]{BL00} carries the constant $2/(\kappa d)$, and the Herbst argument
\citep[Section~5.1 and Theorem~5.3]{Ledoux01} converts it into \eqref{eq:isop} with
$c=1/\kappa$. Uniform convexity with modulus $\kappa d$ with respect to a norm
$\norm\cdot\ge\norm\cdot_2/\alpha$ implies Euclidean uniform convexity with modulus
$\kappa d/\alpha^2$, and hence $c=\alpha^2/\kappa$. The scaling of the modulus with $d$ is essential and
plays the role of the unit-scale normalizations above: for the standard Gaussian $N(0,\Id_d)$
the modulus is $1$, and no $c<d/4$ is admissible in \eqref{eq:isop}, since \eqref{eq:isop}
caps the variance of every bounded $1$-Lipschitz function at $4c/d$
(Lemma~\ref{lem:subgsq}(b)) while truncations of $x\mapsto x_1$ have variance
arbitrarily close to $1$. Second, a compact connected Riemannian manifold of dimension $N\ge2$, read as a metric
probability space with its geodesic distance and normalized volume measure (with the
parameter $d$ of Definition~\ref{def:isop} set to $N$, cf.\ Remark~\ref{rem:metric}), whose
Ricci curvature satisfies $\operatorname{Ric}\succeq\kappa N\,g$ with $\kappa>0$, is
$c$-isoperimetric with $c=1/\kappa$: for every bounded $L$-Lipschitz $f$,
\citep[Proposition~2.17]{Ledoux01}, applied to $\pm f/L$, gives
$\Prob[|f-\E_\mu f|\ge t]\le2\exp(-\kappa Nt^2/(2L^2))$. The isoperimetric form is the
L\'evy--Gromov comparison theorem \citep[\S2.2]{Gromov86}, \citep[Theorem~2.4]{Ledoux01};
the unit sphere, $\operatorname{Ric}=(N-1)g$, is the model case.

\paragraph{Proofs of the Section~\ref{sec:toolbox} statements.}
Facts~\ref{fact:hoeffding}, \ref{fact:bernstein} and~\ref{fact:mcdiarmid} are classical
and are used as cited; Corollary~\ref{cor:sqmom} is proved inline in
Section~\ref{sec:toolbox}; Lemmas~\ref{lem:azuma} and~\ref{lem:subgsq} are proved in
\PLCt{app:toolbox}{Appendix~A}. The remaining proofs follow.

\begin{proof}[Proof of Fact~\ref{fact:expx}]
For $|x|\le1$: $e^{x}=1+x+x^{2}\sum_{k\ge2}x^{k-2}/k!$ and
$\big|\sum_{k\ge2}x^{k-2}/k!\big|\le\sum_{k\ge2}1/k!=e-2\le1$, so
$e^{x}\le1+x+x^{2}\le x+e^{x^{2}}$, using $1+u\le e^{u}$ with $u=x^2$. For $x\ge1$:
$x^{2}\ge x$ gives $e^{x^{2}}\ge e^{x}$, and $x>0$. For $x\le-1$: $e^{x}\le1$, while
$x+e^{x^{2}}=e^{|x|^{2}}-|x|\ge e^{|x|}-|x|$ (since $|x|\ge1$ gives $|x|^2\ge|x|$), and
$e^{|x|}-|x|\ge\big(1+|x|+\tfrac{|x|^{2}}2\big)-|x|>1$.
\end{proof}

\begin{proof}[Proof of Lemma~\ref{lem:subgmgf}]
\emph{Case 1: $\theta^{2}\le\frac1{4v}$.} Fact~\ref{fact:expx} with $x=\theta A$ gives,
after taking expectations and using $\E A=0$,
$\E\,e^{\theta A}\le\E\,e^{\theta^{2}A^{2}}$. Since $\theta^{2}\le\frac1{4v}<\frac1{2v}$,
Lemma~\ref{lem:subgsq}(c) applies with $\theta^{2}$ in place of $\theta$ and yields
\[
 \E\,e^{\theta^{2}A^{2}}\;\le\;1+\frac{4\theta^{2}v}{1-2\theta^{2}v}
 \;\le\;1+8\theta^{2}v\;\le\;e^{8\theta^{2}v},
\]
the middle inequality because $2\theta^{2}v\le\frac12$.
\emph{Case 2: $\theta^{2}>\frac1{4v}$.} By the inequality of arithmetic and geometric means,
$\theta A\le|\theta||A|\le\theta^{2}v+\frac{A^{2}}{4v}$, so Lemma~\ref{lem:subgsq}(a) gives
\begin{tcmultline}
 \E\,e^{\theta A}\;\le\;e^{\theta^{2}v}\,\E\,e^{A^{2}/(4v)}\;\le\;3\,e^{\theta^{2}v}\tcbr
 \;=\;e^{\theta^{2}v+\log3}\;\le\;e^{(1+4\log3)\theta^{2}v}\;\le\;e^{8\theta^{2}v},
\end{tcmultline}
using $\log3\le4\theta^{2}v\log3$, valid since $4\theta^{2}v>1$, and $1+4\log3\le8$.
\end{proof}

%======================================================================
\section{Vector examples}\label{app:vec}
%======================================================================

This appendix contains the constructions behind the sharpness discussion of
Section~\ref{sec:vec}: a Euclidean lower bound for balanced decoupled product classes
(Proposition~\ref{prop:vecdecouple}) and a below-noise fit attaining the norm gap in
\eqref{eq:frobop} (Proposition~\ref{prop:vecactual}), preceded by the
orthogonal-coordinate identity that supplies the Lipschitz computations of the latter.
Remark~\ref{rem:sqrtK} states what they do and do not establish.

\begin{lemma}[Orthogonal-coordinate identity]\label{lem:orthogonalmap}
Let $u_1,\dots,u_K\in\R^d$ be orthonormal, let
$\phi_j:\R\to\R$ be Lipschitz with $L_j\coloneqq\Lip(\phi_j)$, and define
\[
 f(x)\coloneqq\big(\phi_1(\inner{u_1}{x}),\dots,
                         \phi_K(\inner{u_K}{x})\big).
\]
Then
\begin{gather*}
 \Lip(f_j)=L_j,\qquad
 \Lip(f)=\max_{j\le K}L_j,
 \qquad\text{and}\tcsep
 \LF(f)=\Big(\sum_{j=1}^K L_j^2\Big)^{1/2}.
\end{gather*}
In particular, if $L_1=\cdots=L_K$, then
$\LF(f)=\sqrt K\,\Lip(f)$, so the second inequality in \eqref{eq:frobop} is attained.
\end{lemma}
\begin{proof}
For $h=x-x'$, orthonormality and Bessel's inequality give
\[
 \norm{f(x)-f(x')}^2
 \le \sum_{j=1}^K L_j^2\inner{u_j}{h}^2
 \le \Big(\max_{j\le K}L_j^2\Big)\norm h^2,
\]
so $\Lip(f)\le\max_jL_j$. Conversely, coordinate projection is $1$-Lipschitz, whence
$\Lip(f)\ge\Lip(f_j)$ for every $j$. The map $x\mapsto\inner{u_j}{x}$ is
$1$-Lipschitz, while restricting it to the line $\{tu_j:t\in\R\}$ shows that every
difference quotient of $\phi_j$ is also a difference quotient of $f_j$; hence
$\Lip(f_j)=L_j$. This proves the first two identities, and the third is the definition of
$\LF$.
\end{proof}

The next proposition makes the decoupling calculation precise. The normalization is the
delicate point: after the $\mathbb{B}_2^K$ normalization $y_i=K^{-1/2}(Y_{i1},\dots,Y_{iK})$, a
vector loss at level $\sigma_0^2-\eps$ forces, by the average-of-losses identity in the
proof, some \emph{scalar} coordinate loss at level $\sigma_0^2-\eps$. The coordinate margin
is therefore $\eps$, not $\eps/K$.

\begin{proposition}[A Euclidean bound for decoupled product classes]\label{prop:vecdecouple}
Let $K,q,n,d\in\mathbb N$, let $c>0$, and let $\mu$ be $c$-isoperimetric. Let
$(X,Y_1,\dots,Y_K)$ take values in $\R^d\times[-1,1]^K$, with $X\sim\mu$, and write
\begin{gather*}
 g_j(x)\coloneqq\E[Y_j\mid X=x],
 \tcsep
 \E\big[\Var[Y_j\mid X]\big]=\sigma_0^2\in(0,1]
 \quad(j\le K).
\end{gather*}
No independence among the coordinates $Y_j$ is required. Let
$(X_i,Y_{i1},\dots,Y_{iK})_{i\le n}$ be i.i.d., and set
\[
 y_i\coloneqq\frac1{\sqrt K}(Y_{i1},\dots,Y_{iK})\in \mathbb{B}_2^K.
\]
For each $j\le K$, let
$\mathcal H_j=\{h^{(j)}_{\theta_j}:\theta_j\in\cW_j\}$ be a class of
$[-1,1]$-valued functions admitting a $(q,J_0,W_0)$-parametrization, where
$J_0,W_0\ge1$. Define the product class
\begin{tcmultline}
 \cF\coloneqq\Big\{
 f_\theta=\frac1{\sqrt K}
 \big(h^{(1)}_{\theta_1},\dots,h^{(K)}_{\theta_K}\big):\tcbr
 \theta=(\theta_1,\dots,\theta_K)\in\prod_{j=1}^K\cW_j
 \Big\}.
\end{tcmultline}
Then $\cF$ is $\mathbb{B}_2^K$-valued and admits a $(Kq,J_0,W_0)$-parametrization. Moreover, put
\[
 Q_0\coloneqq q\log\!\Big(\frac{48W_0J_0}{\eps}\Big)
              +\log\!\Big(\frac{16K}{\delta}\Big),
 \qquad
 L_0^\star\coloneqq\frac{\eps}{2^9}
                 \sqrt{\frac{nd}{cQ_0}}.
\]
If $\eps\in(0,\sigma_0^2]$, $\delta\in(0,1)$, and
\[
 n\eps^2\ge2^{12}\log\!\Big(\frac{16K}{\delta}\Big),
\]
then, with probability at least $1-\delta$, simultaneously for every $f_\theta\in\cF$,
\begin{equation}\label{eq:vecdecouple-aggregate}\begin{multlined}
 \frac1n\sum_{i=1}^n\norm{f_\theta(X_i)-y_i}^2\le\sigma_0^2-\eps
 \quad\tcbr\Longrightarrow\quad
 \Lip(f_\theta)\ge\frac{L_0^\star}{\sqrt K}
 =\frac{\eps}{2^9}\sqrt{\frac{nd}{cKQ_0}}.
\end{multlined}\end{equation}
If, more strongly, every coordinate satisfies
\begin{equation}\label{eq:vecdecouple-coordinatefit}
 \frac1n\sum_{i=1}^n
 \big(h^{(j)}_{\theta_j}(X_i)-Y_{ij}\big)^2
 \le\sigma_0^2-\eps\qquad(j\le K),
\end{equation}
then on the same event $\LF(f_\theta)\ge L_0^\star$.
\end{proposition}
\begin{proof}
Let $|\cdot|_j$ be the parameter norm for the $j$-th scalar class and equip the product
parameter space with
\[
\norm{\theta-\theta'}_{\mathrm{RMS}}
 \coloneqq\left(\frac1K\sum_{j=1}^K
 |\theta_j-\theta'_j|_j^2\right)^{1/2}.
\]
Its diameter is at most $W_0$, and
\begin{tcmultline}
 \norm{f_\theta-f_{\theta'}}_\infty^2
 =\sup_x\frac1K\sum_{j=1}^K
 \big(h^{(j)}_{\theta_j}(x)-h^{(j)}_{\theta'_j}(x)\big)^2\tcbr
 \le\frac{J_0^2}{K}\sum_{j=1}^K|\theta_j-\theta'_j|_j^2
 =J_0^2\norm{\theta-\theta'}_{\mathrm{RMS}}^2.
\end{tcmultline}
Also $\norm{f_\theta(x)}^2=K^{-1}\sum_jh^{(j)}_{\theta_j}(x)^2\le1$. This proves the
parametrization and range assertions. The vector conditional mean $\E[y\mid X=x]$ is
$K^{-1/2}(g_1,\dots,g_K)$, and its total noise level is
\[
 \E\left[\frac1K\sum_{j=1}^K(Y_j-g_j(X))^2\right]
 =\frac1K\sum_{j=1}^K\E\big[\Var[Y_j\mid X]\big]=\sigma_0^2.
\]

For each $j$, the pairs $(X_i,Y_{ij})_{i\le n}$ are i.i.d.\ in $\R^d\times[-1,1]$ with
$X_i\sim\mu$ $c$-isoperimetric, conditional mean $g_j$, and noise level
$\E\big[\Var[Y_j\mid X]\big]=\sigma_0^2\in(0,1]$; together with $\eps\in(0,\sigma_0^2]$
and $\delta/K\in(0,1)$, this verifies Assumption~\ref{ass:model} for the scalar sample.
Apply Theorem~\ref{thm:baseline} to $\mathcal H_j$ and this sample
with failure probability $\delta/K$. The displayed sample
condition is exactly the condition of that theorem, and its complexity term is $Q_0$.
A union bound over $j\le K$ therefore gives an event of probability at least $1-\delta$ on which,
for every $j$ and every $\theta_j\in\cW_j$,
\begin{equation}\label{eq:vecdecouple-scalar-law}
 \frac1n\sum_{i=1}^n
 \big(h^{(j)}_{\theta_j}(X_i)-Y_{ij}\big)^2\le\sigma_0^2-\eps
 \quad\Longrightarrow\quad
 \Lip(h^{(j)}_{\theta_j})\ge L_0^\star.
\end{equation}
For fixed $\theta$, the vector loss is the average of the scalar losses:
\[
 \frac1n\sum_{i=1}^n\norm{f_\theta(X_i)-y_i}^2
 =\frac1K\sum_{j=1}^K\frac1n\sum_{i=1}^n
 \big(h^{(j)}_{\theta_j}(X_i)-Y_{ij}\big)^2.
\]
If its left-hand side is at most $\sigma_0^2-\eps$, at least one scalar loss is at most
$\sigma_0^2-\eps$. For that index, \eqref{eq:vecdecouple-scalar-law} and
$\Lip(f_\theta)\ge\Lip((f_\theta)_j)=K^{-1/2}\Lip(h^{(j)}_{\theta_j})$ prove
\eqref{eq:vecdecouple-aggregate}. Under \eqref{eq:vecdecouple-coordinatefit},
\eqref{eq:vecdecouple-scalar-law} holds for every $j$, and hence
\[
 \LF(f_\theta)^2=\frac1K\sum_{j=1}^K\Lip(h^{(j)}_{\theta_j})^2
 \ge (L_0^\star)^2.
 \qedhere
\]
\end{proof}

The proposition's Euclidean bound should be compared with what Theorem~\ref{thm:vec}
yields on the same class. We call the structure of Proposition~\ref{prop:vecdecouple}
with equal weights $K^{-1/2}$, one noise level $\sigma_0^2$, and one
parametrization $(q,J_0,W_0)$ shared by all coordinates,
\emph{balanced}. With
$L\coloneqq\log(48W_0J_0/\eps)$, we call the configuration
\emph{parameter-entropy-dominated} if
\begin{equation}\label{eq:pedregime}
 qL\;\ge\;\log\!\Big(\frac{16K}{\delta}\Big),
\end{equation}
i.e.\ if the per-coordinate metric entropy dominates the per-coordinate confidence term.
The class $\cF$ has a $(Kq,J_0,W_0)$-parametrization, so
Theorem~\ref{thm:vec} applies to it with complexity $Q=KqL+\log(16/\delta)$ and sample condition
$n\eps^2\ge2^{13}\log(16/\delta)$. This gives the Euclidean bound $\Lip(f_\theta)\ge\frac{\eps}{2^9}\sqrt{nd/(cKQ)}$.
Since $\log(16/\delta)\le K\log(16K/\delta)$, it holds $Q\le KQ_0$ and in the parameter-entropy-dominated 
regime \eqref{eq:pedregime}, we have
\[
 KQ_0\;=\;KqL+K\log\!\Big(\frac{16K}{\delta}\Big)\;\le\;2KqL\;\le\;2Q \,.
\]
So, when both sample conditions hold, \eqref{eq:vecdecouple-aggregate} improves the
Theorem~\ref{thm:vec} on this class by the factor
$\sqrt{Q/Q_0}\ge\sqrt{K/2}$ and reads
\[
 \Lip(f_\theta)\;\ge\;\frac{\eps}{2^9}\sqrt{\frac{nd}{cKQ_0}}
 \;\ge\;\frac{\eps}{2^9}\sqrt{\frac{nd}{2cQ}}:
\]
the Euclidean constant obeys the law at the Frobenius rate $\sqrt{nd/(cQ)}$, up to the
absolute factor $\sqrt2$. Outside the regime \eqref{eq:pedregime}, when the
confidence term $\log(16K/\delta)$ dominates the per-coordinate entropy $qL$, no
improvement over Theorem~\ref{thm:vec} is asserted.

The next proposition addresses the $\sqrt K$ norm gap: it constructs a sample-independent product class, verifying the
global sup-norm parametrization of Definition~\ref{def:param}, that contains a genuine
below-noise fit with $\LF=\sqrt K\,\Lip$ exactly.

\begin{proposition}[A decoupled below-noise fit attaining the norm gap]
\label{prop:vecactual}
Fix $n,K\in\mathbb N$, $\eps\in(0,1]$, $\eta\in(0,1)$ and $T\ge1$. For
$G\sim N(0,1)$ set
\begin{gather*}
 \alpha_T\coloneqq\Prob[G\ge T],\tcsep
 M\coloneqq\left\lceil\max\left\{2,\alpha_T^{-n}\frac K\eta\right\}\right\rceil,
 \qquad q\coloneqq\lceil\log_2M\rceil,
\end{gather*}
and let $d\in\mathbb N$ satisfy $d\ge KM$. There exist a data model satisfying the
distributional and range hypotheses of Assumption~\ref{ass:vec} with
$c=1$, $g\equiv0$, $\sigma^2=1$ and independent coordinate noises of variance $1/K$, and
a $\mathbb{B}_2^K$-valued class $\cF$ admitting a
\[
 (p,J,W)=(Kq,2,1)
\]
parametrization, such that every $f\in\cF$ satisfies
\begin{equation}\label{eq:vecactual-lipschitz}\begin{gathered}
 \Lip(f)=\frac{r\sqrt d}{T\sqrt K},\tcsep
 \LF(f)=\frac{r\sqrt d}{T}=\sqrt K\,\Lip(f),\tcsep
 r\coloneqq1-\sqrt{1-\eps}\in[\eps/2,\eps],
\end{gathered}\end{equation}
and, with probability at least $1-\eta$, some $f\in\cF$ has
\begin{equation}\label{eq:vecactual-fit}
 \frac1n\sum_{i=1}^n\norm{f(X_i)-y_i}^2=1-\eps=\sigma^2-\eps.
\end{equation}
More explicitly, if $\log(K/\eta)\le nT^2$, then
\begin{equation}\label{eq:vecactual-pbounds}
 \frac{nT^2}{2\log2}\le q<10nT^2
\end{equation}
and consequently every $f\in\cF$ satisfies the parameter-count comparisons
\begin{equation}\label{eq:vecactual-rate}\begin{gathered}
 \frac{\eps}{3}\sqrt{\frac{nd}{p}}
 \le\Lip(f)\le\sqrt{10}\,\eps\sqrt{\frac{nd}{p}},
 \tcsep
 \frac{\eps}{3}\sqrt{\frac{Knd}{p}}
 \le\LF(f)\le\sqrt{10}\,\eps\sqrt{\frac{Knd}{p}}.
\end{gathered}\end{equation}
\end{proposition}
\begin{proof}
Identify the first $KM$ coordinates of $\R^d$ with pairs
$(j,m)\in\{1,\dots,K\}\times\{1,\dots,M\}$, and write the corresponding coordinate of
$x$ as $x^{(j,m)}$. Let $X_i\sim N(0,\Id_d/d)$ be i.i.d. Let
$\xi_{ij}$, $i\le n$, $j\le K$, be independent Rademacher variables, independent of the
covariates, and set
\[
 y_i\coloneqq\frac1{\sqrt K}(\xi_{i1},\dots,\xi_{iK}).
\]
Then $\norm{y_i}=1$, $g(x)=\E[y_i\mid X_i=x]=0$, and
$\sigma^2=\E\norm{y_i}^2=1$, while
$\E[y_{ij}^2\mid X_i]=1/K$. Now since $N(0,\Id_d/d)$ is $1$-isoperimetric, the data
model satisfies Assumption~\ref{ass:vec}.

Let $\tau(t)=\max\{-1,\min\{t,1\}\}$ and, for
$\boldsymbol m=(m_1,\dots,m_K)\in\{1,\dots,M\}^K$, define
\begin{equation}\label{eq:vecactual-class}
 (f_{\boldsymbol m}(x))_j
 \coloneqq\frac r{\sqrt K}\,
 \tau\!\left(\frac{\sqrt d\,x^{(j,m_j)}}{T}\right),\qquad j\le K.
\end{equation}
Since $|\tau|\le1$ and $r\le1$, every $f_{\boldsymbol m}$ is $\mathbb{B}_2^K$-valued. The scalar
map in coordinate $j$ has Lipschitz constant exactly $r\sqrt d/(T\sqrt K)$. 
The $K$ selected input directions are distinct and hence orthogonal, so
Lemma~\ref{lem:orthogonalmap} gives \eqref{eq:vecactual-lipschitz}. The identity
$r=\eps/(1+\sqrt{1-\eps})$ gives $r\in[\eps/2,\eps]$.

Choose an injection $b:\{1,\dots,M\}\to\{0,1\}^q$ and take
\[
 \cW\coloneqq b(\{1,\dots,M\})^K\subset\R^{Kq}
\]
with the $\ell_\infty$ norm, associating the concatenated code
$(b(m_1),\dots,b(m_K))$ with $f_{\boldsymbol m}$. Since $M\ge2$,
$\operatorname{diam}_{\ell_\infty}(\cW)=1$. Distinct parameter vectors have distance $1$ with respect 
to the $\ell_\infty$ norm, while
\[
 \norm{f_{\boldsymbol m}-f_{\boldsymbol m'}}_\infty
 \le \sup_x\big(\norm{f_{\boldsymbol m}(x)}+\norm{f_{\boldsymbol m'}(x)}\big)
 \le2r\le2.
\]
Thus this is a $(Kq,2,1)$-parametrization, uniformly over all $x\in\R^d$.

For $j\le K$ and $m\le M$, define
\[
 H_{jm}\coloneqq\bigcap_{i=1}^n
 \left\{\xi_{ij}\sqrt d\,X_i^{(j,m)}\ge T\right\}.
\]
Conditionally on the signs $(\xi_{ij})_{i\le n}$, the events
$(H_{jm})_{m\le M}$ are independent and each has probability $\alpha_T^n$. Therefore
\begin{tcmultline}
 \Prob\left[\bigcap_{m=1}^M H_{jm}^{\mathsf c}\,\middle|\,(\xi_{ij})_{i\le n}\right]
 =(1-\alpha_T^n)^M\tcbr
 \le e^{-M\alpha_T^n}
 \le e^{-K/\eta}
 \le\frac\eta K,
\end{tcmultline}
where the last inequality is $e^{-x}\le x^{-1}$ at $x=K/\eta$.
After averaging over the signs and taking a union bound over $j$, with probability at least
$1-\eta$ there is a tuple $\boldsymbol m$ such that $H_{j,m_j}$ holds for every $j$.
For this tuple, \eqref{eq:vecactual-class} gives
$f_{\boldsymbol m}(X_i)=r y_i$ for every $i$, and hence
\[
 \frac1n\sum_{i=1}^n\norm{f_{\boldsymbol m}(X_i)-y_i}^2
 =(1-r)^2=1-\eps,
\]
which proves \eqref{eq:vecactual-fit}. More precisely, every coordinate spends exactly its
equal share of the margin:
\[
 \frac1n\sum_{i=1}^n
 \big((f_{\boldsymbol m}(X_i))_j-y_{ij}\big)^2
 =\frac{1-\eps}{K}=\frac1K-\frac\eps K
 \qquad(j\le K).
\]
It remains to verify the last quantitative assertion. 
For $G\sim N(0,1)$, it holds $\E[e^{\lambda G}]=e^{\lambda^2/2}$ for $\lambda\in\R$.
Hence Markov's
inequality, optimized at $\lambda=T$, gives
\begin{tcmultline}
 \Prob[G\geq T] = \alpha_T\le\inf_{\lambda\ge0}
 e^{-\lambda T}\E[e^{\lambda G}]\tcbr
 =\inf_{\lambda\ge0}e^{-\lambda T+\lambda^2/2}
 =e^{-T^2/2}.
\end{tcmultline}
On the other hand, with $\phi(t)=\frac1{\sqrt{2\pi}}e^{-t^2/2}$ we get
\begin{tcmultline}
  \alpha_T=\int_T^\infty\phi\;\ge\;\int_T^{T+T^{-1}}\phi\tcbr\;\ge\;T^{-1}\frac1{\sqrt{2\pi}}
 \exp\!\left(-\frac{(T+T^{-1})^2}{2}\right) \ge\exp(-4T^2).
\end{tcmultline}
Indeed, the last step is equivalent to $\psi(T)\coloneqq4T^2-\log T-\tfrac12\log(2\pi)-\tfrac12(T+T^{-1})^2\geq 0$ for $T\ge1$. 
This follows from $\psi(1)>1$ and the derivative $\psi'(T)$ being positive for $T\ge1$. Consequently,
\begin{equation}\label{eq:vecactual-gausstail}
 \frac{T^2}{2}\le\log\!\Big(\frac1{\alpha_T}\Big)\le4T^2.
\end{equation}
Put $A\coloneqq\max\{2,\alpha_T^{-n}K/\eta\}$. Since
$A\le M\le A+1\le\frac32A$, the definition of $q$ gives
\[
 \log_2A\le q<\log_2A+2.
\]
Using \eqref{eq:vecactual-gausstail}, the assumption
$\log(K/\eta)\le nT^2$, and $nT^2\ge1$, we obtain
\[
 q\ge\frac{nT^2}{2\log2},
 \qquad
 q<\frac{5nT^2}{\log2}+2\le10nT^2,
\]
which is \eqref{eq:vecactual-pbounds}. Finally $p=Kq$ and
\eqref{eq:vecactual-lipschitz} imply the exact identities
\begin{gather*}
 \Lip(f)=r\sqrt{\frac{nd}{p}}\sqrt{\frac{q}{nT^2}},
 \tcsep
 \LF(f)=r\sqrt{\frac{Knd}{p}}\sqrt{\frac{q}{nT^2}}=\sqrt{K}\,\Lip(f).
\end{gather*}
Combining $r\in[\eps/2,\eps]$ with \eqref{eq:vecactual-pbounds} gives
\eqref{eq:vecactual-rate}; for the lower constant, note that
$1/(2\sqrt{2\log2})>1/3$.
\end{proof}

%======================================================================
\section{Spectral-gap background}\label{app:gap}
%======================================================================

For reversible chains, Lemma~\ref{rem:psgap} permits the familiar absolute gap in
Theorem~\ref{thm:markov}. We record the operator comparison needed for that
substitution.
The transition operator $P$ of the chain on $L^2(\mu)$ is a contraction fixing constants, so it
preserves the mean-zero space $L^2_0(\mu)\coloneqq\{h\in L^2(\mu):\E_\mu h=0\}$. Its adjoint
$P^*$ is also a contraction preserving $L^2_0(\mu)$ (as
$\inner{P^*h}{\mathbf 1}=\inner{h}{P\mathbf 1}=0$ for $h\in L^2_0(\mu)$); reversibility of $P$
with respect to $\mu$ means $P^*=P$. We exclude Dirac masses $\mu$, for which $L^2_0(\mu)=\{0\}$
and the gaps below are undefined. For a bounded self-adjoint $T$ on $L^2(\mu)$ preserving
$L^2_0(\mu)$ set
\begin{gather*}
\lambda_2(T)\coloneqq\sup\big\{\inner{Th}{h}_{L^2(\mu)}:\ h\in L^2_0(\mu),\ \norm{h}_{L^2(\mu)}=1\big\},
\tcsep \mathrm{gap}(T)\coloneqq1-\lambda_2(T),
\end{gather*}
so that $\lambda_2(T)$ is the top of the spectrum of $T$ restricted to $L^2_0(\mu)$
(\citep[Proposition~6.9]{Brezis11}). For a reversible $P$ let
$\gamma^*\coloneqq1-\sup\{|\lambda|:\lambda\in\mathrm{spec}\big(P|_{L^2_0(\mu)}\big)\}$ be the
absolute spectral gap. Then $\gamma_{\mathrm{ps}}=\max_{k\ge1}\,\mathrm{gap}\big((P^*)^kP^k\big)/k$
is the pseudo-spectral gap of \citep{Paulin15}; each $(P^*)^kP^k$ is self-adjoint and positive
semidefinite whether or not $P$ is reversible, which is what makes $\gamma_{\mathrm{ps}}$
available for non-reversible chains, whose $P$ need not have real spectrum.

\begin{lemma}[Pseudo-spectral and absolute gaps for reversible chains]\label{rem:psgap}
For a reversible $P$,
\[
 \gamma_{\mathrm{ps}}\;\ge\;\gamma^*(2-\gamma^*)\;\ge\;\gamma^*.
\]
If \(\gamma^*>0\), then the Bernstein bounds \eqref{eq:paulin} and \eqref{eq:paulinconv} remain valid with \(\gamma^*\) in place of
\(\gamma_{\mathrm{ps}}\).
\end{lemma}
\begin{proof}
Write $P_0\coloneqq P|_{L^2_0(\mu)}$ and let $\norm{P_0}$
denote its operator norm on $L^2_0(\mu)$; when $P$ is reversible, $P_0$ is self-adjoint, so
its norm equals its spectral radius,
\[
\norm{P_0}=\sup\{|\lambda|:\lambda\in\mathrm{spec}(P_0)\}=1-\gamma^*,
\]
by \citep[Proposition~6.9]{Brezis11}.
Taking $k=1$ in the definition of
$\gamma_{\mathrm{ps}}$, reversibility ($P^*=P$) gives $(P^*)P=P^2$, and since
$\inner{P^2h}{h}_{L^2(\mu)}=\norm{P_0h}_{L^2(\mu)}^2$ for $h\in L^2_0(\mu)$ by
self-adjointness,
\begin{tcmultline}
  \lambda_2(P^2)=\sup\big\{\norm{P_0h}_{L^2(\mu)}^2:h\in L^2_0(\mu),\ \norm{h}_{L^2(\mu)}=1\big\}\tcbr
  =\norm{P_0}^2. 
\end{tcmultline} 
Hence
\begin{tcmultline}
\gamma_{\mathrm{ps}}\;\ge\;\mathrm{gap}(P^2)\;=\;1-\norm{P_0}^2\;=\;1-(1-\gamma^*)^2\tcbr
\;=\;\gamma^*(2-\gamma^*)\;\ge\;\gamma^*.
\end{tcmultline}
Since the right side of \eqref{eq:paulin} is decreasing in $\gamma$, \eqref{eq:paulin} 
holds verbatim with $\gamma=\gamma^*$. For the corresponding operator-norm formulations
of the absolute and pseudo-spectral gaps over a Polish state space, see \citet{HuangLi26}.
\end{proof}

\end{document}